\documentclass[11pt,letterpaper]{article}

\usepackage[T1]{fontenc}
\usepackage{lmodern}
\usepackage[margin=1.15in,top=1in,bottom=1in]{geometry}
\usepackage{amsmath,amssymb,amsthm}
\usepackage{algorithm,algpseudocode}
\usepackage{array,booktabs,multirow}
\usepackage{caption,graphicx,placeins}
\usepackage{enumitem}
\usepackage{indentfirst}
\usepackage{microtype}
\usepackage{xcolor}
\usepackage{natbib}
\usepackage{hyperref}
\usepackage{bookmark}

\setcitestyle{citesep={,}}
\definecolor{linkblue}{HTML}{1E4A72}
\hypersetup{
  pdftitle={Privacy and Release Size in Synthetic Data: Optimal Disclosure Power},
  pdfauthor={Ruiming Min; Xiaotong Shen},
  pdfkeywords={membership inference, hypothesis testing, stochastic gradient descent},
  colorlinks=true,
  allcolors=linkblue,
  bookmarksopen=true,
  bookmarksopenlevel=1
}

\newcommand{\orcid}[1]{\textsuperscript{\href{https://orcid.org/#1}{\scriptsize ORCID}}}
\newcommand{\figurealttext}[1]{%
  \par\smallskip
  {\small\raggedright\textit{Figure \thefigure{} alt text.} #1\par}%
}

\theoremstyle{plain}
\newtheorem{theorem}{Theorem}
\newtheorem{lemma}{Lemma}
\newtheorem{proposition}{Proposition}
\newtheorem{corollary}{Corollary}
\theoremstyle{definition}
\newtheorem{definition}{Definition}
\newtheorem{assumption}{Assumption}
\newtheorem{condition}{Condition}

\theoremstyle{remark}
\newtheorem{remark}{Remark}

\newcommand{\taskclass}{\mathsf{H}}
\newcommand{\taskerror}[1]{\operatorname{err}(#1,\mathsf{H})}

\newcommand{\E}{\mathbb{E}}
\newcommand{\PP}{\mathbb{P}}

\newcommand{\loss}{L}
\newcommand{\Tsgd}{T}          % NoisySGD iteration horizon
\newcommand{\Lsm}{L_{\mathrm{sm}}}            % gradient-smoothness constant
\newcommand{\Omtr}{\Omega_{\mathrm{tr}}}      % training randomness
\newcommand{\rhoref}{\rho_{\mathrm{ref}}}     % reference-path contraction
\newcommand{\rhocov}{\rho_{\mathrm{cov}}}     % covariance-relative perturbation
\newcommand{\gammaloc}{\gamma_{\mathrm{loc}}} % localization recursion coefficient
\newcommand{\ecmp}[1]{e_{#1}^{\mathrm{cmp}}}  % total experiment-comparison error

\newcommand{\tex}{t_{\mathrm{ex}}}            % exit time
\newcommand{\pex}{p_{\mathrm{ex}}}            % exit probability
\newcommand{\Mloc}[1]{M_{\mathrm{loc},#1}}    % stopped-state moment bound
\newcommand{\bloc}{b_{\mathrm{loc}}}          % localization scalar
\newcommand{\dclip}{\delta_{\mathrm{clip}}}   % inactive-clipping margin
\newcommand{\aPsi}[1]{a_{\Psi,#1}}            % ordered-product norm
\newcommand{\Cloc}{C_{\mathrm{loc}}}          % localization constant
\newcommand{\muDV}{\mu^{V}}                   % projected comparator mean
\newcommand{\accRadius}{\nu_{\mathrm{acc}}}  % accountant radius
\newcommand{\Sighat}{\widehat\Sigma}         % plug-in projected training covariance
\newcommand{\Gamhat}{\widehat\Gamma}         % plug-in release covariance
\newcommand{\tauhat}{\widehat\tau}           % plug-in pencil eigenvalue
\newcommand{\etahat}{\widehat\eta}           % plug-in attenuation weight
\newcommand{\dhatg}{\widehat d}               % computable distance used by the index
\newcommand{\Dd}{\Delta_{d}}                  % distance discrepancy
\newcommand{\bhat}{\widehat\beta}            % computable leakage index
\newcommand{\esig}{e_{\sigma}}                % certification remainder
\newcommand{\ebar}{\bar e_{\sigma}}          % computable bound on the remainder

\newcommand{\clipR}[1]{\operatorname{clip}_R\!\left(#1\right)}

\providecommand{\dodoi}[1]{\href{https://doi.org/#1}{doi: \nolinkurl{#1}}} % \nolinkurl so that DOIs may contain underscores

\providecommand{\dourl}[1]{\href{#1}{\nolinkurl{#1}}}

\title{\bfseries Privacy and Release Size in Synthetic Data:\\
  Optimal Disclosure Power
\thanks{This work was supported in part by NSF grant DMS-2513668 and NIH grants
R01AG069895, R01AG065636, R01AG074858. (Corresponding author: Xiaotong Shen.) }}
\author{%
  Ruiming Min\orcid{0009-0001-3513-4223}\\
  {\normalsize School of Statistics}\\
  {\normalsize University of Minnesota}\\
  {\normalsize \href{mailto:min00089@umn.edu}{min00089@umn.edu}}
  \and
  Xiaotong Shen\orcid{0000-0003-1300-1451}\\
  {\normalsize School of Statistics}\\
  {\normalsize University of Minnesota}\\
  {\normalsize \href{mailto:xshen@umn.edu}{xshen@umn.edu}}
}
\date{}

\begin{document}
\maketitle
\begin{abstract}
Modern AI generators can share synthetic versions of sensitive datasets without exposing real records.
Yet, publishing more synthetic data makes it easier for attackers to tell whether a specific record was in the training set.
Existing defenses like differential privacy typically respond by injecting more noise during training, degrading data quality without revealing whether a smaller, cleaner release would already be safe.
We introduce a new privacy criterion for synthetic data releases and estimate the largest release that satisfies it.
The criterion caps \emph{optimal disclosure power}, the highest probability of detecting membership from the release alone at a fixed false-positive limit.
For noisy stochastic gradient descent, we estimate \emph{release capacity}, the largest size meeting this cap across specified replacements.
Under regularity and scaling conditions, power at that size, treated as fixed, is bounded by the cap plus a vanishing error.
Capacity grows quadratically with training sample size if effective training time stays bounded and replacing one record substantially changes training gradients.
At matched estimated caps, sizing gave higher mean performance on two of three benchmarks.
Classifiers trained on equal-sized synthetic releases averaged 74.3\% accuracy on real MNIST versus 56.6\% with more noise during generator training.
\end{abstract}

\noindent%

\medskip

\section{Introduction}\label{sec:intro}

Sharing confidential data for scientific investigation requires balancing statistical utility against disclosure risk.
Conventional privacy-preserving mechanisms address this trade-off by injecting noise via data perturbation to satisfy differential privacy \citep{dwork2006calibrating,mironov2017renyi,dong2022gaussian}.
While directly perturbing records limits disclosure, it often distorts the associations needed for downstream inference. This limitation has motivated distribution-preserving perturbation methods \citep{bi2023distribution,shen2022data}.
Synthetic data release offers a distinct alternative: a data holder fits a generative model to the confidential records and publishes simulated draws instead.
To the extent that the model captures the underlying joint distribution, these synthetic datasets preserve the structure required for valid downstream analysis \citep{reiter2005releasing,raghunathan2021synthetic,jordon2022synthetic,slavkovic2023statistical,ho2020ddpm,lipman2023flowmatching}.
Yet, this flexibility introduces its own vulnerability, as generative models can memorize and leak information about individual training records \citep{carlini2023extractingtrainingdatadiffusion,vanbreugel2023domias}.

The release size governs both the statistical fidelity of the synthetic data and the risk of membership disclosure for training records.
Because the synthetic records are independent draws from the same fitted generator, a larger release reduces sampling error around the fitted distribution and makes it easier to detect a training record's influence.
However, standard differential privacy (DP) guarantees cannot guide this choice: a generator's worst-case privacy bound constrains membership-test power uniformly across all release sizes \citep{dwork2006calibrating,dong2022gaussian}.
As a result, the bound either certifies every release size or certifies none, regardless of how small the release is.
While adding training noise tightens this worst-case bound at the expense of fidelity, a smaller release may already meet the target risk cap under the existing configuration, requiring an analysis of how membership-test power depends on the number of published records.

{Given a training configuration, how many synthetic records should the data holder publish to meet a specified cap on membership-test power while preserving as much downstream utility as possible?
We measure membership-test power by \emph{optimal disclosure power} (ODP), the largest probability of detecting membership among tests that use only the synthetic release and have a false-positive rate at most \(\alpha\).
To keep the privacy of the training records, the data holder can set a cap \(\beta\) on ODP.}
For example, among attacks that flag a target record at most \(5\%\) of the time when it was absent from training, the data holder may require that even the strongest attack flags the same record at most \(30\%\) of the time when it was used.
We compare the release distributions for each declared pair of training datasets.
The datasets differ at one position, occupied by the target record under the alternative and a replacement under the null.
The \emph{release capacity} is the largest count for which ODP is at or below the cap for every declared pair.
Optimal membership-test power is nondecreasing with the release count because an attacker can ignore extra records.
Capacity is unlimited if the cap holds at every size.

\subsection{\texorpdfstring{Our contributions}{Contributions}}

To protect record-level privacy without severely distorting the underlying data distribution, we consider generators trained via noisy stochastic gradient descent (NoisySGD), which clips per-record gradients and injects calibrated Gaussian noise into minibatch updates \citep{abadi2016deep}.
For these generators, we derive a size-dependent approximation to optimal membership-test power for the full synthetic release and use it to estimate capacity across declared pairs.
To assess how much the release reveals about a one-record replacement, we account for variability in both the fitted generator and the synthetic draws from it.
Under regularity conditions, a Gaussian comparison relates these two sources of variability to power for the full release.
To estimate capacity, we calibrate a Gaussian radius using a Rényi training accountant \citep{mironov2017renyi} and use it in a computable power index, selecting the largest count on a public grid whose index is at or below the cap.
A separate public upper bound on ODP certifies a fixed count when it holds uniformly over the declared pairs and is at or below the cap.
Under our regularity and scaling conditions, the fixed-count ODP curve evaluated at the estimated count is at most the cap plus an error that vanishes in probability as the confidential sample grows, uniformly over the declared pairs.
Finally, because publishing the synthetic rows also reveals their count, deriving a privacy guarantee when that count is computed from the confidential data requires analyzing the joint observation of the count and the rows (Sections~\ref{sec:method}, \ref{sec:privacy_theory}, and~\ref{sec:discussion}).

When a public bound is available, the data holder uses it to fix the certified count before accessing the confidential data.
The estimated count can guide internal planning.

\paragraph{When the privacy cap limits the release.}
The theory identifies when the cap places a finite limit on the number of records and how that limit grows with the confidential sample size \(n\).

In the bounded-time regime, {more, smaller steps keep the product of step size and step count bounded.
The leakage result allows smooth nonconvex losses.}
Under the theorem's noise scaling and regularity conditions, capacity is of order \(n^2\) when the declared class contains a persistent replacement signal strong enough for the cap to bind.
A small enough multiple of \(n^2\) draws meets the cap, and a large enough multiple exceeds it.
A replacement can shift the fitted parameter by order \(1/n\), comparable to the training noise.
A release of order \(n^2\) brings sampling uncertainty down to that same scale.

In the fixed-step contraction regime, {training runs longer near a well-conditioned minimum, where fixed-step updates dampen earlier perturbations,} as in privacy amplification by iteration \citep{feldman2018privacy,altschuler2022privacy}.
With the noise scaling of this regime, optimal membership-test power approaches the false-positive rate uniformly over release sizes.
Once the confidential sample is sufficiently large, every release size meets any fixed cap above that rate.
The estimate can still restrict the release because the privacy bound it uses accumulates the cost of every training step (Section~\ref{sec:privacy_theory}).

In the one-step benchmark with a Gaussian decoder, the exact capacity is \(5{,}159\) synthetic records and the accountant-based estimate is \(1{,}603\) at the same power target (Section~\ref{sec:benchmark}).

{Our analysis distinguishes two trade-offs.
The \emph{generator error--sampling error trade-off} arises when both \(\alpha\) and \(\beta\) are fixed.
A smaller noise multiplier \(\sigma\) or more training steps \(T\) can reduce generator error.
If either change raises the power bound, meeting the same cap may require a smaller release \(m\), with more sampling error for downstream analysis.}

{The \emph{fidelity--privacy trade-off} arises when \(\alpha\) is fixed and the power cap \(\beta\) can vary.
For a given fit, releasing more records reduces sampling error and cannot lower membership-test power.
Reducing noise or training longer can likewise improve fidelity while requiring a higher cap.}

\paragraph{Accuracy for downstream analysis.}

We measure distributional fidelity using the Wasserstein-1 distance between the empirical distribution of the released records and the underlying population distribution of the original data.
Under regularity conditions, a bound on this distance decomposes the total error into two parts: the error of the fitted generator and the sampling error of the finite release (Section~\ref{sec:fidelity_main}).
{These terms quantify the generator error--sampling error trade-off at a fixed power cap.}

{For an interior population proportion, our Bernoulli example shows that under the stated training conditions, public sizes \(n\ll m\ll n^2\) preserve the first-order accuracy of the original sample proportion while membership-test power tends to the false-positive rate.
At capacity in the \(n=81\), \(p=1/2\) design, the released proportion's RMSE is \(4.2\%\) above that of the original sample proportion (Sections~\ref{sec:stationary_v3} and~\ref{sec:stationary_study}).}

{In descriptive comparisons at matched nominal power caps, projection-based release sizing yielded higher mean accuracy on MNIST and higher mean macro-F1 on Adult than increasing training noise.
Accuracy was similar on simulated data (Section~\ref{sec:exp_utility}).}

\subsection{Related work}\label{sec:related}

\paragraph{Testing guarantees and training-noise calibration.}
\citet[Theorem~2.4]{wasserman2010statistical} derive a bound on test power given a pure differential privacy (DP) guarantee.
R\'enyi accounting provides bounds that compose across training steps \citep{balle2020hypothesis,mironov2017renyi,birrell2024fixedsize}.
\citet{kulynych2024attack} use attack-risk targets to set the amount of training noise.
Section~\ref{sec:dp_compare} compares the DP power bound with a direct R\'enyi testing envelope.
Our sizing rule uses a power target for the full synthetic release at a given training configuration.

\paragraph{Release size in earlier privacy guarantees.}
\citet[Theorems~4.1--4.3]{wasserman2010statistical} use a pure-DP condition to constrain and choose the number of draws from a smoothed histogram.
\citet{lin2021privacy} derive a size-dependent DP bound for GAN-generated samples under their assumptions and separately study a test of whether a record comes from the training sample or the population.
\citet[Theorem~4.6]{pierquin2025privacy} derive testing bounds that depend on the number of draws for linear regression with Gaussian output perturbation and hidden inputs.
In a related linear setting, \citet{pierquin2026privacy} show that privacy amplification can persist with unlimited draws.

\citet{ge2026observable} study post-hoc Gaussian-DP bounds for specified black-box observations of DP-trained generators.
Their Theorem~2 bounds the distinguishability of a fixed scalar score evaluated on \(m\) independent draws from a shared fit.
Its approximation error stays small only while \(m\) is much smaller than the effective latent dimension of the generator.
An attacker with the entire release can calculate those scores and use information the scores discard.
A bound for the score sequence alone therefore leaves open the strongest attack on the full records.
For NoisySGD-trained generators, our analysis characterizes how the optimal power available from the full synthetic dataset varies with its size, estimates capacity across declared pairs, and identifies when a finite cap on the number of draws arises.

\paragraph{Membership audits and statistical accuracy.}
Privacy audits and empirical membership studies measure the performance of particular attacks \citep{stadler2022synthetic,carlini2022membership,vanbreugel2023domias,jagielski2020auditing,nasr2021adversary,steinke2023privacy}.
The power of each attack gives a lower bound on ODP at its false-positive rate.
We use attacks to check release-level predictions empirically (Section~\ref{sec:exp_audits}).
\citet{he2023effective} bound the expected \(1\)-Wasserstein distance between the empirical distributions of the original and synthetic records for their differentially private synthesis algorithm.
\citet{awan2025step} develop a one-step correction that preserves the efficiency of parametric summaries, including summaries computed from differentially private fully synthetic data.
We study what accuracy is available when membership power constrains the release size.

Section~\ref{sec:setup} defines the testing problem and capacity.
Section~\ref{sec:method} develops the sizing rule, Section~\ref{sec:theory_main} gives privacy and fidelity guarantees, and Section~\ref{sec:experiments} reports the binary-data and one-step benchmarks, downstream prediction comparisons, and membership audits.

\section{Problem setting}\label{sec:setup}

This section fixes notation, defines optimal disclosure power together with two variants that match how membership attacks are run in practice, and states the calibration problem addressed in the rest of the article.

\subsection{Notation}\label{sec:notation}

We write $n$ for the confidential sample size, $m$ for release size, $p$ for parameter dimension, $r$ for analysis dimension and $d_x$ for record dimension.
The symbols $\Phi$ and $\varphi$ denote the standard normal distribution and density functions.
For vectors and matrices, $\|\cdot\|_2$ and $\|\cdot\|_{\mathrm{op}}$ are Euclidean and operator norms.
Further, $\lambda_{\max}$ is the largest eigenvalue, $A\preceq B$ denotes Loewner order and $I_p$ is the identity.
We use $[k]=\{1,\ldots,k\}$ and $\mathcal N_r(\mu,\Sigma)$ for an $r$-variate normal law.
For probability laws, $d_{\mathrm{TV}}$ is total variation distance, $D_\lambda(Q\|P)$ is R\'enyi divergence of order $\lambda>1$, and $P^{(m)}$ is the law of $m$ independent draws.
The symbol $\epsilon$ is a small positive constant.

\subsection{Optimal disclosure power}\label{sec:odp_def}

Let \(D_n=(X_1,\ldots,X_n)\) be the confidential data, with records in a sample space \(\mathcal X\subseteq\mathbb R^{d_x}\) drawn from a target law \(P_0\).
A data holder applies a randomized mechanism \(\mathcal M\) to \(D_n\) and publishes the release \(\widetilde D=\mathcal M(D_n)\), here a synthetic dataset.
We also write \(\mathcal M(D)\) for the law of the release when the confidential data are \(D\).
Only \(\widetilde D\) is public, so an attack on a record can use only the law of the release.

A membership attack asks whether a \emph{target} record \(z\) was used.
Fix a background \(D_{n-1}\) of \(n-1\) other records and a \emph{replacement record} \(x'\) that takes the place of \(z\) when \(z\) is absent, with \(z\) and \(x'\) in a support \(\mathcal X_*\subseteq\mathcal X\) that contains more than one record.
The fixed background specifies the information held constant in the test.
From the release alone, the attacker tests
\[
\begin{aligned}
  H_0&:\ \widetilde D\sim P:=\mathcal M\bigl(D^{(0)}\bigr),\qquad D^{(0)}=D_{n-1}\cup\{x'\}\quad(z\text{ absent}),\\
  H_1&:\ \widetilde D\sim Q:=\mathcal M\bigl(D^{(1)}\bigr),\qquad D^{(1)}=D_{n-1}\cup\{z\}\quad(z\text{ present}).
\end{aligned}
\]
We call \((D^{(0)},D^{(1)})\) a \emph{declared pair}, since both datasets are specified in advance.
A test \(\phi\) with values in \([0,1]\) rejects \(H_0\), that is, accuses \(z\) of membership, with probability \(\phi(\widetilde D)\).
Its size \(\mathbb E_P\phi\) is the rate of false accusations, and its power \(\mathbb E_Q\phi\) is the rate at which \(z\) is detected.

\begin{definition}[Optimal disclosure power]\label{def:odp}
At false-accusation level \(\alpha\in(0,1)\), the optimal disclosure power is
\[
  \mathrm{ODP}_\alpha(P,Q)
  :=\sup_{\phi:\,\mathbb E_P\phi\le\alpha}\mathbb E_Q\phi .
\]
For a composite null hypothesis the size constraint holds uniformly over the null class.
A release satisfies \((\alpha,\beta)\)-ODP when its optimal disclosure power at level \(\alpha\) is at most \(\beta\).
\end{definition}

Thus every attack whose false-accusation rate is at most \(\alpha\) detects \(z\) with probability at most \(\beta\).
The constant test \(\phi\equiv\alpha\) has power \(\alpha\) without using the data, so a feasible cap has \(\beta\ge\alpha\), and \(\beta-\alpha\) is the largest advantage the cap permits over this baseline.

A real attacker does not know \(x'\).
Write \(P_{x'}:=\mathcal M(D_{n-1}\cup\{x'\})\) and \(Q_z:=\mathcal M(D_{n-1}\cup\{z\})\).
Two formulations reflect this.
Under \emph{composite-null replacement} the attacker must control the false-accusation rate whatever the replacement record is.
Under \emph{random replacement}, the usual membership-inference game, the replacement record is drawn from \(P_0\):
\begin{equation}\label{eq:odp_wc}
  \mathrm{ODP}^{\mathrm{cn}}_\alpha(z)
  :=\sup\Bigl\{\mathbb E_{Q_z}\phi:\ \sup_{x'\in\mathcal X_*\setminus\{z\}}\mathbb E_{P_{x'}}\phi\le\alpha\Bigr\},
\end{equation}
\begin{equation}\label{eq:odp_rr}
  \mathrm{ODP}^{\mathrm{rr}}_\alpha(z):=\mathrm{ODP}_\alpha\Bigl(\int P_{x'}\,P_0(dx'),\ Q_z\Bigr).
\end{equation}

Uniform pairwise upper bounds cover both replacement formulations (Corollaries~\ref{cor:base_composite} and~\ref{cor:base_mixture}), and the random-replacement statement requires $P_0$ to be supported on $\mathcal X_*$.

\paragraph{Choosing the privacy targets.}
Choose \(\alpha\) to reflect a false-positive rate at which a relevant attacker would operate, and set \(\beta\) to the largest acceptable probability of detecting a true member at that level.
For example, under \((\alpha,\beta)=(0.10,0.30)\), an attack that falsely flags at most \(10\%\) of nonmembers can detect at most \(30\%\) of members.
Thus an attack can detect at most an additional \(20\%\) of members beyond random guessing.

  If attacks at very low false-positive rates are a concern, set a separate power cap at those levels \citep{carlini2022membership,kulynych2024attack}.
  When several targets matter, choose a public release size that meets each cap.

\paragraph{Composite-null and worst-pair protection.}
We calibrate to the worst declared pair rather than to composite-null ODP.
If null laws \(P_{x'}\) approach \(Q_z\) in total variation, every composite-null test has power at most \(\alpha\), so composite-null ODP can equal \(\alpha\) in continuous models even when separated pairs are easy to distinguish.

\paragraph{The calibration problem.}
To produce a synthetic release, the data holder fits a generator to \(D_n\) with a training mechanism and publishes \(m\) independent draws from it.
From now on \(\mathcal M\) denotes the training mechanism and \(\mathcal M^{(m)}\) the release mechanism, and \(\mathrm{ODP}_\alpha(m,\mathcal M)\), \(\mathrm{ODP}^{\mathrm{cn}}_\alpha(m,\mathcal M;z)\) and \(\mathrm{ODP}^{\mathrm{rr}}_\alpha(m,\mathcal M;z)\) are the quantities above for \(\mathcal M^{(m)}\).
For a cap \(\beta\in(\alpha,1)\), the sizes that the trained generator can support are
\begin{equation}\label{eq:capacity_main}
\mathcal C_{\alpha,\beta}(\mathcal M)
=\{m\in\mathbb Z_{\ge0}:\mathrm{ODP}_\alpha(m,\mathcal M)\le\beta
\text{ for every declared pair}\}.
\end{equation}
Power is nondecreasing in \(m\) because a test can ignore extra draws (Proposition~\ref{prop:monotone_closure}).
Thus the feasible counts include zero and every smaller count below any feasible positive count.
Their supremum \(m^\star\in[0,\infty]\) is the \emph{release capacity}.
The choice of backgrounds and replacements determines which records the criterion protects.
The declared class is fixed before applying a public certificate, and the certificate must hold throughout that class.
Section~\ref{sec:benchmark} gives a scalar example in which the capacity can be computed directly.

\section{Method}\label{sec:method}

For a given configuration of noisy stochastic gradient descent (NoisySGD), the aim is to choose the largest release supported by the power cap.
A public upper bound on ODP certifies a count whenever it is at most the cap.
Without such a bound, we estimate power from the effect of replacing one record relative to two sources of uncertainty.
Training produces a random fit shared by all synthetic records, and a finite release adds sampling variation around that fit.
The estimated count is the largest candidate whose power index is at most \(\beta\).

\paragraph{The mechanism (NoisySGD).}\label{sec:mechanism}
Let \(\ell(\theta;x)\) be the per-record training loss of a generator with parameter \(\theta\in\Theta\subseteq\mathbb R^p\), and write \(\widehat\loss_D(\theta):=n^{-1}\sum_{i=1}^n\ell(\theta;X_i)\) for a dataset \(D=(X_1,\ldots,X_n)\).
NoisySGD with fixed-size sampling without replacement starts from a public initialization \(\theta_0\) and runs \(T\) steps of
\begin{equation}\label{eq:noisysgd_main}
  \widetilde\theta_{k+1}
  =\widetilde\theta_k-s\Bigl\{\frac{1}{b}\sum_{i\in\mathcal B_k}\clipR{\nabla_\theta\ell(\widetilde\theta_k;X_i)}
  +\zeta_k\Bigr\},
  \qquad k=0,\ldots,T-1 .
\end{equation}
Here \(s>0\) is the step size.
The minibatch \(\mathcal B_k\) is drawn uniformly from the subsets of \(\{1,\ldots,n\}\) of size \(b<n\), independently across steps.
The map \(\operatorname{clip}_R(v)=v\min\{1,R/\|v\|_2\}\) clips each per-record gradient to norm \(R\).
The noise \(\zeta_k\sim\mathcal N(0,\tilde\sigma^2I_p)\), with \(\tilde\sigma=\sigma R/b\), is drawn independently of everything else.
Clipping bounds the influence of any one record on a step, and the Gaussian noise, scaled to that bound, masks it.
The sampling rate is \(q=b/n\) and \(\sigma\) is the noise multiplier.
We write \(\mathcal M_\sigma\) for this training mechanism, \(\widehat\theta_\sigma=\widetilde\theta_T\) for its output and \(\Omtr\) for its randomness.
The data holder then releases
\begin{equation}\label{eq:release_main}
  \widetilde D_m=(\widetilde X_1,\ldots,\widetilde X_m),
  \qquad
  \widetilde X_j\mid\widehat\theta_\sigma\overset{\mathrm{i.i.d.}}\sim P_{\widehat\theta_\sigma},
\end{equation}
where \(P_\theta\) is the law of a draw from the generator with parameter \(\theta\).
We use the quantities of Section~\ref{sec:odp_def} with \(\mathcal M=\mathcal M_\sigma\).
Unless stated otherwise, bounds on \(\mathrm{ODP}_\alpha(m,\mathcal M_\sigma)\) hold uniformly over the declared pairs.

\paragraph{Public and estimated sizes.}
A release size with a finite-sample guarantee comes from a public upper bound on ODP.
An envelope \(C_\sigma(m)\) that depends only on public inputs gives the largest certified size on the release grid
\begin{equation}\label{eq:public_size_v2}
m_{\mathrm{pub}}=\max\{m\in\mathcal M_{\mathrm{grid}}:C_\sigma(m)\le\beta\},
\end{equation}
with \(m_{\mathrm{pub}}=0\) if no size qualifies.
At this size, the optimal level-\(\alpha\) membership test has power at most \(\beta\) for every declared pair.
When no such envelope is available, we estimate the release size by \(\widehat m\) in the steps below.

\paragraph{Step 1: the radius.}

The training accountant composes privacy bounds across steps and yields an upper power curve \(U_{\mathrm{RDP}}(a)\) for the training output (Lemma~\ref{lem:rdp_envelope}).
We fit a Gaussian power curve under that bound on a public grid \(\mathcal A\subset(0,1)\) where \(U_{\mathrm{RDP}}(a)<1\).
The largest compatible standardized shift is
\begin{equation}\label{eq:nu_main}
  \accRadius:=\min_{a\in\mathcal A}\bigl\{\Phi^{-1}\bigl(U_{\mathrm{RDP}}(a)\bigr)-\Phi^{-1}(a)\bigr\}.
\end{equation}

This accountant radius is computed from the public training settings \((\sigma,q,T)\) and the public level grid.
The radius \(\nu\) in Corollary~\ref{cor:radius_rdp_finite} also allows for the error of the Gaussian comparison and satisfies \(\nu\ge\accRadius\) on the same grid (Proposition~\ref{prop:remainder_decomp}).

\paragraph{Step 2: the training covariance.}
The second step measures how much training noise remains in the output.
Linearizing NoisySGD around its noise-free reference path
\begin{equation}\label{eq:refpath_main}
  \mu_{0,D}:=\theta_0,
  \qquad
  \mu_{k+1,D}:=\mu_{k,D}-s\,\nabla_\theta\widehat\loss_D(\mu_{k,D}),
  \qquad k=0,\ldots,T-1 ,
\end{equation}
with \(H_{D,k}:=\nabla^2_\theta\widehat\loss_D(\mu_{k,D})\) and \(\Psi_{D,T,k+1}:=\prod_{j=k+1}^{T-1}(I_p-sH_{D,j})\), where \(\Psi_{D,T,T}=I_p\), accumulates the injected noise into the covariance
\begin{equation}\label{eq:sigma_main}
  \Sigma_{n,D}:=s^2\tilde\sigma^2\sum_{k=0}^{T-1}\Psi_{D,T,k+1}\Psi_{D,T,k+1}^\top .
\end{equation}

The matrix \(\Psi_{D,T,k+1}\) propagates the noise injected at step \(k\) through the later linearized updates.
These updates can damp or amplify that contribution to the final iterate.
The pairwise Gaussian comparison takes \(\Sigma=\Sigma_{n,D^{(0)}}\) as the common training covariance (Corollary~\ref{cor:train_cmp_route}).
Algorithm~\ref{alg:release} computes \(\Sighat\) from a single reference path on \(D_n\).
It equals \(\Sigma_{n,D_n}\) when every Hessian is computed on the full confidential sample.

\paragraph{Step 3: the release covariance.}
Let \(\Gamma\in\mathbb R^{p\times p}\) be the inverse Fisher information of one synthetic draw at \(\mu_{T,D^{(0)}}\).
Fisher information is the expected outer product of the score, the log-density gradient with respect to the parameter.

For the computation, we use \(\Gamhat=(\widehat F_N+\varrho I_p)^{-1}\), where \(\widehat F_N\) averages the outer products of the scores of \(N\) draws from \(P_{\widehat\theta_\sigma}\) and \(\varrho>0\) is the ridge.

\paragraph{Step 4: the attenuation.}
The fourth step compares the two noise sources.
Let \(\tau_1\ge\cdots\ge\tau_p>0\) be given by
\begin{equation}\label{eq:spectrum_hat_main}
  \Sigma^{-1/2}\Gamma\Sigma^{-1/2}=U\operatorname{diag}(\tau_1^{-1},\ldots,\tau_p^{-1})U^\top,
\end{equation}
with \(U\) orthogonal.
After whitening by the training noise, the \(i\)th direction has training variance one and sampling variance \(1/(\tau_im)\), so \(1/\tau_i\) is the release size at which the two are equal.
The least attenuated direction corresponds to \(\tau_1\), the largest reciprocal eigenvalue in this decomposition.
Its factor for the squared standardized shift is \(\eta_1(m):=\tau_1m/(1+\tau_1m)\).
It equals one half at \(m=1/\tau_1\) and approaches one, the value for an attacker who sees the trained parameter itself.
Here \(\tauhat_1\) and \(\etahat_1\) use \(\Sighat\) and \(\Gamhat\).

\paragraph{Step 5: the estimate.}
The last step converts the cap into a release size.
The computable leakage index and the estimated release size are
\begin{gather}
  \bhat_\sigma(m):=B_\alpha\bigl(\accRadius\sqrt{\etahat_1(m)}\bigr),\label{eq:betahat_main}\\
  \widehat m(\sigma;\alpha,\beta):=\max\bigl\{m\in\mathcal M_{\mathrm{grid}}:\ \bhat_\sigma(m)\le\beta\bigr\},
  \label{eq:mhat_main}
\end{gather}
on a finite public grid \(\mathcal M_{\mathrm{grid}}\subseteq\mathbb Z_{>0}\), with \(\widehat m:=0\) if no grid point qualifies, where
\begin{equation}\label{eq:np_main}
B_a(d):=\Phi\{\Phi^{-1}(a)+d\},\qquad B_0(d):=0,\quad B_1(d):=1.
\end{equation}
Let \(d_\beta:=\Phi^{-1}(\beta)-\Phi^{-1}(\alpha)\), the Gaussian distance at which level-\(\alpha\)
power equals \(\beta\).
If \(\accRadius\le d_\beta\), every size qualifies, because the limiting index $B_\alpha(\accRadius)$ is at most the cap.
Otherwise \(\widehat m\) is the largest grid point with
\begin{equation}\label{eq:mhat_closed}
  m\ \le\ \frac{1}{\tauhat_1}\cdot\frac{d_\beta^2}{\accRadius^{\,2}-d_\beta^2}.
\end{equation}
The estimated release size is the information scale \(1/\tauhat_1\) times a factor set by the cap and the accountant.
The factor grows without bound as \(\accRadius\) approaches \(d_\beta\) from above.
The index is nondecreasing in \(m\), so it also approves all grid counts below \(\widehat m\).
Section~\ref{sec:theory_main} shows when the fitted index gives a valid estimate for the actual release experiment.

\paragraph{The Gaussian picture.}
The construction approximates the attacker's experiment by two Gaussian noise sources.
Suppose \(\widehat\theta_\sigma\) is approximately normal with common covariance \(\Sigma\).
For a pair \((D^{(0)},D^{(1)})\), the mean shift is the change in the reference endpoint, \(\Delta:=\mu_{T,D^{(1)}}-\mu_{T,D^{(0)}}\), with \(\|\Sigma^{-1/2}\Delta\|_2\le\nu\).
Suppose also that, up to the comparison error, a Gaussian observation of \(\theta\) with covariance \(\Gamma/m\) can simulate the \(m\) draws through a randomization independent of \(\theta\).
Under local asymptotic normality, the \(m\) draws and this Gaussian observation carry the same local information about \(\theta\), and the comparison error vanishes at the release sizes covered by Lemma~\ref{lem:asy_release}.
Any test based on the release is therefore a test based on \(\widehat\theta_\sigma\) plus independent noise with covariance \(\Gamma/m\).
The two noise sources add, giving a Gaussian with covariance \(\Sigma+\Gamma/m\) whose mean moves by \(\Delta\) under a replacement.
The most powerful test between its two means depends on their Mahalanobis distance $d_m(\Delta)=\|(\Sigma+\Gamma/m)^{-1/2}\Delta\|_2$, which measures the mean difference in units of the noise, and has power \(B_a(d)\).
The largest distance over shifts with \(\|\Sigma^{-1/2}\Delta\|_2\le\nu\) is \(\nu\sqrt{\eta_1(m)}\), where \(\eta_1(m)\in(0,1)\) is defined in Step~4.
The resulting Gaussian envelope is \(B_\alpha(\nu\sqrt{\eta_1(m)})\).
Algorithm~\ref{alg:release} uses the accountant radius and fitted covariances to evaluate the index without computing \(\Delta\) for any pair.
Appendix~\ref{app:baseline} details this composition.

\begin{algorithm}[!t]

\caption{Estimated release size and public release}
\label{alg:release}
\begin{algorithmic}[1]
\small
\Require confidential data $D_n$, NoisySGD settings $(s,b,T,R,\sigma)$ and initialization $\theta_0$,
level grid $\mathcal A$, release grid $\mathcal M_{\mathrm{grid}}$, target $(\alpha,\beta)$, optional public
uniform envelope $C_\sigma$.
\If{$C_\sigma$ is supplied}
\State $m_{\mathrm{pub}}\gets\max\{m\in\mathcal M_{\mathrm{grid}}:C_\sigma(m)\le\beta\}$, or $0$ if no size qualifies
\Comment{before $D_n$ is used}
\EndIf
\State Train $\widehat\theta_\sigma$ on $D_n$ by \eqref{eq:noisysgd_main}.
\State $\accRadius\gets$ \eqref{eq:nu_main} \Comment{Step 1: public settings only}
\State Run the reference path \eqref{eq:refpath_main}, and compute $\Sighat$ by \eqref{eq:sigma_main},
using full or subsampled empirical Hessians \Comment{Step 2}
\State $\Gamhat\gets(\widehat F_N+\varrho I_p)^{-1}$ from score draws at
$\widehat\theta_\sigma$ \Comment{Step 3: numerical surrogate}
\State $\tauhat_1\gets\tau_1$ of \eqref{eq:spectrum_hat_main} with $(\Sighat,\Gamhat)$ in place of $(\Sigma,\Gamma)$ \Comment{Step 4}
\State $\widehat m\gets$ \eqref{eq:mhat_main}: the largest grid point with
$m\le d_\beta^2/\{\tauhat_1(\accRadius^{\,2}-d_\beta^2)\}$, or the top of the grid if $\accRadius\le d_\beta$
\Comment{Step 5}
\If{$C_\sigma$ is supplied}
\State Publish $m_{\mathrm{pub}}$ independent draws from $P_{\widehat\theta_\sigma}$, none if $m_{\mathrm{pub}}=0$, and keep $\widehat m$ internal.
\Else
\State Return $\widehat m$.
\EndIf
\end{algorithmic}

\end{algorithm}

\section{Theory}\label{sec:theory_main}

In this section, we first characterize the release capacity under bounded training time.
We then study a longer-training regime in which contraction and noise scaling make membership leakage vanish (Section~\ref{sec:privacy_theory}).
We give fidelity bounds for the release in both regimes (Section~\ref{sec:fidelity_main}) and relate ODP to differential privacy and testing bounds from privacy accounting (Section~\ref{sec:dp_compare}).
Finally, we illustrate the results with a simple Bernoulli generator (Section~\ref{sec:stationary_v3}).

\subsection{Leakage and the estimate in two regimes} \label{sec:privacy_theory}

We let \(n\to\infty\), with the tuning quantities indexed by \(n\): the batch size \(b_n\), the sampling rate \(q_n=b_n/n\), the noise multiplier \(\sigma_n\), the clipping radius \(R=R_n\), the horizon \(T_n\) and the coordinate noise \(\tilde\sigma_n=\sigma_nR/b_n\).
The parameter dimension \(p\), the level \(\alpha\) and the cap are fixed.
The background \(D_{n-1}\) is fixed, \(z\) and \(x'\) range over a fixed support \(\mathcal X_*\), and \(\widehat m_n\) is computed by Algorithm~\ref{alg:release} on the confidential data (Appendix~\ref{app:asy_setting}).

The two regimes differ in the effective training time \(s_nT_n\).
Theorem~\ref{thm:asy_nd} treats the case \(s_nT_n\to t<\infty\).
This bounded-time regime covers most practical training runs.
Theorem~\ref{thm:asy_index} studies fixed-step contraction with \(s_nT_n\to\infty\).
Here \(\widehat m_n\) is an estimate of the capacity \(m^\star\), and the theorems evaluate the fixed-size power \(\mathrm{ODP}_\alpha(m,\mathcal M_{\sigma_n})\) at \(m=\widehat m_n\).

Both results use a regular release family with nonsingular Fisher information and consistent covariance estimates (Assumptions~\ref{ass:asy_release} and~\ref{ass:asy_plugin}).
The Gaussian comparison is carried out in all parameter coordinates or in coordinates that determine the release distribution locally.
In the bounded-time regime, the noise multiplier is scaled as \(\sigma_n\approx\sigma_{\mathrm{cal}}q_n\sqrt{T_n}\), keeping the training privacy budget fixed in the limit.
The loss is smooth along the reference path and clipping is inactive there.
Assumptions~\ref{ass:nd_tuning} and~\ref{ass:nd_loss} in Appendix~\ref{app:asymptotic} give the precise conditions and allow nonconvex losses.

\begin{theorem}[Persistent leakage and a valid estimate under bounded training time]\label{thm:asy_nd}
Let \(0<\alpha<1/2\), \(\alpha<\beta<1\) and \(d_\beta:=\Phi^{-1}(\beta)-\Phi^{-1}(\alpha)\), and let \(\widehat m_n\) be the estimated release size \eqref{eq:mhat_main} computed by Algorithm~\ref{alg:release}.
Suppose Assumptions~\ref{ass:asy_release}--\ref{ass:nd_loss} hold, with \(\nu_\infty\ne d_\beta\).
Then:
\begin{enumerate}[label=(\roman*)]
\item \emph{Upper bound.}
For fixed \(0<\kappa_{\mathrm{lo}}\le\kappa_{\mathrm{hi}}<\infty\), uniformly over the declared pairs and over the release sizes with \(\kappa_{\mathrm{lo}}\le m\tau_1\le\kappa_{\mathrm{hi}}\), as \(n\to\infty\),
  \[
    \mathrm{ODP}_\alpha(m,\mathcal M_{\sigma_n})
    =B_\alpha\bigl(\|(\Sigma+\Gamma/m)^{-1/2}\Delta\|_2\bigr)+o(1)
    \ \le\ B_\alpha\bigl(\nu\sqrt{\eta_1(m)}\bigr)+o(1),
  \]
  where \(\nu\) tends to \(\nu_\infty\).
\item \emph{Lower bound.}
For every \(c_0>0\) there is a constant \(d_{\mathrm{lo}}>0\), given in \eqref{eq:nd_dlo}, such that, uniformly over the declared pairs whose signal \(c_{\mathrm{sig}}\), the gradient difference of \(z\) and \(x'\) averaged along the reference path \eqref{eq:nd_signal}, is at least \(c_0\),
  \[
    \mathbb P\bigl\{\mathrm{ODP}_\alpha(\widehat m_n,\mathcal M_{\sigma_n})\ \ge\ B_\alpha(d_{\mathrm{lo}})-\epsilon\bigr\}\ \xrightarrow{n \to \infty}\ 1
    \qquad\text{for every }\epsilon>0,
  \]
  and \(B_\alpha(d_{\mathrm{lo}})>\alpha\).
\item \emph{Validity.}
Uniformly over the declared pairs, as $n \to \infty$,
  \[
    \mathrm{ODP}_\alpha\bigl(\widehat m_n,\mathcal M_{\sigma_n}\bigr)\ \le\ \beta+o_{\mathbb P}(1).
  \]
\end{enumerate}
\end{theorem}

Part (i) identifies the power at release sizes of order \(1/\tau_1\).
For pairs whose signal \(c_{\mathrm{sig}}\) does not vanish, parts (ii) and (iii) show that the power at the estimated size stays above \(\alpha\) and asymptotically respects the cap.
The radius and directional maximizations can make the upper envelope in part (i) conservative.

For intuition, over bounded training time, a replacement can produce an endpoint shift of order \(1/n\), the same order as the training standard deviation (Lemma~\ref{lem:nd_shift}).
Since \(\tau_1\asymp n^{-2}\), at a release size of order \(n^2\), the attenuation factors are bounded away from both zero and one (Lemma~\ref{lem:nd_transfer}).
The next result gives a public count on this scale.
Establishing that the capacity itself has this order also requires a pair whose signal is strong enough to cross the cap (Remark~\ref{rem:nd_necessary}).
Bounded training time also leaves an optimization term in the fidelity bound of Theorem~\ref{thm:main_fidelity}.

\begin{corollary}[Capacity with bounded training time]\label{cor:public_capacity}
Under the conditions of Theorem~\ref{thm:asy_nd}, assume the upper Fisher bound \(j_+\) is public and fix a public \(K_\Delta>2t(R-\delta_{\mathrm{clip}})e^{tL_2}\), with the constants of Appendix~\ref{app:asy_nondegenerate}.
For all sufficiently large \(n\), the public size
\[
   m_{\mathrm{pub},n}=\left\lfloor \frac{d_\beta^2 n^2}{4j_+K_\Delta^2}\right\rfloor
\]
satisfies the cap uniformly over the declared pairs.
Fix \(c_0>0\) and let \(d_{\mathrm{sig}}:=c_0e^{-tL_2}/(R\sigma_{\mathrm{cal}})\), the first factor of \(d_{\mathrm{lo}}\) in \eqref{eq:nd_dlo}.
If the class contains a pair with \(c_{\mathrm{sig}}\ge c_0\) for each sufficiently large \(n\) and \(d_{\mathrm{sig}}>d_\beta\), then \(m^\star=\Theta(n^2)\).
More precisely, \(m^\star/(x_n n^2)\xrightarrow{n \to \infty}1\), where \(x_n\) is the crossing of \(d_\beta^2\) by the worst-pair Gaussian squared distance at size \(xn^2\), interpolated to positive real \(x\).
\end{corollary}

The constant \(x_n\) characterizes capacity through the population covariance and the actual replacement shifts.
The displayed public size uses bounds on those quantities.
The estimated size uses the accountant radius in place of the worst-pair shift.

\begin{remark}[Upper capacity bound and the scale of the estimate]\label{rem:nd_necessary}
The following argument gives the upper capacity bound in Corollary~\ref{cor:public_capacity} and shows that the estimate selects a size of the same order as the capacity.
Fix \(c_0>0\) and let \(d_{\mathrm{sig}}\) be as in Corollary~\ref{cor:public_capacity}.
Suppose that \(d_{\mathrm{sig}}>d_\beta\).
Then there is a constant \(C_\dagger<\infty\), given in Appendix~\ref{app:proof_thm_nd}, such that for all sufficiently large \(n\), every release of size \(m\ge C_\dagger n^2\) has \(\mathrm{ODP}_\alpha(m,\mathcal M_{\sigma_n})>\beta\) for every declared pair with \(c_{\mathrm{sig}}\ge c_0\).
If the declared class contains such a pair, then the capacity of \eqref{eq:capacity_main} satisfies \(m^\star<C_\dagger n^2\).
Moreover \(\nu_\infty\ge d_{\mathrm{sig}}>d_\beta\), so the estimate binds and, with probability tending to one, selects a size of the same order \(n^2\).
Whether such pairs exist depends on the data through \(c_{\mathrm{sig}}\), which is computable from the reference path.
\end{remark}

The second regime keeps the same release and plug-in assumptions and changes the training schedule and curvature conditions (Appendix~\ref{app:asy_contraction}).
The noise scaling keeps the training privacy budget fixed, makes injected noise dominate minibatch noise, and lets the coordinate scale \(\tilde\sigma_n\) vanish (Assumption~\ref{ass:asy_tuning}).
With \(T_n\to\infty\) at a fixed step size, the effective training time diverges.
A well-conditioned Hessian and inactive clipping ensure that reference updates contract toward the optimum (Assumption~\ref{ass:asy_loss}).

\begin{theorem}[Vanishing leakage and a conservative estimate under contraction] \label{thm:asy_index}
Let \(\alpha\), \(\beta\), \(d_\beta\) and \(\widehat m_n\) be as in Theorem~\ref{thm:asy_nd}.
Suppose Assumptions~\ref{ass:asy_release}, \ref{ass:asy_plugin}, \ref{ass:asy_tuning} and~\ref{ass:asy_loss} hold.
Let \(\mathrm{ODP}^\star_\alpha(m)\) be any of the following three disclosure powers of a release of size \(m\) by \(\mathcal M_{\sigma_n}\): the power \(\mathrm{ODP}_\alpha(m,\mathcal M_{\sigma_n})\) of a declared pair, the power \(\mathrm{ODP}^{\mathrm{cn}}_\alpha(m,\mathcal M_{\sigma_n};z)\) under composite-null  replacement, and, if \(P_0\) is supported on \(\mathcal X_*\), the power \(\mathrm{ODP}^{\mathrm{rr}}_\alpha(m,\mathcal M_{\sigma_n};z)\) under random replacement.
Here \(\star\) denotes the selected criterion.
Then, uniformly over the declared pairs and the targets \(z\in\mathcal X_*\),
\[
  \sup_{m\ge1}\mathrm{ODP}^\star_\alpha(m)\ \xrightarrow{n \to \infty}\ \alpha .
\]
In particular, \(\mathrm{ODP}^\star_\alpha(\widehat m_n)\le\beta\) for all sufficiently large \(n\), so the estimate is valid in each of the three senses.
Let \(m_{\max,n}\) be the largest point of the release grid.
Moreover:
\begin{enumerate}[label=(\roman*)]
\item if \(\nu_\infty<d_\beta\), then \(\widehat m_n=m_{\max,n}\) for all sufficiently large \(n\),
\item if \(\nu_\infty>d_\beta\), then \(\widehat m_n<m_{\max,n}\) with probability tending to one, and \(\widehat m_n\xrightarrow{n \to \infty}\infty\) in probability.
\end{enumerate}
\end{theorem}

Informally, Theorem~\ref{thm:asy_index} shows that, under contraction, membership-test power approaches that of random guessing for every release size in all three testing formulations.
The reason is a mismatch between the training dynamics and the accountant.
The contraction coefficient \(\rho:=\max\{|1-sh_-|,|1-sh_+|\}<1\) is determined by the step size and the Hessian bounds of Assumption~\ref{ass:asy_loss}.
Each step reduces the effect of earlier noise on the reference path by this factor.
As a result, the trained parameter forgets all but about \(1/(1-\rho^2)\) of the \(T_n\) noisy steps.
The whitened shift of a declared pair is at most of order \(q_n/\{(1-\rho)\sigma_n\}\) and tends to zero (Appendix~\ref{app:proof_thm1}).
The accountant still composes all \(T_n\) steps, leaving its radius \(\nu_\infty\) positive.

This limiting result is qualitatively consistent with privacy amplification by iteration and last-iterate privacy bounds for noisy gradient descent that stop growing with the number of steps \citep{feldman2018privacy,chourasia2021differential,altschuler2022privacy,ye2022differentially}.
The diverging-time analysis explains why contraction can make leakage vanish, but is not intended as a practical release bound.

For the estimate, the theorem gives validity but not sharpness, because the capacity \(m^\star\) is infinite for all sufficiently large \(n\), yet the estimate restricts the release when \(\nu_\infty>d_\beta\).
The restriction costs little, because \(\widehat m_n\) still grows on the scale \(1/\tauhat_1\) (Appendix~\ref{sec:joint_regime}), so the finite-release term of the fidelity bound in Theorem~\ref{thm:main_fidelity} vanishes.

\subsection{Fidelity of the release}\label{sec:fidelity_main}

We measure how closely the release represents \(P_0\) using the Wasserstein-1 distance \(W_1(P,Q)=\sup_f|\mathbb E_P f-\mathbb E_Q f|\), with the supremum over \(1\)-Lipschitz functions.
The same distance controls changes in expected losses that are Lipschitz in the record.
Write \(\loss(\theta)=\mathbb E_{X\sim P_0}\ell(\theta;X)\) for population loss, \(\theta_\star=\arg\min_{\theta\in\Theta}\loss(\theta)\) for its minimizer, and \(\loss^*=\loss(\theta_\star)\).

Theorem~\ref{thm:main_fidelity} adds Assumption~\ref{ass:fid_path} (Appendix~\ref{app:fidelity_theory}) to the two training regimes.
Records are independent draws from \(P_0\), and the training loss conditions hold with probability tending to one.
The population minimizer lies inside the training ball, where \(\loss^*=0\) and \(\nabla\loss\) is \(\Lsm\)-Lipschitz.
The bound \(W_1(P_0,P_\theta)\le C_W\sqrt{\loss(\theta)}\) then gives \(P_{\theta_\star}=P_0\) and transfers population loss to distributional error.
Related bounds for flow matching allow a smoothing bias \citep[Theorem~1]{kunkel2025flow}.
For diffusion models, score matching gives bounds with a logarithmic factor and vanishing remainder terms \citep{oko2023diffusion}.
With the contraction coefficient \(\rho\), define
\[
  r_n(\sigma):=r_K\rho^{T_n}
  +s\tilde\sigma_n\Bigl\{\frac{p+\log T_n}{1-\rho^2}\Bigr\}^{1/2}
  +n^{-1/2},
  \qquad \tilde\sigma_n=\frac{\sigma_nR}{b_n},
\]

The probabilities \(\mathbb P_{D,\Omtr}\) and \(\mathbb P_{D,\Omtr,\mathrm{syn}}\) refer to the joint law of the confidential data and training randomness, with synthetic draws included in the second.
Write \(\widehat P_m\) for the empirical distribution of the \(m\) released records.
For downstream analysis, \(\taskclass\) is a class of rules with losses uniformly Lipschitz in the record (Assumption~\ref{ass:lip}).
The term \(\taskerror{m}\) bounds excess risk under \(P_\theta\) for a rule fitted to \(m\) draws, uniformly over \(\theta\in K\) (Theorem~\ref{thm:downstream_gap}).

\begin{theorem}[Fidelity of the released data]\label{thm:main_fidelity}
Suppose Assumption~\ref{ass:fid_path} holds, in the tuning regime of Theorem~\ref{thm:asy_nd} or in that of Theorem~\ref{thm:asy_index}.
Then, with probability tending to one,
\[
\begin{aligned}
  \|\widehat\theta_\sigma-\theta_\star\|_2
  &\le r_K\rho^{T_n}+\mathcal O_{\mathbb P_{D,\Omtr}}\Bigl(s\tilde\sigma_n\Bigl\{\frac{p+\log T_n}{1-\rho^2}\Bigr\}^{1/2}+n^{-1/2}\Bigr),\\
  W_1(P_0,P_{\widehat\theta_\sigma})
  &\le C_W\Bigl(\frac{\Lsm}{2}\Bigr)^{1/2}\|\widehat\theta_\sigma-\theta_\star\|_2
  =\mathcal O_{\mathbb P_{D,\Omtr}}\bigl(r_n(\sigma)\bigr).
\end{aligned}
\]
If \(d_x\ge3\) and \(P_\theta\) is supported on a fixed compact set for every \(\theta\in K\), then for the empirical release \(\widehat P_m\),
\[
  W_1(P_0,\widehat P_m)
  =\mathcal O_{\mathbb P_{D,\Omtr,\mathrm{syn}}}
  \!\left(r_n(\sigma)+m^{-1/d_x}\right).
\]
Moreover, under Assumption~\ref{ass:lip}, the excess downstream risk of an empirical-risk minimizer over \(\taskclass\) fitted to the release is \(\mathcal O_{\mathbb P}\{r_n(\sigma)+\taskerror{m}\}\).
\end{theorem}

\begin{remark}[Feasible tuning and the rate]\label{rem:rn_regimes}
\emph{Regime of Theorem~\ref{thm:asy_nd}.}
Fix \(R\), \(t>0\) and \(\sigma_{\mathrm{cal}}>0\), and take \(b_n=\lfloor qn\rfloor\), \(T_n=\lceil n^{1+a}\rceil\), \(s_n=t/T_n\) and \(\sigma_n=\sigma_{\mathrm{cal}}q_n\sqrt{T_n}\) with \(0<q<1\) and \(a>0\).
Parts (i)--(v) of Assumption~\ref{ass:nd_tuning} then hold up to the convergence of the accountant radius, \(s_n\tilde\sigma_n^2=t R^2\sigma_{\mathrm{cal}}^2/n^2\), and
\[
  r_n(\sigma_n)=r_K\Bigl(1-\frac{th_-}{T_n}\Bigr)^{T_n}+\sigma_{\mathrm{cal}}\Bigl\{\frac{tR^2(p+\log T_n)}{2h_-}\Bigr\}^{1/2}\frac{1+o(1)}{n}+n^{-1/2}
  \ \xrightarrow{n \to \infty}\ \ r_Ke^{-h_-t}:
\]
the last two terms vanish and the optimization remainder does not.

\emph{Regime of Theorem~\ref{thm:asy_index}.}
Fix \(s<2/h_+\), and take \(b_n=C_bn^{\varpi}\le\bar qn\), \(\sigma_n=C_\sigma n^{a}\) and \(R_n=R_0\log b_n\) with \(0<\varpi\le1\) and \(\varpi/2<a<\varpi\), and \(T_n\asymp\sigma_n^2/q_n^2\asymp n^{2+2a-2\varpi}\), as a binding estimate requires (Remark~\ref{rem:asy_status}).
Then \(\sigma_n^2/b_n\asymp n^{2a-\varpi}\to\infty\) and \(\tilde\sigma_n\asymp n^{-(\varpi-a)}\log n\to0\), parts (i)--(iii) and (v) of Assumption~\ref{ass:asy_tuning} hold, \(\rho^{T_n}\) is exponentially small, and
\[
  r_n(\sigma_n)\asymp n^{-(\varpi-a)}(\log n)^{3/2}\ \xrightarrow{n \to \infty}\ 0.
\]
A fixed radius removes one factor \(\log n\).
\end{remark}

In the regime of Theorem~\ref{thm:asy_nd}, Assumption~\ref{ass:fid_path} additionally requires the empirical Hessian to lie between \(h_-I_p\) and \(h_+I_p\) on the ball \(K\) containing the reference path.
The leakage theorem does not require this curvature, but it gives the contraction coefficient \(\rho\) in \(r_n(\sigma)\).
The clipping radius stays fixed in this regime because the path must remain in \(K\), as Assumption~\ref{ass:nd_loss} ensures through \(r_K>t(R-\dclip)\).

The terms in \(r_n(\sigma)\) measure optimization error, injected noise, and sampling error in the empirical minimizer.
The first, \(r_K\rho^{T_n}\), is the optimization remainder.
The reference path approaches the empirical minimizer geometrically, so this term vanishes in the regime of Theorem~\ref{thm:asy_index} but tends to \(r_Ke^{-h_-t}\) in that of Theorem~\ref{thm:asy_nd} (Remark~\ref{rem:rn_regimes}).
The second is the injected noise accumulated over about \(1/(1-\rho^2)\) effective steps, and it grows with \(\sigma\).
The third is the statistical error of the empirical minimizer.
It is absent when \(\nabla_\theta\ell(\theta_\star;X)=0\) almost surely, and the bound does not require fresh minibatches.
In the bounded-time design, the calibration \(\sigma_n=\sigma_{\mathrm{cal}}q_n\sqrt{T_n}\) ties noise to the horizon.
Increasing \(t\) shrinks \(r_Ke^{-h_-t}\) and raises the noise term in proportion to \(t^{1/2}\), with the other factors in Remark~\ref{rem:rn_regimes} fixed.

\paragraph{Release size and fidelity.}
Under Theorem~\ref{thm:main_fidelity}, let \(M=\widehat m>0\) be chosen before sampling and draw \(M\) independent rows given \((\widehat\theta_\sigma,M)\).
For either fidelity criterion the error obeys
\begin{equation}\label{eq:tradeoff_main}
  \mathcal E(\sigma,M)=\mathcal O_{\mathbb P}\{r_n(\sigma)+r(M)\},
\end{equation}
with \(r(m)=m^{-1/d_x}\) for Wasserstein distance and \(r(m)=\taskerror{m}\) for downstream risk, under the stated uniform sampling and learning bounds.
{At fixed \(\alpha\) and \(\beta\), these two terms describe the generator error--sampling error trade-off.}
A larger \(\sigma\) increases the injected-noise term of \(r_n(\sigma)\) and lowers the accountant radius, which may allow a larger release and reduce \(r(\widehat m)\).
These competing effects can produce a U-shaped error bound in \(\sigma\), so \(\sigma\) can be tuned to minimize the bound.

{At a fixed fit, the fidelity--privacy trade-off arises because tightening a binding cap lowers the release-size cutoff in \eqref{eq:mhat_closed} and can increase the sampling-error term.}
Training-only calibration can meet a tighter cap by raising \(\sigma\), which increases the injected-noise term in \(r_n(\sigma)\).

\subsection{Testing bounds from privacy accounting}\label{sec:dp_compare}

ODP can also be connected with other privacy guarantees of training alone.
We first show that differential privacy implies a bound on ODP for every declared pair, and then give a sharper bound from a R\'enyi accountant.

\begin{proposition}[Differential privacy implies an ODP bound]\label{prop:dp_to_operational}
Let \((D,D')\) be a declared pair, with \(D=D^{(0)}\) and \(D'=D^{(1)}\).
If \(\mathcal M\) satisfies the \((\varepsilon,\delta)\)-DP inequalities for this pair in both directions, then \(\mathrm{ODP}_\alpha(\mathcal M(D),\mathcal M(D'))\le e^\varepsilon\alpha+\delta\) for every \(\alpha\in(0,1)\).
Record-level \((\varepsilon,\delta)\)-DP for neighboring datasets of the same size that differ by replacement of one record \citep{dwork2006calibrating,dong2022gaussian} gives this condition for every declared pair.
\end{proposition}

This bound depends only on the training guarantee, so it applies at every release size and cannot yield a finite capacity.
At the budgets of all three studies in Section~\ref{sec:exp_utility}, the factor \(e^\varepsilon\) makes the DP bound exceed one.
Meeting the cap \(\beta=0.30\) at \(\alpha=0.05\) through differential privacy alone requires \(\varepsilon\le\log 6\approx1.8\), and thus much more training noise.
Converting a R\'enyi accountant to a single \((\varepsilon,\delta)\) summary loses information, and the accountant itself gives a sharper bound of the same kind.

\paragraph{A direct testing bound from the accountant.}
Let $\operatorname{Ber}(u)$ denote the Bernoulli law of mean $u$.
Let \(\mathcal R^{(T)}_\lambda\), \(\lambda\in\Lambda_{\mathrm{acc}}\), be the accountant's bounds on the R\'enyi divergences of order \(\lambda\) between the training laws for the two datasets in a declared pair after \(T\) steps.
A symmetric R\'enyi accountant provides an upper bound without imposing a Gaussian terminal law.
Define
\begin{equation}\label{eq:binary_rdp_v2}
U_{\mathrm{bin}}(a)=\sup\left\{u\in[a,1]:
\begin{array}{l}
D_\lambda(\operatorname{Ber}(u)\|\operatorname{Ber}(a))\le\mathcal R^{(T)}_\lambda,\\
D_\lambda(\operatorname{Ber}(a)\|\operatorname{Ber}(u))\le\mathcal R^{(T)}_\lambda
\quad\text{for all }\lambda\in\Lambda_{\mathrm{acc}}
\end{array}\right\}.
\end{equation}

\begin{proposition}[Direct R\'enyi testing envelope]\label{prop:binary_rdp_v2}
If the training laws satisfy the accountant bounds in both ordered directions, then every public fixed-size synthetic release satisfies $\mathrm{ODP}_\alpha(m,\mathcal M_\sigma)\le U_{\mathrm{bin}}(\alpha)$.
\end{proposition}

The proof applies data processing to the rejection indicator of a membership test \citep{balle2020hypothesis}.
With the same training accountant, one can examine the effect of converting its output to a DP summary or calibrating a Gaussian radius.
A finite synthetic release also limits how much of the training signal the attacker can observe.

\subsection{Example: a Bernoulli generator with sharp capacity}\label{sec:stationary_v3}

Can a public size have order-sharp protection when the generator is also consistent?
Consider binary records, the loss \((\theta-X)^2/2\), and the Bernoulli decoder \(P_\theta=\operatorname{Ber}(\pi(\theta))\), where \(\pi\) projects onto \([\iota,1-\iota]\) for a public \(0<\iota<1/2\).
Train by \eqref{eq:noisysgd_main} with \(\theta_0\in[0,1]\) and clipping radius \(R>1\).
In this model we also allow the full batch \(b_n=n\).
For \(n\ge2\) take \(0<s_n<1\), with
\[
 s_n\to0,\quad ns_n\to0,\quad s_nT_n\to\infty,\quad
 \log T_n=o(n^2),\quad q_n\to q\in(0,1],\quad
 \sigma_n=\kappa q_n/\sqrt{s_n},
\]
where \(\kappa>0\).
Replacements range over every binary background of size \(n-1\) and both orders of the pair.

\begin{theorem}[Sharp capacity of the Bernoulli generator]\label{thm:stationary_v3}
Let \(0<\alpha<\beta<1\), \(v_*=\kappa^2R^2/2\) and suppose \(d_\beta<v_*^{-1/2}\).
The true capacity and the largest size certified by the public count-based bound in Appendix~\ref{app:stationary_v3} both satisfy
\[
   \frac{m}{n^2}\ \xrightarrow{n \to \infty}\
   u_\beta:=\frac{\iota(1-\iota)}{d_\beta^{-2}-v_*}.
\]
For every fixed \(0<u<u_\beta\), the public size \(\lfloor un^2\rfloor\) meets the cap eventually, and its worst-pair power converges to \(B_\alpha(\{v_*+\iota(1-\iota)/u\}^{-1/2})>\alpha\).
For every \(u>u_\beta\), the cap is violated for all sufficiently large \(n\).
If \(X_1,\ldots,X_n\) are independent \(\operatorname{Ber}(p)\) records with \(p\in[\iota,1-\iota]\), the empirical release at any public \(m\to\infty\) satisfies
\[
 W_1\bigl(\operatorname{Ber}(p),\widehat P_m\bigr)
 =O_{\mathbb P}\bigl(n^{-1/2}+(1-s_n)^{T_n}+m^{-1/2}\bigr).
\]
\end{theorem}

Although effective training time diverges as in Theorem~\ref{thm:asy_index}, the comparison variance here stays asymptotic to \(v_*/n^2\), so the membership signal persists while the generator becomes consistent.
At the capacity, the release sampling error is of order \(1/n\), smaller than the statistical error of the original \(n\) records.

\paragraph{First-order accuracy at public release sizes.}
Under Theorem~\ref{thm:stationary_v3} with independent \(\operatorname{Ber}(p)\) training records, \(p\in(\iota,1-\iota)\), and \((1-s_n)^{T_n}=o(n^{-1/2})\), every public size with \(m_n/n\to\infty\) and \(\limsup m_n/n^2<u_\beta\) is certified for all sufficiently large \(n\).
The released proportion satisfies \(\sqrt n(\widehat p_{m_n}-p)\Rightarrow\mathcal N(0,p(1-p))\), the same limit as the original proportion (Appendix~\ref{app:stationary_v3}).
Membership power tends to \(\alpha\) when \(m_n/n^2\to0\) and stays strictly between \(\alpha\) and \(\beta\) when \(m_n/n^2\to u\in(0,u_\beta)\).

\section{Numerical studies}\label{sec:experiments}

\subsection{Capacity and fidelity in the multistep Bernoulli model}\label{sec:stationary_study}

\begin{figure}[!htbp]
\centering
\includegraphics[width=\linewidth]{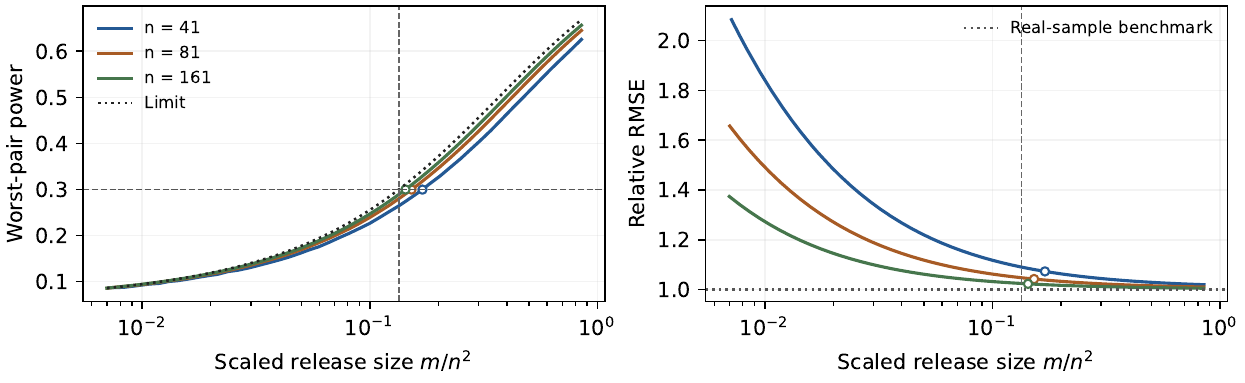}
\caption{Bernoulli releases at false-positive rate \(0.05\).
  Left, worst-pair membership power, with a horizontal line at the cap \(0.30\).
  Right, RMSE of the released proportion divided by the real-sample RMSE \(1/(2\sqrt n)\) at \(p=1/2\).
  The open circles mark the computed capacities for each \(n\).
  The vertical lines mark their common asymptotic reference \(u_\beta\approx0.134\).}
\label{fig:stationary_v3}
\figurealttext{Across the three sample sizes, power rises as scaled release size grows.
  Relative RMSE falls toward the real-sample benchmark of one, with larger samples closer to it at the marked capacities.}
\end{figure}

At \((\alpha,\beta)=(0.05,0.30)\), the asymptotic capacity in the Bernoulli study is approximately \(0.134n^2\).
For \(n=41,81,161\), the computed capacities are \(286\), \(1{,}000\) and \(3{,}716\) rows.
At those sizes, for \(p=1/2\), the RMSE of the released proportion is \(7.3\%\), \(4.2\%\) and \(2.3\%\) above that of the original sample proportion, respectively.
Figure~\ref{fig:stationary_v3} shows the approach to both the capacity and the real-sample accuracy.
We use the full-batch design of Theorem~\ref{thm:stationary_v3} with \(s=n^{-2}\), \(T=\lceil2n^2\log n\rceil\), \(\theta_0=1/2\), \(R=2\), \(\kappa=0.25\) and \(\iota=0.10\).
We enumerate the binary backgrounds and use symmetry for the two replacement directions.
The training comparison error in \eqref{eq:stationary_error} is below \(10^{-2900}\) for all three designs.

At \(n=81\), a matched replace-one audit at \(m=2{,}000\) gives an upper confidence bound of \(0.048\) on the false-positive rate and a lower bound of \(0.417\) on power, which exceeds the cap.
The audit uses independent calibration and evaluation draws from the count experiment.
Appendix~\ref{app:stationary_study} gives the audit counts and integration checks.

\subsection{Exact one-step calibration}\label{sec:benchmark}\label{sec:exact_exp_v2}
A single noisy minibatch step with a Gaussian decoder gives a second benchmark.
At \((\alpha,\beta)=(0.05,0.10)\) and \(q=\sigma=0.5\), the exact public capacity is \(5{,}159\).
A bound that reveals inclusion of the replaced record permits \(2{,}541\) records, and the accountant-based estimate selects \(1{,}603\).
For the binding targets in the study, the zero-background pair attains the hidden-subsample envelope.
Appendix~\ref{app:scalar_certificates_v3} gives the exact mixture calculation, the comparison with the same-accountant testing bounds, and the matched audit.

\subsection{Neural calibration and utility}\label{sec:neural_results_v3}\label{sec:exp_utility}
We train conditional flow-matching generators on MNIST (\(n=60{,}000\)) and Adult (\(n=10{,}000\)), and a conditional variational autoencoder on simulated tabular data (Simu, \(n=5{,}000\)).
We measure downstream classification accuracy on MNIST and Simu and macro-F1 on Adult.
Preprocessing, architectures, NoisySGD settings, and the computation of \(\widehat m\) are described in Appendix~\ref{sec:exp_setup}.

MNIST uses the clipping radius \(R=7\) for the cap \(0.30\) and \(R=3\) for \(0.10\).
The accountant gives \(\accRadius=1.30\), \(7.54\) and \(1.43\) for MNIST, Adult and Simu, and the DP conversion gives \(\varepsilon=5.79\), \(57.2\) and \(5.65\) at \(\delta=1/n\).
At the training noise levels used here, the DP bound \(e^\varepsilon\alpha+\delta\) exceeds one for all three datasets.
At \(\alpha=0.05\), the direct R\'enyi bounds are \(0.400\), \(1.000\), and \(0.422\), all above both caps.
The DP-only baseline therefore needs larger noise multipliers (Table~\ref{tab:same_noise}).

Because the \(p\times p\) covariances are too large to form for these networks, we restrict \(\Sighat\) and \(\Gamhat\) to an eight-dimensional subspace spanned by four Hessian and four Fisher directions from the reference path.
Table~\ref{tab:utility} reports the largest grid sizes that satisfy each membership-power cap in this approximation.
These sizes are estimates.

As \(m\to\infty\), the index tends to \(B_\alpha(\accRadius)\), which is \(0.36\) for MNIST, \(0.42\) for Simu, and essentially one for Adult.
All three limits exceed both caps, so the cap binds.
For MNIST, the estimated size at cap \(0.30\) is \(35{,}481\)--\(44{,}668\) images, or \(59\%\)--\(74\%\) of the training sample.
At cap \(0.10\), it is \(7{,}079\)--\(7{,}943\) images.
The Adult and Simu sizes are sensitive to the Fisher ridge.
Increasing it from \(10^{-6}\) to \(10^{-4}\) reduces them by factors of \(35\) to \(100\) (Table~\ref{tab:adult_simu_ridge}).
\begin{table}[!t]
\centering
\small
\caption{Estimated maximum release sizes and downstream utility at two caps on membership-test power.
  Classifiers are trained on the release and scored on the real test set (mean $\pm$ sd over 3 private seeds, each seed averaged over 5 classifier seeds).}
\label{tab:utility}
 \resizebox{\linewidth}{!}{%
\begin{tabular}{@{}llccccccc@{}}
\toprule
& & \multicolumn{3}{c}{Projected sizing} & \multicolumn{2}{c}{DP-only} & & \\
\cmidrule(lr){3-5}\cmidrule(lr){6-7}
Dataset (metric) & $\beta$ & Estimated max.~\(\widehat m\) & Evaluated size \(m\) & Utility &
Same size \(m\) & All \(n\) & Direct LDP & Real data \\
\midrule
\multirow{2}{*}{MNIST (accuracy)} & 0.30 & \multicolumn{2}{c}{\(35{,}481\)--\(44{,}668\)} & $0.743\pm0.008$ & $0.566\pm0.058$ & $0.559\pm0.054$ & $\le0.12$ & \multirow{2}{*}{0.987} \\
 & 0.10 & \multicolumn{2}{c}{\(7{,}079\)--\(7{,}943\)} & $0.711\pm0.007$ & $0.614\pm0.028$ & $0.461\pm0.031$ & $\le0.11$ & \\
\midrule
\multirow{2}{*}{Adult, $n=10000$ (F1)} & 0.30 & \((4.5\text{--}5.0)\times10^{7}\) & \multirow{2}{*}{\(10{,}000\)} & \multirow{2}{*}{$0.689\pm0.024$} & \multicolumn{2}{c}{$0.650\pm0.081$} & \multirow{2}{*}{0.430} & \multirow{2}{*}{0.788} \\
 & 0.10 & \((4.5\text{--}5.0)\times10^{6}\) & & & \multicolumn{2}{c}{$0.490\pm0.059$} &  & \\
\midrule
\multirow{2}{*}{Simu, $n=5000$ (accuracy)} & 0.30 & \((2.8\text{--}3.2)\times10^{10}\) & \multirow{2}{*}{\(5{,}000\)} & \multirow{2}{*}{$0.768\pm0.029$} & \multicolumn{2}{c}{$0.752\pm0.030$} & \multirow{2}{*}{0.50} & \multirow{2}{*}{0.999} \\
 & 0.10 & \((1.3\text{--}1.4)\times10^{9}\) & & & \multicolumn{2}{c}{$0.731\pm0.026$} &  & \\
\bottomrule
\end{tabular}}
 \par\smallskip\parbox{\linewidth}{\footnotesize For each fit, \(\widehat m\) is the largest grid size for which the projected Gaussian power index at false-positive rate \(\alpha=0.05\) is at most \(\beta\). Values summarize three fits. Utility is evaluated at \(m=\widehat m\) for MNIST and \(m=n\) for Adult and Simu at both caps. DP-only at the same size uses the same counts seed by seed. The all-records column uses the public size \(n\), so the two DP-only columns coincide for Adult and Simu. Direct LDP (local differential privacy) perturbs every record once, by pixelization or a discrete cosine transform mechanism for MNIST and by the piecewise mechanism with randomized response for tables, and is evaluated on the full data. Real data: a classifier trained on \(n\) real records (10{,}000 for MNIST). Adult accuracy of ODP: \(0.786\pm0.003\).}
\end{table}

Table~\ref{tab:utility} compares projected sizing with DP-only calibration at the same caps.
Projected sizing gives higher mean utility on MNIST and Adult at both caps.
The two calibrations are similar on Simu, while direct local perturbation leaves little utility on all three datasets.
With only three private-training seeds and large DP-only variation on Adult, these comparisons are descriptive (Appendix~\ref{app:exp_utility}).

\subsection{Membership audits}\label{sec:exp_audits}
Membership audits provide a complementary check.
At false-positive rate \(\alpha\), an attack's true-positive rate (TPR) is a lower bound on ODP.
A TPR above the cap would rule out that target, but a weak attack cannot establish that the cap holds.
We apply a nearest-distance attack \citep{chen2020gan} to a declared pair of typical records in each of the Adult and MNIST designs of Table~\ref{tab:utility}.
The attack sees only the released records.
We use \(200\) training runs per hypothesis on Adult and \(50\) on MNIST, and measure the false-positive rate on separate null runs.
Table~\ref{tab:audit_main} reports selected sizes.
For most reported sizes, the TPR does not exceed the index evaluated at the measured false-positive rate.
At the remaining sizes, the index lies within the TPR confidence interval.
These results are consistent with the index bounding this attack's power.
On Adult, the index at level \(0.05\) rises from \(0.051\) at \(m=10^3\) to \(0.128\) at \(m=10^7\), while the AUC stays near \(0.53\).

\begin{table}[!t]
\centering
\caption{Membership audits with a nearest-distance attack on one declared pair, at selected release sizes.
  \(\bhat(a)\) is the index at level \(a\), \(\widehat\alpha\) is the measured false-positive rate, and the TPR is written \({}_{L}\,\mathrm{TPR}\,{}_{U}\) with its Clopper--Pearson 95\% interval \([L,U]\) \citep{louis2008effective,clopper1934use}.
  Full results are in Tables~\ref{tab:canary_confirm} and~\ref{tab:mia_mnist} in the appendix.}
\label{tab:audit_main}
{\small\setlength{\tabcolsep}{5pt}%
\begin{tabular}{@{}llccccc@{}}
\toprule
Data & \(m\) & \(\bhat(0.05)\) & \(\widehat\alpha\) & \(\bhat(\widehat\alpha)\) & TPR & AUC \\
\midrule
Adult & \(10^3\) & 0.051 & 0.105 & 0.106 & \({}_{0.054}\,0.090\,{}_{0.139}\) & 0.532 \\
 & \(10^5\) & 0.055 & 0.080 & 0.088 & \({}_{0.062}\,0.100\,{}_{0.150}\) & 0.525 \\
 & \(10^7\) & 0.128 & 0.085 & 0.194 & \({}_{0.050}\,0.085\,{}_{0.133}\) & 0.532 \\
\midrule
MNIST & \(10^3\) & 0.095 & 0.040 & 0.078 & \({}_{0.033}\,0.100\,{}_{0.218}\) & 0.502 \\
 & \(39{,}811\) & 0.297 & 0.040 & 0.262 & \({}_{0.005}\,0.040\,{}_{0.137}\) & 0.542 \\
 & \(2\times10^5\) & 0.347 & 0.120 & 0.531 & \({}_{0.033}\,0.100\,{}_{0.218}\) & 0.536 \\
\bottomrule
\end{tabular}}
\end{table}

We also examine how the fitted index responds to outlying training records.
In a smaller Adult design with \(n=5{,}000\), the median estimated count falls from \(3.5\times10^9\) without outliers to \(3\)--\(5\times10^8\) with \(100\) or \(200\) far outliers.
With \(200\) outliers, the smallest estimated count is less than one hundredth of every estimate without outliers (Table~\ref{tab:canary_dose}).
In the Simu design above, adding up to \(200\) records changes the estimate by less than a factor of two (Table~\ref{tab:certificate_canaries}).
Appendix~\ref{app:exp_audits} reports the protocols and further results.

\section{Discussion}\label{sec:discussion}

ODP gives a publisher a way to choose how many synthetic records to release at an existing training configuration.
The selection is governed by a cap on the strongest membership test that can use the entire published sample at the chosen false-positive level.
For NoisySGD, we estimate capacity by comparing training and sampling noise.
With bounded training time and sufficiently strong replacement signals, leakage persists and release capacity has order \(n^2\), while an optimization remainder limits fidelity.
This remainder decreases exponentially with training time.
In the fixed-step contraction regime, leakage vanishes at every release size and the estimate is conservative.
Under the additional fidelity conditions, Wasserstein error vanishes.
Training-level DP bounds ODP (Proposition~\ref{prop:dp_to_operational}) independently of release size.
In two of three experiments, calibrating release size preserved more utility than calibrating training noise alone.

The Bernoulli example shows why the released sample is the focus of the guarantee.
Its public sizing rule provides asymptotically sharp capacity and can preserve the first-order accuracy of the original sample proportion, even though the training path can distinguish adjacent datasets with probability approaching one (Section~\ref{sec:stationary_v3} and Appendix~\ref{app:stationary_v3}).
At the same target, randomized response with flip probability \(r\) yields a debiased estimator whose asymptotic variance exceeds that of the original sample proportion by \(r(1-r)/(1-2r)^2\).
In the neural experiments, release sizing gives higher mean downstream utility on two of three benchmarks at matched nominal targets.

Our Gaussian comparison gives an asymptotic size guarantee, with public finite-sample certificates available here only for scalar and Bernoulli models.
Extending these certificates to neural generators requires control of omitted directions, covariance estimation, and Gaussian comparison errors.
Publishing the data-dependent size with the release calls for a selection analysis.
The fidelity bounds require the generator family to contain the target law.
Jointly tuning training noise and release size under the ODP target may reduce the error bound (Section~\ref{sec:fidelity_main}).

\paragraph{Conflict of Interest.}
The authors report no competing interests to declare.

\paragraph{Declaration of Generative AI Use.}
The authors used Claude Opus 5.5 to assist with writing the research code.
They used GPT-6.2 Astra to check selected proof steps in Lean and to refine the manuscript prose.
The authors verified every proof in full by hand.
Lean also verified selected arithmetic claims from the numerical studies.
The authors checked the tools' terms of use and confirmed that their use was suitable for publication.
The authors confirmed the originality of the manuscript and verified the accuracy of its content and references.
They also reviewed and verified the AI-assisted research code for accuracy.
The authors proposed all content and theorems and take full responsibility for the integrity of the article.

\paragraph{Data availability statement.}
MNIST is publicly available from the \href{https://github.com/cvdfoundation/mnist\#download}{CVDF mirror}, and Adult from the UCI Machine Learning Repository at \href{https://doi.org/10.24432/C5XW20}{doi:10.24432/C5XW20}.
Data for the Simu, Bernoulli, and scalar experiments were generated as described in the main text and appendices.

\clearpage
\pdfbookmark[0]{Appendices}{appendices}
\section*{Appendices}
\appendix
\counterwithin{theorem}{section}
\counterwithin{lemma}{section}
\counterwithin{proposition}{section}
\counterwithin{corollary}{section}
\counterwithin{definition}{section}
\counterwithin{assumption}{section}
\counterwithin{condition}{section}
\counterwithin{example}{section}
\counterwithin{remark}{section}
\counterwithin{equation}{section}
\counterwithin{table}{section}
\counterwithin{figure}{section}
\counterwithin{algorithm}{section}
\section{Construction of the theory}\label{app:construction}

Appendix~\ref{app:leak_construction} compares the actual training and release laws with a Gaussian testing experiment, keeping the approximation errors explicit.
Appendix~\ref{app:fidelity_theory} studies distributional accuracy under its stated training assumptions.
Auxiliary results and proofs appear in Appendices~\ref{app:aux} and~\ref{app:proofs}.

\subsection{Leakage}\label{app:leak_construction}\label{sec:main_results}\label{app:privacy_construction}

Appendix~\ref{sec:power_bound} states the conditions of the leakage bound, and Appendices~\ref{app:exp} and~\ref{app:radius} show how NoisySGD meets the training comparison and the radius condition.
Theorems~\ref{thm:asy_nd} and~\ref{thm:asy_index} combine the envelope of Theorem~\ref{thm:power} (Appendix~\ref{app:baseline}) with the remainder bounds of Propositions~\ref{prop:remainder_decomp} and~\ref{prop:asy_reduction} (Appendix~\ref{sec:remainder_structure}), in the setting of Appendix~\ref{app:asy_setting}.
Theorem~\ref{thm:asy_nd} controls the training side by Lemmas~\ref{lem:nd_compare} and~\ref{lem:nd_training} (Appendix~\ref{app:asy_nondegenerate}), and Theorem~\ref{thm:asy_index} by the lemmas of Appendix~\ref{app:asymptotic} (Appendix~\ref{app:asy_contraction}).

\subsubsection{Comparison conditions}\label{sec:power_bound}

Let \(\mathbb P_{D_n}\) be the law of \(D_n\), and write \(D_n^{(0)}\) and \(D_n^{(1)}\) for the two datasets of a declared pair (Section~\ref{sec:odp_def}).
For the mechanism \(\mathcal M_\sigma\) of \eqref{eq:noisysgd_main}, write \(\widehat\theta_{\sigma,D}:=\widehat\theta_\sigma(D,\Omtr)\).
Reference-path quantities are those of \eqref{eq:refpath_main}--\eqref{eq:sigma_main}, with \(\mu_D:=\mu_{\Tsgd,D}\) and later factors on the left in \(\Psi_{D,\Tsgd,k+1}\).

\paragraph{Analysis basis and covariances.}
Fix a public \(V\in\mathbb R^{p\times r}\) with \(V^\top V=I_r\) and write \(\muDV_D:=V^\top\mu_{\Tsgd,D}\).
The main text takes \(V=I_p\) and \(r=p\).
A general \(V\) covers generators that depend on \(\theta\) only through \(V^\top\theta\), with \eqref{eq:spectrum_hat_main} holding with \(r\) in place of \(p\), and Section~\ref{sec:experiments} uses \(r=8\) as a computational approximation.
The positive-definite matrix \(\Sigma\) is the projected training covariance of the Gaussian parameter comparator (with linearized value \(V^\top\Sigma_{n,D_n^{(0)}}V\)), and \(\Gamma\) is the per-observation inverse-information covariance, so \(m\) draws contribute \(\Gamma/m\).
The training comparison \eqref{eq:exp_train} and Conditions~\ref{cond:exp} and~\ref{cond:rad} below constrain the same mean difference
\begin{equation}\label{eq:same_delta}
  \Delta:=V^\top\bigl(\mu_{\Tsgd,D_n^{(1)}}-\mu_{\Tsgd,D_n^{(0)}}\bigr)
  =\muDV_{D_n^{(1)}}-\muDV_{D_n^{(0)}} .
\end{equation}

\paragraph{The training-side comparison.}
Let $\Pi_D$ be the conditional law of the trained parameter $\widehat\theta_{\sigma,D}$, and let $\Pi_D^V$ be its image under $\theta\mapsto V^\top\theta$.
The marginal release law is $\mathcal M_\sigma^{(m)}(D)=\int P_\theta^{(m)}\,\Pi_D(d\theta)$.
Assume there are deterministic constants \(e_{\mathrm{tr},0},e_{\mathrm{tr},1}\ge0\) such that every declared pair admits one covariance \(\Sigma\), common to its two hypotheses (possibly depending on the pair), with, for \(i\in\{0,1\}\),
\begin{equation}\label{eq:exp_train}
  d_{\mathrm{TV}}\bigl(\Pi^V_{D_n^{(i)}},\ \mathcal N_r(\muDV_{D_n^{(i)}},\Sigma)\bigr)\le e_{\mathrm{tr},i},
\end{equation}
with \(\Pi^V_D\) as above.
Corollary~\ref{cor:train_cmp_route} establishes \eqref{eq:exp_train} for NoisySGD.

\begin{condition}[Release reconstruction from the Gaussian experiment]\label{cond:exp}
There is a deterministic constant \(e_{\mathrm{rel}}(m)\ge0\) and, for each \(m\), a Markov kernel \(\mathcal K_m\) from \(\mathbb R^{r}\) to \(\mathcal X^m\) that is common to both hypotheses and does not depend on the unknown parameter, such that
\begin{equation}\label{eq:exp_release}
  \sup_{\theta\in\Theta_*}
  d_{\mathrm{TV}}\bigl(P_\theta^{(m)},\ \mathcal N_r(V^\top\theta,\Gamma/m)\,\mathcal K_m\bigr)\le e_{\mathrm{rel}}(m),
\end{equation}
The set \(\Theta_*\subseteq\Theta\) on which \eqref{eq:exp_release} is required carries most of the parameter law, in the sense that for some \(\pi_i^{\mathrm{out}}\in[0,1]\),
\begin{equation}\label{eq:exp_support}
  \Pi_{D_n^{(i)}}(\Theta_*)\ \ge\ 1-\pi_i^{\mathrm{out}},\qquad i=0,1 .
\end{equation}
Together with the training comparison \eqref{eq:exp_train} this determines the two comparison errors
\[
  \ecmp{i}(m):=\min\{1,\ e_{\mathrm{tr},i}+e_{\mathrm{rel}}(m)+\pi_i^{\mathrm{out}}\},\qquad i=0,1 .
\]
\end{condition}

Proposition~\ref{prop:sample_gaussian_reduction} gives a sufficient condition for Condition~\ref{cond:exp}.

\begin{condition}[Accounting radius]\label{cond:rad}
A finite \(\nu\ge0\) satisfies \(\|\Sigma^{-1/2}\Delta\|_2\le\nu\) for every declared pair, with \(\Delta\) as in \eqref{eq:same_delta}.
\end{condition}

Appendix~\ref{app:radius} derives \(\nu\) from Proposition~\ref{prop:rdp_fswor}.

\subsubsection{A finite comparison bound for the private training output}\label{app:train_gaussian_repair}\label{app:exp}

Let \(g(\theta;x):=\nabla_\theta\ell(\theta;x)\), and write \(\Delta_{D,k}=\widetilde\theta_{D,k}-\mu_{k,D}\), \(\xi_{D,k}=b^{-1}\sum_{i\in \mathcal B_k}g(\mu_{k,D};X_i)-\nabla\widehat{\loss}_D(\mu_{k,D})\), \(H_{\mathcal B_k,k}=b^{-1}\sum_{i\in \mathcal B_k}\nabla^2\ell(\mu_{k,D};X_i)\), \(\aPsi{k}=\|\Psi_{D,\Tsgd,k+1}\|_{\mathrm{op}}\), and
\[
  \mathsf S_{H,k}:=\frac{1}{n}\sum_{i=1}^n\bigl(\nabla^2\ell(\mu_{k,D};X_i)-H_{D,k}\bigr)^\top\bigl(\nabla^2\ell(\mu_{k,D};X_i)-H_{D,k}\bigr),
  \quad S_{H,k}:=\|\mathsf S_{H,k}\|_{\mathrm{op}},
\]
\(S_{g,k}=\frac{1}{n}\sum_{i=1}^n\bigl\|g(\mu_{k,D};X_i)-\nabla\widehat{\loss}_D(\mu_{k,D})\bigr\|_2^2\).

\begin{condition}[Loss-level local training regime for NoisySGD]\label{cond:train_gaussian}
There exist constants \(r_K,\dclip,L_2,L_3,h_-,h_+,\kappa_K>0\) such that, with \(K:=\{\theta\in\Theta:\ \|\theta-\theta_0\|_2\le r_K\}\), the reference path of each test dataset satisfies \(\|\mu_{k,D}-\theta_0\|_2\le r_K-\kappa_K\) for all \(k\le\Tsgd\), and the following hold uniformly over the test datasets:
\begin{enumerate}[label=(\roman*)]
\item \emph{Inactive clipping and derivative bounds on \(K\).}
For every \(\theta\in K\) and every record \(x\) in either dataset, \(\|\nabla_\theta \ell(\theta;x)\|_2\le R-\dclip\), \(\|\nabla_\theta^2 \ell(\theta;x)\|_{\mathrm{op}}\le L_2\) and \(\|\nabla_\theta^3 \ell(\theta;x)\|_{\mathrm{op}}\le L_3\).
\item \emph{Uniform empirical curvature on \(K\).}
For each test dataset and every \(\theta\in K\), \(h_- I_p\preceq n^{-1}\sum_{i=1}^n \nabla_\theta^2 \ell(\theta;X_i)\preceq h_+ I_p\), and \(0<s<2/h_+\).
Define \(\rhoref:=\max\{|1-sh_-|,\;|1-sh_+|\}\in[0,1)\).
\item \emph{Directly checkable gradient dispersion.}
For each test dataset, let \(S_{g,D}:=\allowbreak\sup_{\theta\in K}n^{-1}\sum_{i=1}^n\|\nabla_\theta \ell(\theta;X_i)-\allowbreak n^{-1}\sum_{j=1}^n \nabla_\theta \ell(\theta;X_j)\|_2^2\), the empirical second moment of the record-level gradients around the dataset-level mean gradient.
Then
\begin{equation}\label{eq:mb_negligible}
  \frac{s^2}{b}
  \left(\sum_{j=0}^{\Tsgd-1}\rhoref^{2j}\right)
  \max\{S_{g,D_n^{(0)}},S_{g,D_n^{(1)}}\}
  =
  o_{\mathbb P_{D_n}}(\tilde\sigma^2).
\end{equation}
\item \emph{Gaussian update noise.}
The injected perturbations satisfy \(\zeta_k\sim\mathcal N(0,\tilde\sigma^2I_p)\) independently across \(k\).
\end{enumerate}
\end{condition}
Condition~\ref{cond:train_gaussian} asks that clipping be inactive and the empirical loss be smooth and strongly convex on \(K\), with step size below \(2/h_+\) and minibatch noise negligible relative to the injected noise.
The margin holds with \(\kappa_K=r_K-s\Tsgd(R-\dclip)\) whenever this is positive, because each reference step moves by at most \(s(R-\dclip)\) on \(K\).
Over a long horizon it is checked on the computed path.

\begin{condition}[Localization]\label{cond:loc}
With \(K=\{\theta:\|\theta-\theta_0\|_2\le r_K\}\) as in Condition~\ref{cond:train_gaussian} and \(\kappa_K\in(0,r_K]\) such that \(\|\mu_{k,D}-\theta_0\|\le r_K-\kappa_K\) for all \(k\le \Tsgd\), Condition~\ref{cond:train_gaussian}(i) holds on \(K\), and \(\sup_{\theta\in K}\|I_p-s\nabla^2\widehat{\loss}_D(\theta)\|_{\mathrm{op}}\le\kappa\).
Let \(\tex=\inf\{k\le \Tsgd:\widetilde\theta_{D,k}\notin K\}\), let \(v_k=\mathbb E[\mathbf 1\{k<\tex\}\|\Delta_{D,k}\|^2\mid D]\) and \(\pex(D)=\mathbb P(\tex\le \Tsgd-1\mid D)\).
\end{condition}

\begin{theorem}[Finite training comparison]\label{thm:train_tv}
Under Condition~\ref{cond:loc} and parts (i) and (iv) of Condition~\ref{cond:train_gaussian},
\begin{equation}\label{eq:train_tv}
  d_{\mathrm{TV}}\bigl(\mathcal L(\widetilde\theta_{\sigma,D}\mid D),\ \mathcal N(\mu_D,\Sigma_{n,D})\bigr)
  \le\min\Bigl\{1,\ \pex(D)+\frac{\mathrm{Rem}_D}{\tilde\sigma\sqrt{2\pi}}\Bigr\},
\end{equation}
\[
  \mathrm{Rem}_D=\frac{1}{\sqrt b}\Bigl[\Bigl(\sum_{k=0}^{\Tsgd-1}\aPsi{k}^2S_{g,k}\Bigr)^{1/2}
  +\Bigl(\sum_{k=0}^{\Tsgd-1}\aPsi{k}^2S_{H,k}v_k\Bigr)^{1/2}\Bigr]
  +\frac{L_3}{2}\sum_{k=0}^{\Tsgd-1}\aPsi{k}v_k .
\]
\end{theorem}

\begin{corollary}[Sufficient route to the training comparison]\label{cor:train_cmp_route}
Assume Condition~\ref{cond:train_gaussian} and Condition~\ref{cond:loc} for both test datasets, and let \(\Sigma_i:=V^\top\Sigma_{n,D_n^{(i)}}V\) be positive definite and satisfy the hypothesis \(\|\Sigma_0^{-1/2}\Sigma_1\Sigma_0^{-1/2}-I_r\|_{\mathrm{op}}\le\rhocov<1\) of Proposition~\ref{prop:pairwise_covariance}.
Then the training comparison \eqref{eq:exp_train} holds with \(\Sigma:=\Sigma_0\) and
\[
  e_{\mathrm{tr},0}
  :=\min\Bigl\{1,\ \pex(D_n^{(0)})+\frac{\mathrm{Rem}_{D_n^{(0)}}}{\tilde\sigma\sqrt{2\pi}}\Bigr\},
  \qquad
  e_{\mathrm{tr},1}
  :=\min\Bigl\{1,\ \pex(D_n^{(1)})+\frac{\mathrm{Rem}_{D_n^{(1)}}}{\tilde\sigma\sqrt{2\pi}}
      +\mathrm{TV}_{\mathrm{cov}}\Bigr\},
\]
where \(\pex(D)\) and \(\mathrm{Rem}_D\) are the quantities of Theorem~\ref{thm:train_tv} and \(\mathrm{TV}_{\mathrm{cov}}\) is any of the right-hand sides of \eqref{eq:cov_tv}.
These constants and \(\Sigma\) depend on the pair, and their suprema over the declared pairs serve as the constants of \eqref{eq:exp_train}, with \(\Sigma\) chosen pair by pair.
\end{corollary}

\subsubsection{Radius calibration}\label{app:radius}

\begin{proposition}[R\'enyi accounting for NoisySGD with fixed-size sampling without replacement (FSwoR)]\label{prop:rdp_fswor}
Run NoisySGD \eqref{eq:noisysgd_main} for \(\Tsgd\) steps under fixed-size replace-one adjacency.
Fix an integer truncation order \(J_{\mathrm{acc}}\ge3\) and let \(\Lambda_{\mathrm{acc}}\subset(1,\infty)\).
Then there are constants \(\mathcal R^{(\Tsgd)}_\lambda\ge0\), \(\lambda\in\Lambda_{\mathrm{acc}}\), computable from \((\sigma,q,\Tsgd,J_{\mathrm{acc}})\) by the FSwoR replace-one accountant of \citet[Theorem 3.5]{birrell2024fixedsize}, such that
\begin{equation}\label{eq:rdp_bound}
  D_\lambda\bigl(\Pi_{D_n^{(1)}}\,\big\|\,\Pi_{D_n^{(0)}}\bigr)\le\mathcal R^{(\Tsgd)}_\lambda
  \qquad\text{for every declared ordered pair,}
\end{equation}
where \(\Pi_D\) is the law of \(\widehat\theta_{\sigma,D}\) given \(D\) and \(D_\lambda\) is the R\'enyi divergence of Section~\ref{sec:notation}.
\end{proposition}

Lemma~\ref{lem:rdp_projection} carries the bound of Proposition~\ref{prop:rdp_fswor} to the analysis basis, Lemma~\ref{lem:rdp_envelope} turns it into an all-level power envelope for the actual pair, and Proposition~\ref{prop:radius_envelope} inverts the envelope into the radius of Corollary~\ref{cor:radius_rdp_finite}.
Appendix~\ref{app:fswor_map} matches the accountant's conventions to ours.

\begin{corollary}[A finite-sample radius from R\'enyi accounting]\label{cor:radius_rdp_finite}
Under Proposition~\ref{prop:rdp_fswor}, assume \eqref{eq:exp_train}, and let \(\mathcal A_{\mathrm{rad}}\) be any finite set of levels \(a\in(0,1)\) with \(a+e_{\mathrm{tr},0}\le1\) and \(u_a:=U_{\mathrm{RDP}}(a+e_{\mathrm{tr},0})+e_{\mathrm{tr},1}<1\).
Then Condition~\ref{cond:rad} holds with
\begin{equation}\label{eq:radius_rdp_finite}
  \nu:=\min_{a\in\mathcal A_{\mathrm{rad}}}\bigl\{\Phi^{-1}(u_a)-\Phi^{-1}(a)\bigr\} .
\end{equation}
If no such level exists, this route supplies no radius.
\end{corollary}

Condition~\ref{cond:exp} plays no part in the corollary, and Corollary~\ref{cor:train_cmp_route} supplies its training errors.

\subsubsection{Envelope and computable index}\label{app:baseline}\label{sec:baseline}

\paragraph{Projected accounting ellipsoid.}
With the spectral decomposition \eqref{eq:spectrum_hat_main}, in which \(U\) is orthogonal with columns \(u_1,\ldots,u_r\), set
\begin{equation}\label{eq:eta_def}
  \eta_i(m):=\frac{\tau_i m}{1+\tau_i m}\in[0,1),
  \qquad i=1,\ldots,r,\ m\ge0 .
\end{equation}

\paragraph{The envelope.}
For \(a\in[0,1]\), \(d\ge0\) and integer \(m\ge1\), with \(B_a\) as in \eqref{eq:np_main}, let
\begin{equation}\label{eq:all_level_envelope}
  \mathcal F_m\bigl(a;d\bigr)
  :=\min\Bigl\{1,\ B_{\min\{1,a+\ecmp{0}(m)\}}(d)+\ecmp{1}(m)\Bigr\} .
\end{equation}
Write \(d_{\mathrm{base}}(m):=\nu\sqrt{\eta_1(m)}\), the maximum of \(d_m(\Delta)\) under Condition~\ref{cond:rad} (Proposition~\ref{prop:baseline}).

\paragraph{The accountant radius.}\label{sec:computable}
The accountant radius \(\accRadius\) is \eqref{eq:nu_main} on the public grid \(\mathcal A\) of Step~1 in Section~\ref{sec:method}, with \(U_{\mathrm{RDP}}\) the envelope \eqref{eq:rdp_envelope} built from the constants of Proposition~\ref{prop:rdp_fswor}.
Equation \eqref{eq:nu_main} is exactly \eqref{eq:radius_rdp_finite} evaluated at \(e_{\mathrm{tr},0}=e_{\mathrm{tr},1}=0\), and Proposition~\ref{prop:remainder_decomp}(ii) shows that \(\accRadius\le\nu\).

\paragraph{Plug-in spectrum.}
Let \(\tauhat_1\ge\cdots\ge\tauhat_r>0\) be obtained from \(\Sighat^{-1/2}\Gamhat\Sighat^{-1/2}\) as in \eqref{eq:spectrum_hat_main}, with \(\Sighat,\Gamhat\) as in Section~\ref{sec:method}, and set \(\etahat_i(m):=\tauhat_im/(1+\tauhat_im)\).

\paragraph{Computable distance and the leakage index.}
Set \(\dhatg(m):=\accRadius\sqrt{\etahat_1(m)}\), so that the computable leakage index \eqref{eq:betahat_main} and its uniform bound are
\begin{equation}\label{eq:beta_hat}
  \bhat_\sigma(m)=B_\alpha\bigl(\dhatg(m)\bigr)\ \le\ \bhat^{\sup}_\sigma:=B_\alpha(\accRadius),\qquad m\ge1 .
\end{equation}

\paragraph{The discrepancy and the certification remainder.}
Let \(\Dd(m)\) be any quantity with
\begin{equation}\label{eq:delta_d}
  \Dd(m)\ \ge\ \bigl[d_{\mathrm{base}}(m)-\dhatg(m)\bigr]_+ ,
\end{equation}
and define the \emph{certification remainder}
\begin{equation}\label{eq:e_sigma}
  \esig(m)
  :=\Bigl[B_{\min\{1,\alpha+\ecmp{0}(m)\}}\bigl(\dhatg(m)+\Dd(m)\bigr)-B_\alpha\bigl(\dhatg(m)\bigr)\Bigr]
   +\ecmp{1}(m)\ \ge\ 0 ,
\end{equation}
the bracket being nonnegative because \(B_a(d)\) is nondecreasing in each argument.

Combining Proposition~\ref{prop:baseline} with the experiment comparison of \eqref{eq:exp_train} and Condition~\ref{cond:exp} gives the baseline leakage envelope.

\begin{theorem}[Baseline leakage envelope for a fixed NoisySGD mechanism]\label{thm:power}
Assume the training comparison \eqref{eq:exp_train} and Conditions~\ref{cond:exp} and~\ref{cond:rad}, with all constants valid for every declared pair.
With \(\mathcal F_m\) as in \eqref{eq:all_level_envelope}, set \(\bar\beta_{\sigma}(m):=\mathcal F_m\bigl(\alpha;d_{\mathrm{base}}(m)\bigr)\).
Then, for every declared pair, every \(a\in[0,1]\) and every integer \(m\ge1\),
\begin{equation}\label{eq:power_bound_all_levels}
  \mathrm{ODP}_{a}\bigl(\mathcal M_\sigma^{(m)};P,Q\bigr)\le\mathcal F_m\bigl(a;d_{\mathrm{base}}(m)\bigr),
  \qquad\text{in particular}\qquad
  \mathrm{ODP}_{\alpha}(m,\mathcal M_\sigma)\le\bar\beta_{\sigma}(m).
\end{equation}
For \(m=0\) the release is empty and \(\mathrm{ODP}_a\le a\).
Moreover, for every integer \(m\ge1\),
\begin{equation}\label{eq:power_beta_hat}
  \mathrm{ODP}_{\alpha}(m,\mathcal M_\sigma)\ \le\
  \bar\beta_\sigma(m)
  \ \le\ \min\bigl\{1,\ \bhat_\sigma(m)+\esig(m)\bigr\}.
\end{equation}
\end{theorem}

Since \(d_{\mathrm{base}}(m)\) may depend on the pair through \(\Sigma\) and \(\Gamma\), write \(\bar d_{\mathrm{base}}(m):=\sup\bigl\{d_{\mathrm{base}}(m):\ \text{declared pairs}\bigr\}\ \le\ \nu\).
Because \(\mathcal F_m(a;d)\) is nondecreasing in \(d\), the theorem extends to the composite membership hypotheses of Definition~\ref{def:odp} and to a null in which the replaced record is drawn at random.

\begin{corollary}[Class-level statement]\label{cor:base_composite}
Under the hypotheses of Theorem~\ref{thm:power}, let \(\mathcal P\) be a set of declared pairs, and let \(\mathcal Q_0\) and \(\mathcal Q_A\) be the null and alternative release laws of the pairs in \(\mathcal P\).
Then, for every \(a\in[0,1]\) and every integer \(m\ge1\),
\[
  \sup\Bigl\{\mathbb E_{Q}[\phi]:\ Q\in\mathcal Q_A,\ \sup_{P\in\mathcal Q_0}\mathbb E_{P}[\phi]\le a\Bigr\}
  \ \le\ \mathcal F_m\bigl(a;\bar d_{\mathrm{base}}(m)\bigr),
\]
so the mechanism satisfies \((\alpha,\beta)\)-ODP for these composite hypotheses whenever \(\mathcal F_m(\alpha;\bar d_{\mathrm{base}}(m))\le\beta\).
\end{corollary}

\begin{corollary}[Random replacement null]\label{cor:base_mixture}
Under the hypotheses of Theorem~\ref{thm:power}, fix the background \(D_{n-1}\) and the target \(z\in\mathcal X_*\), let \(X_n'\sim P_0\) be supported on \(\mathcal X_*\), and let \(P_m=\int Q_{x',m}\,P_0(dx')\) be the resulting mixture null, where \(Q_{x',m}\) and \(Q_{z,m}\) are the release laws under \(D_{n-1}\cup\{x'\}\) and \(D_{n-1}\cup\{z\}\).
Then, for every \(a\in[0,1]\) and every integer \(m\ge1\), \(\mathrm{ODP}_a\bigl(P_m,Q_{z,m}\bigr)\le\mathcal F_m\bigl(a;\bar d_{\mathrm{base}}(m)\bigr)\).
\end{corollary}

\begin{proposition}[Monotone closure of finite-sample envelopes]\label{prop:monotone_closure}
For a fixed mechanism that releases \(m\) conditionally i.i.d.\ draws from one trained parameter, with all analysis inputs fixed, \(m\mapsto\mathrm{ODP}_\alpha(m,\mathcal M_\sigma)\) is nondecreasing.
Consequently, if \(U(k)\) are valid upper bounds on a fixed finite grid \(\mathcal M_{\mathrm{grid}}\), then \(U_\uparrow(m):=\min\{U(k):k\in\mathcal M_{\mathrm{grid}},\,k\ge m\}\) is also a valid upper bound and is nondecreasing on the grid.
\end{proposition}

Given a bound \(\ebar\ge\esig\) valid for every declared pair, Theorem~\ref{thm:power} and Proposition~\ref{prop:monotone_closure} make the closure \(\widetilde\beta^{\uparrow}_\sigma\) of \(\widetilde\beta_\sigma(m):=\min\{1,\bhat_\sigma(m)+\ebar(m)\}\) a valid upper bound, so the largest grid size with \(\widetilde\beta^{\uparrow}_\sigma\le\beta\),
\begin{equation}\label{eq:m_cert}
\begin{aligned}
  m_{\mathrm{env}}(\sigma;\alpha,\beta)
  &:=\max\Bigl\{m\in\mathcal M_{\mathrm{grid}}:\ \widetilde\beta^{\uparrow}_{\sigma}(m)\le\beta\Bigr\},\\
  \widetilde\beta^{\uparrow}_{\sigma}(m)
  &:=\min\bigl\{\widetilde\beta_\sigma(k):k\in\mathcal M_{\mathrm{grid}},\,k\ge m\bigr\} .
\end{aligned}
\end{equation}
(\(0\) if none) satisfies \(\mathrm{ODP}_\alpha(m_{\mathrm{env}},\mathcal M_\sigma)\le\beta\), since \(\alpha\le\beta\).
The closure is taken of the total bound.
Closing \(\bhat_\sigma\) and \(\ebar\) separately can give a smaller value that is not valid.
As for \(\widehat m_n\) in Section~\ref{sec:privacy_theory}, this fixed-size bound does not cover publishing the data-dependent size \(m_{\mathrm{env}}\).

\subsubsection{Structure of the remainder}\label{sec:remainder_structure}

\begin{proposition}[Structure of the certification remainder]\label{prop:remainder_decomp}
Let \(\dhatg(m)\), \(\Dd(m)\) and \(\esig(m)\) be as in \eqref{eq:beta_hat}--\eqref{eq:e_sigma}, and write \(\alpha'(m):=\min\{1,\alpha+\ecmp{0}(m)\}\).
\begin{enumerate}[label=(\roman*)]
\item \emph{Exact three-term split.}
\(\esig(m)=e_{\mathrm{lev}}(m)+e_{\mathrm{dist}}(m)+\ecmp{1}(m)\) with
\[
\begin{aligned}
  e_{\mathrm{lev}}(m)&:=B_{\alpha'(m)}\bigl(\dhatg(m)\bigr)-B_\alpha\bigl(\dhatg(m)\bigr),\\
  e_{\mathrm{dist}}(m)&:=B_{\alpha'(m)}\bigl(\dhatg(m)+\Dd(m)\bigr)-B_{\alpha'(m)}\bigl(\dhatg(m)\bigr),
\end{aligned}
\]
both nonnegative, and \(e_{\mathrm{dist}}(m)\le\Dd(m)/\sqrt{2\pi}\).
The level term is kept exact: \(e_{\mathrm{lev}}(m)\le\ecmp{0}(m)\) is \emph{false} in general, since \(\partial_aB_a(d)=\exp\{-\Phi^{-1}(a)d-d^2/2\}\) exceeds one whenever \(a<1/2\) and \(0<d<-2\Phi^{-1}(a)\).
\item \emph{The accountant radius is optimistic.}
If \(\nu\) is obtained from Corollary~\ref{cor:radius_rdp_finite} on a level grid contained in \(\mathcal A\), then \(\accRadius\le\nu\).
Write \(\Delta_\nu:=\nu-\accRadius\ge0\).
\item \emph{Baseline discrepancy.}
With \(\nu\) as in (ii),
\[
  \bigl[d_{\mathrm{base}}(m)-\dhatg(m)\bigr]_+
  \ \le\ \Delta_\nu+\accRadius\bigl[\sqrt{\eta_1(m)}-\sqrt{\etahat_1(m)}\bigr]_+ ,
\]
so the right-hand side is an admissible \(\Dd(m)\) in \eqref{eq:delta_d}: a radius gap plus a plug-in gap.
\end{enumerate}
\end{proposition}

Lemma~\ref{lem:asy_level} (sensitivity in the level), a mean-value bound in \(\tau\) and Lemma~\ref{lem:asy_radius_gap} (the radius gap) reduce \eqref{eq:e_sigma} to four primitive errors.

\begin{proposition}[The remainder in terms of four primitive errors]\label{prop:asy_reduction}
Let \(0<\alpha<1/2\), and take for \(\Dd(m)\) the admissible choice of Proposition~\ref{prop:remainder_decomp}(iii).
Let \(\tau_1,\tauhat_1>0\) be the top pencil eigenvalues \eqref{eq:spectrum_hat_main} of \((\Sigma,\Gamma)\) and \((\Sighat,\Gamhat)\).
Then for every integer \(m\ge1\),
\[
  \esig(m)\ \le\ C_\alpha\,\ecmp{0}(m)+\ecmp{1}(m)
  +\frac{1}{\sqrt{2\pi}}\Bigl\{\Delta_\nu+c_\eta\,\accRadius\,\bigl|\log(\tauhat_1/\tau_1)\bigr|\Bigr\},
\]
where \(c_\eta:=3^{-3/2}\approx0.192\) and \(\Delta_\nu\) is bounded by Lemma~\ref{lem:asy_radius_gap}.
Consequently \(\esig(m)\) is controlled by four primitive errors: the training comparison errors \(e_{\mathrm{tr},i}\), the release reconstruction error \(e_{\mathrm{rel}}(m)\) with its mass defects \(\pi_i^{\mathrm{out}}\), and the relative plug-in error \(|\log(\tauhat_1/\tau_1)|\) of the top generalized eigenvalue.
\end{proposition}

\subsubsection{The asymptotic setting}\label{app:asy_setting}

We use the indexing by \(n\) of Section~\ref{sec:privacy_theory}, with \(T_n:=\Tsgd\), and keep writing \(R\) for \(R_n\), which may stay fixed or grow with \(n\).
Besides \(p\), \(\alpha\) and the caps, the following are fixed: the step size \(s\), the analysis dimension \(r\) and basis \(V\), the finite level grid \(\mathcal A\subset(0,1/2]\), and the number \(g_{\mathrm{dec}}\) of release-grid points per decade.
The declared class is the fixed-background membership class, and every conclusion below is a per-pair bound, uniform over the pairs.
The background \(D_{n-1}\) and the support \(\mathcal X_*\) are fixed as in Section~\ref{sec:privacy_theory}, and the released dataset is \(D_{n-1}\cup\{X_n\}\) with \(X_n\in\mathcal X_*\).
Write \(\mathfrak D_n\) for the collection of all these datasets.
Any two of them differ in at most one record.
Statements in \(o_{\mathbb P}(1)\) refer to the training randomness \(\Omtr\) of the released dataset and to the randomness of the plug-in computation (the Hessian subsample and the score draws), uniformly over \(\mathfrak D_n\) and over the declared pairs.
Write \(\rho:=\rhoref\).
Here \(\rhoref\) is the contraction coefficient of Condition~\ref{cond:train_gaussian}(ii), and the plug-in computation is that of Algorithm~\ref{alg:release} with a general \(V\) in place of \(I_p\).
Theorems~\ref{thm:asy_nd} and~\ref{thm:asy_index} share the following two assumptions.

\begin{assumption}[Release family]\label{ass:asy_release}
The sample space \(\mathcal X\) is Polish.
There are an open set \(\mathcal U\subseteq\Theta\), an open set \(\Theta^V_o\subseteq\mathbb R^r\) containing \(V^\top\mathcal U\), a compact set \(\Theta^V_c\subset\Theta^V_o\), a radius \(r_0>0\) and a family \(\{Q_\psi:\psi\in\Theta^V_o\}\) on \(\mathcal X\) such that:
\begin{enumerate}[label=(\roman*)]
\item \emph{Release sufficiency of the analysis coordinates:} \(P_\theta=Q_{V^\top\theta}\), with densities \(p_\theta=f_{V^\top\theta}\), for every \(\theta\in\mathcal U\).
\item \emph{Localization:} for every \(D\in\mathfrak D_n\), the closed \(r_0\)-ball around \(\mu_{T_n,D}\) lies in \(\mathcal U\), and \(V^\top\mu_{T_n,D}\in\Theta^V_c\).
\item \emph{Regularity:} \(Q_\psi\) has a density \(f_\psi>0\) with respect to a \(\sigma\)-finite measure \(\mathfrak m\).
The map \(\psi\mapsto\xi_\psi:=\sqrt{f_\psi}\) from \(\Theta^V_o\) into \(L^2(\mathfrak m)\) is continuously differentiable, with derivative \(\dot\xi_\psi\).
For \(\mathfrak m\)-almost every \(y\), \(\psi\mapsto\log f_\psi(y)\) is differentiable on \(\Theta^V_o\) with \(\nabla_\psi\log f_\psi=2\dot\xi_\psi/\xi_\psi\).
The Fisher information \(J(\psi):=4\int\dot\xi_\psi\dot\xi_\psi^\top\,\mathrm d\mathfrak m\) satisfies \(j_-I_r\preceq J(\psi)\preceq j_+I_r\) for \(\psi\) in the closed \(r_0\)-neighbourhood \(\Theta^{V,r_0}_c\subset\Theta^V_o\) of \(\Theta^V_c\), with \(0<j_-\le j_+<\infty\).
\item \emph{Score moments:} \(\sup_{\psi\in\Theta^{V,r_0}_c} \mathbb E_{Q_\psi}\|\nabla_\psi\log f_\psi(Y)\|_2^4<\infty\).
\end{enumerate}
\end{assumption}

\begin{assumption}[Plug-in inputs]\label{ass:asy_plugin}
\begin{enumerate}[label=(\roman*)]
\item \(\Sighat\) is the induced projection of \eqref{eq:sigma_main} computed along the reference path of the released dataset, with every Hessian averaged over one uniformly random subsample of \(n_{H,n}\) records drawn without replacement, where \(n_{H,n}\to\infty\) and \((\log T_n)/n_{H,n}\to0\),
\item \(\Gamhat=V^\top(\widehat F_N+\varrho_NI_p)^{-1}V\) with \(\widehat F_N=N^{-1}\sum_{j=1}^Ng_jg_j^\top\), \(g_j=\nabla_\theta\log p_\theta(Y_j)|_{\theta=\widehat\theta_\sigma}\), \(Y_1,\ldots,Y_N\) i.i.d.\ from \(P_{\widehat\theta_\sigma}\) given the trained parameter \(\widehat\theta_\sigma\), where \(N=N_n\to\infty\), and the ridge \(\varrho_N>0\) satisfies \(\varrho_N\to0\).
\end{enumerate}
\end{assumption}

Assumption~\ref{ass:asy_release} is the release-side input, as Condition~\ref{cond:exp} is in the finite-sample theory.
Part (i) requires that, near the trained parameter, the generator depends on \(\theta\) only through the analysis coordinates \(V^\top\theta\).
With \(V=I_p\) and \(r=p\) it holds trivially, and part (iii) then requires a nonsingular Fisher information of the full generator family.
For \(r<p\), part (i) restricts the generator.
Parts (iii) and (iv) are smoothness and moment conditions of the kind that make the family locally asymptotically normal \citep[Chapter~7]{vandervaart1998asymptotic}.

\begin{condition}[Training inputs of the release lemmas]\label{cond:asy_inputs}
As \(n\to\infty\), uniformly over the declared pairs and over \(D,D'\in\mathfrak D_n\): (a) \(\lambda_{\max}(V^\top\Sigma_{n,D}V)\to0\), (b) \(\max_{k\le T_n}\|\mu_{k,D}-\mu_{k,D'}\|_2\to0\), (c) the comparison \eqref{eq:exp_train} holds with \(\Sigma:=V^\top\Sigma_{n,D^{(0)}}V\) and \(\sup e_{\mathrm{tr},i}\to0\), and \(\sup_{D}\mathbb P(\|\widehat\theta_{\sigma,D}-\mu_{T_n,D}\|_2\ge\epsilon\mid D)\to0\) for every \(\epsilon>0\), (d) \(\accRadius\to\nu_\infty\in(0,\infty)\), and (e) for the released dataset \(D\), with \(\Sigma_D:=V^\top\Sigma_{n,D}V\) and \(\Sighat\) as in Assumption~\ref{ass:asy_plugin}(i), \(\|\Sigma_D^{-1/2}\Sighat\Sigma_D^{-1/2}-I_r\|\to0\) in probability and \(\|\Sigma^{-1/2}\Sigma_D\Sigma^{-1/2}-I_r\|\to0\).
\end{condition}
Lemma~\ref{lem:asy_training} verifies Condition~\ref{cond:asy_inputs} under contraction, and Lemma~\ref{lem:nd_transfer} over a bounded training horizon.

\subsubsection{The bounded-training-time regime of Theorem~\ref{thm:asy_nd}}\label{app:asy_nondegenerate}

This subsection gives the lemmas behind Theorem~\ref{thm:asy_nd} of Section~\ref{sec:privacy_theory}.
The proofs are in Appendix~\ref{app:proof_thm_nd}.
The regime is the one described before Theorem~\ref{thm:asy_nd}, and it needs no contraction.
Lemma~\ref{lem:nd_shift} gives two-sided bounds on the whitened shift.
Lemma~\ref{lem:nd_compare} replaces the training comparison of Theorem~\ref{thm:train_tv}.
The release-side and plug-in lemmas of Appendix~\ref{app:asymptotic} hold in this regime as well (Lemma~\ref{lem:nd_transfer}), and Lemma~\ref{lem:nd_release} adds a lower bound on the leakage that matches the upper bound.

\paragraph{Setting.}
The setting of Appendix~\ref{app:asy_setting} is kept, with the clipping radius \(R\) fixed, except that the step size \(s=s_n\) now depends on \(n\).
We write \(T:=T_n=\Tsgd\) and drop the index \(n\) where no confusion arises.
Write \(\bar g_B(\theta):=b^{-1}\sum_{i\in B}\clipR{\nabla_\theta\ell(\theta;X_i)}\).
In this subsection \(\kappa_K:=r_K-s\Tsgd(R-\dclip)\), which is a path-wise margin as in Condition~\ref{cond:train_gaussian} whenever it is positive.
Write \(\mu_k:=\mu_{k,D}\), \(H_k:=H_{D,k}\), \(\Delta_k:=\widetilde\theta_k-\mu_k\), \(S_g:=\max_kS_{g,k}\), \(S_H:=\max_kS_{H,k}\) and \(\chi:=\chi_{n,b}\le1/b\) as in Lemma~\ref{lem:action}, and
\[
  A_{k,j}:=\prod_{i=j+1}^{k-1}(I_p-sH_i),\qquad e_T:=(1+sL_2)^T,\qquad \underline e_T:=(1-sL_2)^T\ \text{ if } sL_2<1 .
\]
Where \(\|\nabla^2\ell\|_{\mathrm{op}}\le L_2\), \(\|I_p-sH_i\|_{\mathrm{op}}\le1+sL_2\), and, when \(sL_2<1\), \(\sigma_{\min}(I_p-sH_i)\ge1-sL_2\).
Hence \(\|A_{k,j}\|_{\mathrm{op}}\le e_T\) and \(\|\Psi_{D,T,k+1}\|_{\mathrm{op}}\le e_T\), and when \(sL_2<1\), also \(\sigma_{\min}(\Psi_{D,T,k+1})\ge\underline e_T\), and \eqref{eq:sigma_main} gives
\begin{equation}\label{eq:nd_sigma_bounds}
  \underline e_T^{\,2}\,Ts^2\tilde\sigma_n^2\,I_p\ \preceq\ \Sigma_{n,D}\ \preceq\ e_T^2\,Ts^2\tilde\sigma_n^2\,I_p .
\end{equation}

\paragraph{A Gaussian comparison over a bounded training horizon.}

\begin{lemma}[Gaussian comparison by conditioning on the minibatches]\label{lem:nd_compare}
Assume Condition~\ref{cond:train_gaussian}(i) on \(K\), Condition~\ref{cond:train_gaussian}(iv), and \(\kappa_K=r_K-sT(R-\dclip)>0\).
Let \(u\in(0,u_0]\) with \(u_0:=\min\{\kappa_K,\,1/(4e_T\,sT\,L_3)\}\), and put
\[
\begin{aligned}
  v_{\mathrm{loc}}&:=e_T^2\,sT\,s\Bigl\{\tilde\sigma_n^2+\frac{4(R-\dclip)^2}{b}\Bigr\},\\
  \pi_{\mathrm{loc}}(u)&:=5^p(T+1)\Bigl[\exp\Bigl\{-\frac{u^2}{32v_{\mathrm{loc}}}\Bigr\}+\exp\Bigl\{-\frac{b}{512\,e_T^2\,sT\,s\,L_2^2}\Bigr\}\Bigr],
\end{aligned}
\]
\[
  \mathcal Q(u):=3e_T^2(sT)^2\Bigl(\frac{S_H}{b}+\frac{L_3^2u^2}{4}\Bigr)
  \Bigl[\frac{1}{2}\Bigl(p+\frac{S_g+S_Hu^2}{b\,\tilde\sigma_n^2}\Bigr)+\frac{T L_3^2u^4}{12\,\tilde\sigma_n^2}\Bigr].
\]
Then \(\mathbb P(\max_{k\le T}\|\Delta_k\|_2\ge u\mid D)\le\pi_{\mathrm{loc}}(u)\), and
\[
  d_{\mathrm{TV}}\bigl(\mathcal L(\widetilde\theta_T\mid D),\ \mathcal N_p(\mu_T,\Sigma_{n,D})\bigr)
  \ \le\ \pi_{\mathrm{loc}}(u)+\frac{1}{2}\Bigl(\frac{c_\Psi\,\chi\,S_g}{\tilde\sigma_n^2}\Bigr)^{1/2}+\Bigl(\frac{\mathcal Q(u)}{2}\Bigr)^{1/2},
\]
where \(c_\Psi:=p\), or \(c_\Psi:=\min\{p,\,e_T^2/\underline e_T^{\,2}\}\) when \(sL_2<1\).
\end{lemma}

\paragraph{The regime.}

\begin{assumption}[Tuning regime with bounded training time]\label{ass:nd_tuning}
Along \(n\to\infty\):
\begin{enumerate}[label=(\roman*)]
\item \(b_n\to\infty\) and \(q_n\to q\in(0,1)\),
\item \(s_n\to0\) and \(s_nT_n\to t\in(0,\infty)\),
\item \(s_nb_n\to0\), equivalently \(T_n/b_n\to\infty\),
\item \(\sigma_n/(q_n\sqrt{T_n})\to\sigma_{\mathrm{cal}}\in(0,\infty)\), and the accountant radius \(\accRadius^{(n)}\) of \eqref{eq:nu_main} converges to some \(\nu_\infty\in(0,\infty)\),
\item \((\log T_n)/n\to0\),
\item the release grid is a geometric grid starting at \(1\), with \(g_{\mathrm{dec}}\) points per decade rounded to integers, and top \(m_{\max,n}\) satisfying \(m_{\max,n}/n^2\to\infty\).
\end{enumerate}
\end{assumption}

\begin{assumption}[Loss-level regularity without contraction]\label{ass:nd_loss}
Condition~\ref{cond:train_gaussian}(i) holds on \(K=\{\|\theta-\theta_0\|_2\le r_K\}\) for every \(D\in\mathfrak D_n\), with constants \(r_K\), \(\dclip\), \(L_2\), \(L_3\) free of \(n\), and \(r_K>t(R-\dclip)\) with \(t\) as in Assumption~\ref{ass:nd_tuning}(ii).
The path-wise margin is \(\kappa_K:=r_K-s_nT_n(R-\dclip)\).
\end{assumption}

No curvature or contraction condition is imposed.
Since \(s_nT_n\to t\), the margin \(\kappa_K\) tends to \(r_K-t(R-\dclip)>0\), so it is positive and bounded below for large \(n\).
Under Assumption~\ref{ass:nd_tuning}(i)--(iv), \(\sigma_n^2\sim \sigma_{\mathrm{cal}}^2 T_nq^2\), \(\sigma_n^2/b_n\to\infty\), \(e_T\to e^{tL_2}\), \(\underline e_T\to e^{-tL_2}\), and
\begin{equation}\label{eq:nd_scales}
\begin{gathered}
  s_n\tilde\sigma_n^2\ \sim\ \frac{t\,R^2\sigma_{\mathrm{cal}}^2}{n^2},\qquad
  T_ns_n^2\tilde\sigma_n^2\ \sim\ \frac{t^2R^2\sigma_{\mathrm{cal}}^2}{n^2},\qquad
  \frac{T_n}{\tilde\sigma_n^2}\sim\frac{n^2}{R^2\sigma_{\mathrm{cal}}^2},\\
  \frac{\chi S_g}{\tilde\sigma_n^2}\le\frac{S_g\,b_n}{\sigma_n^2R^2}\ \sim\ \frac{S_g}{tqR^2\sigma_{\mathrm{cal}}^2}\,s_nn\to0,
\end{gathered}
\end{equation}
with \(s_nn=s_nb_n/q_n\to0\).

\begin{remark}[The accountant in this regime]\label{rem:nd_accountant}
Part (iv) is a property of the public sequences \((\sigma_n,q_n,T_n)\) and can be checked numerically.
With \(q=0.2\), \(\sigma_{\mathrm{cal}}=2\) and \(\sigma=\sigma_{\mathrm{cal}}q\sqrt T\), the accountant of Proposition~\ref{prop:rdp_fswor}, at the orders and truncation orders of Section~\ref{sec:experiments} and on \(200\) levels in \([10^{-12},1/2]\), gives \(\accRadius=1.297,\ 1.126,\ 1.076\) and \(\mathcal R^{(T)}_2=1.277,\ 1.073,\ 1.022\) for \(T=10^3,10^4,10^5\).
These approach the values for the Gaussian mechanism with \(\mu_{\mathrm{GDP}}=2/\sigma_{\mathrm{cal}}=1\), namely \(\mathcal R_2=1\) and accountant radius \(1.044\) on the same grid.
The leading term of the cited bound is \(Tq^2\lambda(e^{4/\sigma^2}-e^{2/\sigma^2})\to2\lambda/\sigma_{\mathrm{cal}}^2\), the R\'enyi divergence of that Gaussian mechanism, and the higher-order terms are \(T\cdot o(\sigma^{-2})\), so (iv) is expected to hold with \(\nu_\infty\) close to \(2/\sigma_{\mathrm{cal}}\), but this is not proved here.
\end{remark}

\begin{lemma}[Training side]\label{lem:nd_training}
Under Assumptions~\ref{ass:nd_tuning}--\ref{ass:nd_loss}, the following hold uniformly over the declared pairs and over \(D\in\mathfrak D_n\).
\begin{enumerate}[label=(\alph*)]
\item With \(u_n^2:=1/(n\omega_n)\) for any \(\omega_n\to\infty\) such that \(\omega_n\log T_n\,(1/n+s_n)\to0\), the bound of Lemma~\ref{lem:nd_compare} at \(u=u_n\) tends to zero.
\item For any \(D,D'\in\mathfrak D_n\), \(\|\mu_{k,D'}-\mu_{k,D}\|\le2sk(R-\dclip)e_T/n\) and \(\max_k\|H_{D',k}-H_{D,k}\|\le\delta_H:=\{2L_2+2sTL_3(R-\dclip)e_T\}/n\).
\item With \(\Sigma_D:=V^\top\Sigma_{n,D}V\), for any such \(D,D'\), \(\|\Sigma_D^{-1/2}\Sigma_{D'}\Sigma_D^{-1/2}-I_r\|\le2e_T^2\,sT\,\delta_H/\underline e_T^{\,2}=O(n^{-1})\).
\item The training comparison \eqref{eq:exp_train} holds with \(\Sigma:=\Sigma_{D^{(0)}}\), with \(e_{\mathrm{tr},0}\) the bound of (a) for \(D^{(0)}\) and \(e_{\mathrm{tr},1}\) that for \(D^{(1)}\) plus the term \eqref{eq:cov_tv} for the matrix of (c) with \((D,D')=(D^{(0)},D^{(1)})\), and \(\sup e_{\mathrm{tr},i}\to0\).
\item \(\sup_{D\in\mathfrak D_n}\mathbb P(\|\widehat\theta_{\sigma,D}-\mu_{T_n,D}\|_2\ge\epsilon\mid D)\to0\) for every \(\epsilon>0\).
\end{enumerate}
\end{lemma}

\paragraph{The whitened shift.}

For a declared pair \((D^{(0)},D^{(1)})=(D_{n-1}\cup\{x'\},D_{n-1}\cup\{z\})\) define the propagated gradient difference of the two records in the analysis basis,
\begin{equation}\label{eq:nd_signal}
  c_{\mathrm{sig}}:=\Bigl\|V^\top\frac{1}{T}\sum_{k<T}\Psi_{D^{(0)},T,k+1}\bigl\{\nabla\ell(\mu_{k,D^{(0)}};z)
  -\nabla\ell(\mu_{k,D^{(0)}};x')\bigr\}\Bigr\|_2\ \le\ 2(R-\dclip)\,e_T .
\end{equation}
It is computable from the reference path.

\begin{lemma}[Upper and lower bounds on the whitened shift]\label{lem:nd_shift}
Under Assumptions~\ref{ass:nd_tuning}--\ref{ass:nd_loss}, with \(\Delta\) as in \eqref{eq:same_delta}, \(\Sigma:=V^\top\Sigma_{n,D^{(0)}}V\) and \(\delta_H\) as in Lemma~\ref{lem:nd_training}(b), for large \(n\) and every declared pair,
\[
  \|\Sigma^{-1/2}\Delta\|_2\ \le\ \frac{2(R-\dclip)}{R}\cdot\frac{q_n\sqrt{T_n}}{\sigma_n}
  \Bigl(1+\frac{sT\,e_T\,\delta_H}{\underline e_T}\Bigr)\ \to\ \frac{2(R-\dclip)}{R\sigma_{\mathrm{cal}}},
\]
\[
  \|\Sigma^{-1/2}\Delta\|_2\ \ge\ \frac{\|\Delta\|_2}{\lambda_{\max}(\Sigma)^{1/2}}\ \ge\
  \frac{q_n\sqrt{T_n}}{\sigma_nR\,e_T}\bigl\{c_{\mathrm{sig}}-2(R-\dclip)\,sT\,e_T\,\delta_H\bigr\}
  \ =\ \frac{e^{-tL_2}}{R\sigma_{\mathrm{cal}}}\,c_{\mathrm{sig}}+o(1).
\]
\end{lemma}

\paragraph{Release side.}

\begin{lemma}[Transfer of the release and plug-in lemmas]\label{lem:nd_transfer}
Under Assumptions~\ref{ass:nd_tuning}, \ref{ass:nd_loss} and~\ref{ass:asy_release}, parts (a)--(d) of Condition~\ref{cond:asy_inputs} hold.
If also Assumption~\ref{ass:asy_plugin} holds, so does part (e).
Moreover, for large \(n\), \(j_-\underline e_T^{\,2}\,Ts^2\tilde\sigma_n^2\le\tau_1\le j_+e_T^2\,Ts^2\tilde\sigma_n^2\), so that \(\tau_1\asymp n^{-2}\).
\end{lemma}

\begin{lemma}[Two-sided leakage on the relevant release sizes]\label{lem:nd_release}
Assume Assumptions~\ref{ass:nd_tuning}, \ref{ass:nd_loss} and~\ref{ass:asy_release}, let \(0<\alpha<1/2\), and fix \(0<\kappa_{\mathrm{lo}}\le\kappa_{\mathrm{hi}}<\infty\).
With \(\Sigma\), \(\Gamma\), \(\tau_1\) and \(\mathcal I_n\) as in Lemma~\ref{lem:asy_release} and \(d_m(\Delta)\) the Mahalanobis distance of Section~\ref{sec:method}, \(\sup_{\text{pairs}}\ \sup_{m\in\mathcal I_n}\ \bigl|\mathrm{ODP}_\alpha(m,\mathcal M_{\sigma_n})-B_\alpha(d_m(\Delta))\bigr|\ \to\ 0\).
Moreover, for every declared pair and every \(m\ge1\), \(d_m(\Delta)\le\nu\sqrt{\eta_1(m)}\) whenever \(\nu\) satisfies Condition~\ref{cond:rad} (on the route of Corollary~\ref{cor:radius_rdp_finite}, for all large \(n\)), and for \(m\in\mathcal I_n\)
\[
  d_m(\Delta)\ \ge\ \Bigl(1+\frac{j_+}{j_-\kappa_{\mathrm{lo}}}\Bigr)^{-1/2}\frac{\|\Delta\|_2}{\lambda_{\max}(\Sigma)^{1/2}} .
\]
\end{lemma}

The constant in Theorem~\ref{thm:asy_nd}(ii) is
\begin{equation}\label{eq:nd_dlo}
  d_{\mathrm{lo}}:=\frac{c_0\,e^{-tL_2}}{R\sigma_{\mathrm{cal}}}\Bigl(1+\frac{j_+}{j_-\kappa_*}\Bigr)^{-1/2},
\end{equation}
with \(\kappa_*:=10^{-1/g_{\mathrm{dec}}}\,d_\beta^2/\{4(\nu_\infty^2-d_\beta^2)\}\) if \(\nu_\infty>d_\beta\) and \(\kappa_*:=1\) if \(\nu_\infty<d_\beta\).
Here \(L_2\) and \(j_\pm\) are the constants of Assumptions~\ref{ass:nd_loss} and~\ref{ass:asy_release}.
Its first factor is the lower bound of Lemma~\ref{lem:nd_shift} on the whitened shift of a pair with \(c_{\mathrm{sig}}\ge c_0\), and the second accounts for the release covariance at the sizes with \(m\tau_1\ge\kappa_*\), which lie below the estimated release size with probability tending to one.

\subsubsection{The contraction regime of Theorem~\ref{thm:asy_index}}\label{app:asy_contraction}

Theorem~\ref{thm:asy_index} adds two assumptions to the setting of Appendix~\ref{app:asy_setting}.

\begin{assumption}[Tuning regime]\label{ass:asy_tuning}
\begin{enumerate}[label=(\roman*)]
\item \(b_n\to\infty\) and \(q_n\le\bar q<1\),
\item \(\sigma_n^2/b_n\to\infty\),
\item \(\tilde\sigma_n\to0\),
\item the accountant radius \(\accRadius=\accRadius^{(n)}\) of \eqref{eq:nu_main} converges to some \(\nu_\infty\in(0,\infty)\),
\item \((\log T_n)\,(\tilde\sigma_n^2+b_n^{-1})\to0\),
\item the release grid is a geometric grid starting at \(1\), with \(g_{\mathrm{dec}}\) points per decade rounded to integers, and top \(m_{\max,n}\) satisfying \(m_{\max,n}\tilde\sigma_n^2\to\infty\).
\end{enumerate}
\end{assumption}

\begin{assumption}[Loss-level regularity, uniform in \(n\)]\label{ass:asy_loss}
There are constants \(r_K\), \(\dclip\), \(L_2\), \(L_3\), \(h_-\), \(h_+\), \(\kappa_K>0\), not depending on \(n\), such that for every \(D\in\mathfrak D_n\), with \(K=\{\theta:\|\theta-\theta_0\|_2\le r_K\}\):
\begin{enumerate}[label=(\roman*)]
\item parts (i), (ii) and (iv) of Condition~\ref{cond:train_gaussian} hold, the first two on \(K\),
\item the reference path stays in \(K\) with a fixed margin, in the sense of Condition~\ref{cond:loc}: \(\|\mu_{k,D}-\theta_0\|_2\le r_K-\kappa_K\) for all \(k\le T_n\),
\item \(\gamma_*:=\rho+sL_3r_K<1\).
\end{enumerate}
\end{assumption}

\begin{remark}[On Assumptions~\ref{ass:asy_tuning} and~\ref{ass:asy_loss}]\label{rem:asy_status}
Part (ii) of Assumption~\ref{ass:asy_tuning} makes the gradient-dispersion requirement of Condition~\ref{cond:train_gaussian}(iii) automatic (Lemma~\ref{lem:asy_training}), and the long-horizon localization of Lemma~\ref{lem:asy_exit} needs parts (i), (ii), (iii) and (v).
A clipping radius that grows with \(n\) needs no further condition, because \(R^2/b_n=\tilde\sigma_n^2b_n/\sigma_n^2\to0\) by parts (ii) and (iii).
Part (iv) is a property of \((\sigma_n,q_n,T_n)\) through the accountant and can be checked numerically, and positivity of \(\nu_\infty\) is automatic because \(U_{\mathrm{RDP}}(a)\ge a^{1-1/\max\Lambda_{\mathrm{acc}}}\).
Since \(\sigma_n\to\infty\) by (i)--(ii), the case \(\nu_\infty>d_\beta\), in which the estimate restricts the release, requires \(T_n\to\infty\), roughly with \(T_nq_n^2/\sigma_n^2\) bounded away from zero.
The exception is a \(d_\beta\) below the floor \(\min_{a\in\mathcal A}\{\Phi^{-1}(a^{1-1/\max\Lambda_{\mathrm{acc}}})-\Phi^{-1}(a)\}\) that this bound places on \(\accRadius\), which is small when the largest R\'enyi order is large.

Assumption~\ref{ass:asy_loss} is the loss-level regularity of Condition~\ref{cond:train_gaussian} with constants free of \(n\), and part (ii) is its margin.
The sufficient value \(r_K-s\Tsgd(R-\dclip)\) cannot stay positive as \(T_n\to\infty\), so part (ii) is checked on the computed reference path.
Part (iii) is the coefficient of Lemma~\ref{lem:states} at \(b=\infty\).
\end{remark}

Under these assumptions and those of Appendix~\ref{app:asy_setting}, the four primitive errors of Proposition~\ref{prop:asy_reduction} vanish.
The lemmas that show this are stated in Appendix~\ref{app:asymptotic}: Lemmas~\ref{lem:asy_exit} and~\ref{lem:asy_training} control the training side by localizing the noisy iterates around the reference path and comparing the linearized recursion with its Gaussian counterpart.
Lemmas~\ref{lem:asy_lae} and~\ref{lem:asy_release} control the release side through a local asymptotic equivalence \citep{lecam1986asymptotic} between \(m\) draws from the generator and a Gaussian shift experiment, which these lemmas establish uniformly in the centre.
Lemma~\ref{lem:asy_plugin} shows that \(\tauhat_1/\tau_1\to1\), and Lemma~\ref{lem:asy_post} gives the post-processing bound behind the vanishing leakage, also used when the estimate does not bind.
The proof of Theorem~\ref{thm:asy_index} is in Appendix~\ref{app:proof_thm1}.

\subsection{Fidelity theory}\label{app:fidelity_theory}

Appendix~\ref{sec:fidelity_bound} states the assumptions of Theorem~\ref{thm:main_fidelity}, which compares the private iterate with the reference path of the confidential dataset.
Appendix~\ref{sec:downstream} transfers Wasserstein fidelity to downstream risk, and Appendix~\ref{sec:joint_regime} combines the theorem with the estimate of Theorem~\ref{thm:asy_index}.
Appendix~\ref{app:u_curve} describes how the two terms of the release error compete in \(\sigma\) at a finite sample size.

\subsubsection{Assumptions of the fidelity bound}\label{sec:fidelity_bound}\label{app:fidelity_details}

The quantities \(\loss\), \(\theta_\star\), \(\mathbb P_{D,\Omtr}\), \(\mathbb P_{D,\Omtr,\mathrm{syn}}\) and \(\rho\) are those of Section~\ref{sec:fidelity_main}, and \(\rho\) equals \(\rhoref\) of Condition~\ref{cond:train_gaussian}(ii).

\begin{assumption}[Fidelity along the reference path]\label{ass:fid_path}
\begin{enumerate}[label=(\roman*)]
\item \emph{Data.}
\(D_n=(X_1,\ldots,X_n)\) consists of independent draws from \(P_0\).
With probability tending to one, parts (i), (ii) and (iv) of Condition~\ref{cond:train_gaussian} hold for \(D_n\), the first two on \(K=\{\theta:\|\theta-\theta_0\|_2\le r_K\}\), with constants \(r_K,\dclip,L_2,L_3,h_-,h_+\) not depending on \(n\), and \(\|\mu_{k,D_n}-\theta_0\|_2\le r_K-\kappa_K\) for all \(k\le T_n\), for a constant \(\kappa_K>0\).
\item \emph{Population.}
The ball of radius \(r_\star>0\) around \(\theta_\star\) lies in \(K\), and \(\loss^*=0\), \(\mathbb E\nabla_\theta\ell(\theta_\star;X)=\nabla\loss(\theta_\star)=0\) and \(G_\star^2:=\mathbb E\|\nabla_\theta\ell(\theta_\star;X)\|_2^2<\infty\), \(\nabla\loss\) is \(\Lsm\)-Lipschitz on \(K\), and \(W_1(P_0,P_\theta)\le C_W\sqrt{\loss(\theta)}\) for every \(\theta\in K\).
\item \emph{Tuning.}
Either Assumption~\ref{ass:asy_tuning} holds in the setting of Appendix~\ref{app:asy_setting}, or Assumption~\ref{ass:nd_tuning} holds.
\end{enumerate}
\end{assumption}

Part (i) asks of the random dataset what Theorems~\ref{thm:asy_nd} and~\ref{thm:asy_index} ask of the datasets on which they condition.
For Theorem~\ref{thm:asy_index} it is Assumption~\ref{ass:asy_loss}(i)--(ii).
For Theorem~\ref{thm:asy_nd} it is Assumption~\ref{ass:nd_loss}, which gives the margin because \(r_K>t(R-\dclip)\), together with the curvature of Condition~\ref{cond:train_gaussian}(ii), which that theorem does not need.
Part (ii) is at the population level, and \(G_\star=0\) when the per-record gradient vanishes at \(\theta_\star\).
The calibration in part (ii) is assumed so that all generators are treated alike.
For flow matching, \citet[Theorem~1]{kunkel2025flow} bounds \(W_1\) by a smoothing bias plus a multiple of the square root of the flow-matching risk, and \citet{oko2023diffusion} bound \(W_1\) for diffusion models through time-weighted square roots of score-matching losses, with additional early-stopping and initialization terms.
Lemma~D.7 of \citet{oko2023diffusion} also adds a logarithmic factor in the sample size and an additive statistical remainder that decays polynomially in the sample size, and it assumes a sup-norm bound on the estimated score.

\subsubsection{Downstream tasks}\label{sec:downstream}

Proposition~\ref{prop:w1_mc} bounds the finite-release term \(W_1(P_{\widehat\theta_\sigma},\widehat P_m)\) of Theorem~\ref{thm:main_fidelity}, where \(\widehat P_m=m^{-1}\sum_{j=1}^m\delta_{\widetilde X_j}\), and Theorem~\ref{thm:downstream_gap} below proves its downstream statement.

Write \(\ell(\varphi;z)\) for the downstream loss of \(\varphi\in\taskclass\) at a data point \(z\).

\begin{assumption}[Lipschitz downstream loss]\label{ass:lip}
For each $\varphi\in\taskclass$, the map $z\mapsto \ell(\varphi;z)$ is $C_\varphi$-Lipschitz:
$$\big|\ell(\varphi;z)-\ell(\varphi;z')\big|\le C_\varphi\|z-z'\|_2,\qquad \forall z,z'\in\mathbb R^{d_x},$$
with $\sup_{\varphi\in\taskclass} C_\varphi<\infty$.
\end{assumption}

Under Assumption~\ref{ass:lip}, Proposition~\ref{prop:risk_transfer} bounds the change in risk between two laws by \(\sup_{\varphi}C_\varphi\) times their \(W_1\) distance.

\begin{theorem}[Risk transfer for private synthetic releases] \label{thm:downstream_gap}
Under Assumption~\ref{ass:lip}, let \(S\subseteq\Theta\) satisfy \(\PP(\widehat\theta_\sigma\in S)\to1\), let \(\widetilde D_m\) be the release \eqref{eq:release_main}, and let \(\widehat\varphi(\widetilde D_m)\) be an empirical-risk minimizer over \(\taskclass\).
Then, with \(C:=\sup_{\varphi\in\taskclass}C_\varphi\),
\[
  \mathbb{E}_{Z\sim P_0}\!\Big[\ell\big(\widehat\varphi(\widetilde D_m);Z\big)\Big]
  - \inf_{\varphi\in\taskclass} \mathbb{E}_{Z\sim P_0}\big[\ell(\varphi;Z)\big]
  \le
  2C\,W_1\!\big(P_0,P_{\widehat\theta_{\sigma}}\big)+\mathcal{O}_p\bigl(\taskerror{m}\bigr),
\]
where \(\taskerror{m}\) is any non-private learning bound for \(\taskclass\) that holds uniformly over \(P_\theta\), \(\theta\in S\), in the sense that for every \(\delta_{\mathrm{task}}>0\) there is \(C_{\delta_{\mathrm{task}}}\) such that, for every \(\theta\in S\), the excess risk under \(P_\theta\) of the rule fitted to \(m\) draws from \(P_\theta\) exceeds \(C_{\delta_{\mathrm{task}}}\taskerror{m}\) with probability at most \(\delta_{\mathrm{task}}\).
In particular, the excess risk is \(\mathcal O_p(r_n(\sigma)+\taskerror{m})\) under the conditions of Theorem~\ref{thm:main_fidelity}, with \(S=K\).
For many common downstream classes one may take \(\taskerror{m}=\mathcal{O}(m^{-1/2})\).
\end{theorem}

\subsubsection{Fidelity and the fixed-size power curve}\label{sec:joint_regime}

\begin{remark}[Growth of the estimate in the contraction regime]\label{rem:asy_tradeoff}
Under the hypotheses of Theorem~\ref{thm:asy_index}, \(\widehat m_n\to\infty\) in probability: in case (ii) by the theorem, and in case (i) because \(\widehat m_n\) is then eventually the top of the grid, which tends to infinity by Assumption~\ref{ass:asy_tuning}(vi).
The finite-release term \(\widehat m_n^{-1/d_x}\) of Theorem~\ref{thm:main_fidelity} therefore vanishes along that regime.
\end{remark}

In the corollary, \(\widehat\theta_\sigma\) is trained on \(D_n\) with noise multiplier \(\sigma_n\), the release has \(m_{\mathrm{rel},n}:=\min\{\widehat m_n,\bar m_n\}\) records for a public limit \(\bar m_n\to\infty\), \(\widehat P_{\mathrm{rel}}\) is its empirical law, and \(c_\infty:=d_\beta^2/(\nu_\infty^2-d_\beta^2)\).

\paragraph{Hypotheses of Corollary~\ref{cor:joint_regime}.}\label{app:joint_hyp}

Corollary~\ref{cor:joint_regime} assumes the following, in the setting of Appendix~\ref{app:asy_setting} with the background \(D_{n-1}=(X_1,\ldots,X_{n-1})\) drawn from \(P_0\).
\begin{enumerate}[label=(\alph*)]
\item Assumptions~\ref{ass:asy_tuning}, \ref{ass:asy_release}(i), (iii), (iv) and~\ref{ass:asy_plugin} hold with \(\nu_\infty\ne d_\beta\), and, with probability tending to one, \(D_{n-1}\) satisfies Assumptions~\ref{ass:asy_loss} and~\ref{ass:asy_release}(ii) with constants not depending on \(n\),
\item part (ii) of Assumption~\ref{ass:fid_path} holds,
\item \(d_x\ge3\), and \(P_\theta\) is supported on a fixed compact set for every \(\theta\in K\).
\end{enumerate}
Under (a), parts (i) and (iii) of Assumption~\ref{ass:fid_path} hold for \(D_n=D_{n-1}\cup\{X_n\}\), so Theorem~\ref{thm:main_fidelity} applies.

The constants in part (iii) of Corollary~\ref{cor:joint_regime} are
\[
  c_-:=\frac{1-\rho^2}{2\cdot10^{1/g_{\mathrm{dec}}}\,j_+},\qquad c_+:=\frac{2}{j_-},
\]
with \(\rho\), \(g_{\mathrm{dec}}\) and \(j_\pm\) as in Condition~\ref{cond:train_gaussian} and Assumptions~\ref{ass:asy_tuning} and~\ref{ass:asy_release}.

\begin{corollary}[Fixed-size power and fidelity in the contraction regime] \label{cor:joint_regime}
Let \(0<\alpha<1/2\) and \(\alpha<\beta<1\).
Let \(D_n=(X_1,\ldots,X_n)\) consist of independent draws from \(P_0\), supported in \(\mathcal X_*\), with background \(D_{n-1}=(X_1,\ldots,X_{n-1})\), and suppose that hypotheses (a)--(c) above hold.
Then:
\begin{enumerate}[label=(\roman*)]
\item \(\mathrm{ODP}_\alpha(m_{\mathrm{rel},n},\mathcal M_{\sigma_n})\le\mathrm{ODP}_\alpha(\widehat m_n,\mathcal M_{\sigma_n})\le\beta+o_{\mathbb P}(1)\), uniformly over the declared pairs built on \(D_{n-1}\).
\item \(W_1(P_0,\widehat P_{\mathrm{rel}})=\mathcal O_{\mathbb P}\bigl(r_n(\sigma_n)+m_{\mathrm{rel},n}^{-1/d_x}\bigr)\), with \(r_n\) as in Theorem~\ref{thm:main_fidelity}.
In particular, \(W_1(P_0,\widehat P_{\mathrm{rel}})\to0\) in probability if \(T_n\to\infty\).
\item if \(\nu_\infty>d_\beta\), then \(\widehat m_n\to\infty\) in probability and, with probability tending to one, \(c_-\,c_\infty\ \le\ \widehat m_n\,s^2\tilde\sigma_n^2\ \le\ c_+\,c_\infty\) for constants \(0<c_-\le c_+<\infty\) that depend only on the constants of the assumptions and on the release grid (Appendix~\ref{app:joint_hyp}).
\end{enumerate}
\end{corollary}

The proof is in Appendix~\ref{app:proofs_further}.
Part (i) is Theorem~\ref{thm:asy_index} at the released size.
Part (ii) is Theorem~\ref{thm:main_fidelity} at the released size, and its terms are those of \eqref{eq:u_curve}.
Part (iii) shows that the selected size is a bounded multiple of \(c_\infty b_n^2/(s\sigma_nR)^2\), the size at which a release starts to reveal the trained parameter to the precision of its own noise.
The same conclusions hold for a deterministic public size \(m_{\mathrm{pub},n}\to\infty\) with \(\mathbb P(m_{\mathrm{pub},n}\le\widehat m_n)\to1\).
Remark~\ref{rem:joint_example} gives tuning sequences that satisfy the hypotheses.

\begin{remark}[Tuning sequences for Corollary~\ref{cor:joint_regime}]\label{rem:joint_example}
Let \(b_n=C_bn^{\varpi}\) with \(\varpi\in(0,1]\) and \(q_n\le\bar q<1\), \(R_n=R_0\log b_n\), \(\sigma_n^2=b_n^{1+\gamma}\) with \(\gamma\in(0,1)\), and let \(T_nq_n^2/\sigma_n^2\) be bounded and bounded away from zero, so that \(T_n\) grows polynomially in \(n\).
Then \(\sigma_n^2/b_n=b_n^{\gamma}\to\infty\), \(\tilde\sigma_n^2=R_0^2b_n^{\gamma-1}\log^2b_n\to0\) and \(\log T_n=O(\log n)\), so parts (i)--(iii) and (v) of Assumption~\ref{ass:asy_tuning} hold.
Parts (iv) and (vi) concern the accountant and the release grid and are checked numerically.
When \(\nu_\infty>d_\beta\), part (iii) of the corollary gives \(\widehat m_n\asymp b_n^{1-\gamma}/\log^2b_n\).
Theorem~\ref{thm:asy_index} allows this growing clipping radius.
A fixed \(R\) works equally and removes the logarithmic factors.
A growing radius does not relax hypothesis (a), because Assumption~\ref{ass:asy_loss} asks for inactive clipping at every record in \(\mathcal X_*\).
In this regime \(T_n\to\infty\), so the remainder \(r_K\rho^{T_n}\) of Theorem~\ref{thm:main_fidelity} vanishes.
\end{remark}

\subsubsection{Release error at a finite sample size}\label{app:u_curve}

At a public size \(m_{\mathrm{pub}}\), Theorem~\ref{thm:main_fidelity} and Theorem~\ref{thm:downstream_gap} bound the error \(\mathcal E(\sigma,m_{\mathrm{pub}})\) of the released data, a Wasserstein distance or an excess downstream risk, by
\begin{equation}\label{eq:u_curve}
\mathcal E(\sigma,m_{\mathrm{pub}})\lesssim
r_n(\sigma)+r(m_{\mathrm{pub}}),
\end{equation}
where \(r(m)=m^{-1/d_x}\) for the Wasserstein distance on a compact record space of dimension at least three.
A downstream task can have its own rate (Theorem~\ref{thm:downstream_gap}).
If \(P_0\) and every \(P_\theta\), \(\theta\in K\), are supported on a compact submanifold of dimension \(d_{\mathcal S}\ge3\) with positive reach, Theorem~1 of \citet{weed2019sharp} improves this to \(r(m)=m^{-1/s}\) for every \(s>d_{\mathcal S}\).
At fixed training settings apart from \(\sigma\), the noise term grows linearly in \(\sigma\).
A release rule that permits larger sizes at higher noise can reduce the sampling term.
Figure~\ref{fig:u_curve} evaluates {the generator error--sampling error trade-off} for the MNIST design with the estimated release size \eqref{eq:mhat_closed}.
It does not identify an optimal noise multiplier.

\section{Additional experimental results}\label{app:additional_results}

\subsection{Multistep Bernoulli reproduction and audit}\label{app:stationary_study}

At full batch, the variation term for minibatches in \eqref{eq:stationary_error} equals zero.
For each number of background ones, the successive Gaussian endpoint means differ by \((1-a^T)/n\).
The increasing likelihood ratio of the two Gaussian densities carries through the binomial kernel, which is ordered by likelihood ratio in the count.
In fact, multiplying and subtracting the two count probabilities for ordered counts gives a double integral with nonnegative integrand on ordered latent draws, since each of the Gaussian and binomial likelihood ratios is increasing.
The decoder projection preserves the ordering.
We evaluate randomized upper-tail power at level \(0.05\) by Gaussian integration on the interior decoder interval with exact tail masses at the boundaries.
We use \(96\) and \(192\) Gauss--Legendre nodes and check agreement of the numerical crossing and the displayed curve.
Reflection reduces the reverse orientation to another enumerated background at \(\theta_0=1/2\).
The reported integer boundaries are numerical solutions of the count experiment.
The public upper bound \eqref{eq:stationary_public} includes the analytical error for clipping.

For fidelity we average over the binomial distribution of the confidential count and the Gaussian perturbation of the endpoint.
If \(H\) denotes the projected endpoint and \(p=1/2\), the mean squared error is \(\mathbb E(H-p)^2+\mathbb E[H(1-H)]/m\).
We use the same integration for both terms.

For each audit size, we use the worst background found by enumerating the known count model before generating audit runs.
We calibrate a jittered count threshold on \(200{,}000\) null draws targeting FPR \(0.047\).
The frozen threshold is tested on \(300{,}000\) fresh null draws and \(300{,}000\) fresh alternative draws.
One-sided exact binomial intervals with Bonferroni correction give simultaneous \(95\%\) coverage for the three FPR upper bounds and three TPR lower bounds.
The audit draws use the Gaussian endpoint count law.
The clipping error in \eqref{eq:stationary_error} bounds the change in rejection probability for the actual clipped recursion.

\begin{table}[!htbp]
\centering
\small
\caption{
Matched audit of the multistep count experiment at \(n=81\).
  The upper and lower bounds are simultaneous across the three public sizes.
}
\label{tab:stationary_audit}

\begin{tabular}{rrrrrr}
\toprule
Size & Background ones & FPR & FPR upper & TPR & TPR lower\\
\midrule
500 & 9 & 0.0474 & 0.0484 & 0.2005 & 0.1988\\
1,000 & 9 & 0.0475 & 0.0484 & 0.2919 & 0.2899\\
2,000 & 71 & 0.0468 & 0.0477 & 0.4193 & 0.4171\\
\bottomrule
\end{tabular}

\end{table}

\subsection{Scalar mechanism and public certificates}\label{app:scalar_certificates_v3}

\begin{figure}[!htbp]

\centering
\includegraphics[width=0.90\linewidth]{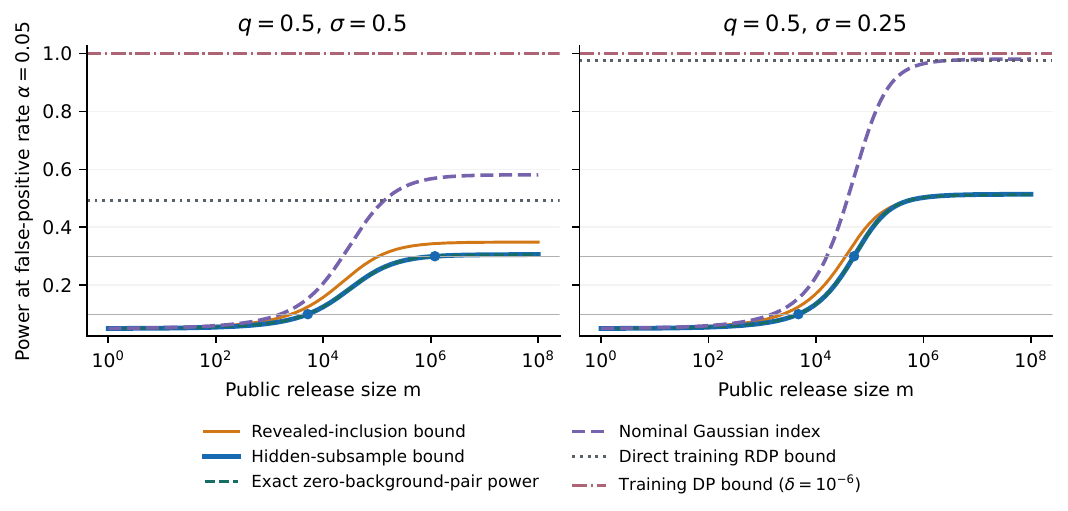}
\caption{Scalar release power and accounting bounds as functions of the release size.
  The \emph{Hidden-subsample bound} coincides with the \emph{Exact zero-background-pair power} curve on its first branch (Appendix~\ref{app:scalar_certificates_v3}).
  Its marked boundaries give exact worst-pair capacities for the indicated targets.
  The other release-size curves show the \emph{Revealed-inclusion bound} and the \emph{Nominal Gaussian index}.
  The horizontal lines labeled \emph{Direct training RDP bound} and \emph{Training DP bound} give the direct testing bound and the minimum of the two directional DP bounds and one, respectively.}
\label{fig:exact_fswor_v2}
\figurealttext{At both noise levels, exact power and the hidden-subsample bound rise together with release size.
  They level off near 0.30 at noise 0.50 and near 0.51 at noise 0.25.}

\end{figure}

\paragraph{A finite-sample public release certificate.}\label{sec:exact_certificate}
Let \(x_i\in[0,c]\), \(0<c<R\), \(s,\sigma,\gamma>0\), and \(1\le b<n\).
Take one NoisySGD step \eqref{eq:noisysgd_main} from zero, with minibatch \(\mathcal B\) and loss \(\ell(\theta;x)=-x\theta\), and clipping is inactive.
The trained scalar and the \(m\) synthetic draws satisfy
\[
  \widehat\theta=\frac{s}{b}\sum_{i\in\mathcal B}x_i-s\zeta,\qquad
  \zeta\sim N(0,(\sigma R/b)^2),\qquad
  Y_j\mid\widehat\theta\overset{\mathrm{i.i.d.}}{\sim}N(\widehat\theta,\gamma^2).
\]
The minibatch, training noise and synthetic innovations are independent.
For a public positive integer \(m\) write
\[
  q=b/n,\qquad \varsigma=s\sigma R/b,\qquad h=sc/b,\qquad
  v_m=\varsigma^2+\gamma^2/m,\qquad d_m=h/\sqrt{v_m}.
\]

\begin{proposition}[Exact pairwise power and a uniform public-size certificate]
\label{prop:one_step_public_certificate}
Fix \(0<\alpha<1\).
For the ordered pair whose null data are all zero and whose alternative replaces one zero by \(c\), the optimal disclosure power of the released draws is \((1-q)\alpha+qB_\alpha(d_m)\).
For every ordered pair of datasets in \([0,c]^n\) differing in one record, the fixed-size disclosure power is at most \(H_{\alpha,q}(d_m)\), where
\begin{align}
  L&=\max\{0,(\alpha+q-1)/q\},\qquad U=\min\{1,\alpha/q\},\nonumber\\
  a_d&=\min\{U,\max\{L,\Phi(-d/2)\}\},\nonumber\\
  H_{\alpha,q}(d)&=\alpha+q\{B_{a_d}(d)-a_d\}\le B_\alpha(d).
  \label{eq:one_step_flag_bound}
\end{align}
Consequently, choosing the largest \(m\) on a finite public grid for which \(H_{\alpha,q}(d_m)\le\beta\), with an empty release if none qualifies, gives a finite-sample  \((\alpha,\beta)\) -ODP release uniformly over these pairs, for \( \alpha\le\beta<1\).
Its length depends only on public inputs.
\end{proposition}

The proof is in Appendix~\ref{app:proofs_exp}.

On the full integer grid the bound has a simple inversion.
For \(\alpha<\beta\), if \(H_{\alpha,q}(h/\varsigma)\le\beta\) then every finite size qualifies.
Otherwise there is a unique \(d_\beta^{\mathrm{pub}}\in(0,h/\varsigma)\) with \(H_{\alpha,q}(d_\beta^{\mathrm{pub}})=\beta\), and the largest certified size is
\[
 \left\lfloor\frac{\gamma^2}{h^2/(d_\beta^{\mathrm{pub}})^2-\varsigma^2}\right\rfloor .
\]
Indeed \(H_{\alpha,q}\) is continuous and strictly increasing at finite \(d\): for \(0<\alpha,q<1\), the maximizing \(a_d\) is interior to \((0,1)\), and \(B_{a_d}(d)\) is strictly increasing in \(d\).

\paragraph{A sharper hidden-subsample bound.}
The mean of the released Gaussian rows is sufficient.
Their centered residuals are independent of the data.
Both the confidential $n$-record datasets and the sampled $b$-record datasets use replace-one adjacency.
For any $u=(u_1,\ldots,u_b)\in[0,c]^b$, define $M_{b,m}(u)=(s/b)\sum_i u_i+Z$, with $Z\sim N(0,v_m)$.
Its mean changes by at most $h$ under one replacement, so it is $G_{d_m}$-DP uniformly on $[0,c]^b$.
The released mean has exactly the law of $M_{b,m}\circ\mathtt{Sample}_b$, where $\mathtt{Sample}_b$ selects a uniform $b$-subset of $n$ records and keeps the selection hidden.
Theorem~9 of \citet{dong2022gaussian} uses this fixed-size sampling scheme and this adjacency.
Its equation~(13) therefore gives, for every ordered neighboring pair in $[0,c]^n$, \(\mathrm{ODP}_\alpha(m,\mathcal M_\sigma) \le U^{\mathrm{sub}}_{\alpha,q}(d_m):=1-C_q(G_{d_m})(\alpha), \quad G_d(a)=1-B_a(d)\).
For completeness, with $f_{q,d}(a)=qG_d(a)+(1-q)(1-a)$ and $x_d=\Phi(-d/2)$,
\[
 C_q(G_d)(a)=
 \begin{cases}
 f_{q,d}(a),&0\le a\le x_d,\\
 x_d+f_{q,d}(x_d)-a,&x_d\le a\le f_{q,d}(x_d),\\
 f_{q,d}^{-1}(a),&f_{q,d}(x_d)\le a\le1.
 \end{cases}
\]
Here the inverse is that of the decreasing continuous function $f_{q,d}$.
On the first branch, $U^{\mathrm{sub}}_{\alpha,q}(d)=(1-q)\alpha+qB_\alpha(d)$, attained by the specified zero-background pair.
For all nine designs and both caps of Section~\ref{sec:benchmark}, every binding capacity lies strictly inside this branch.
In each nonbinding case the full envelope at $d=h/\varsigma$ is below the cap.
Thus the capacities reported there are exact over the declared dataset class.
Table~\ref{tab:scalar_all_q} lists all eighteen designs.

\begin{table}[!htbp]
\centering
\footnotesize
\caption{Scalar release sizes for all designs of Section~\ref{sec:benchmark} (\(n=20\), \(s=0.1\), \(c=0.9\), \(R=\gamma=1\), \(\alpha=0.05\)).
  Exact: exact worst-pair capacity.
  Revealed: size under the revealed-inclusion envelope.
  Estimated: estimated release size.}
\label{tab:scalar_all_q}
{\footnotesize\setlength{\tabcolsep}{4pt}%
\begin{tabular}{@{}cc rrr rrr@{}}
\toprule
& & \multicolumn{3}{c}{\(\beta=0.10\)} & \multicolumn{3}{c}{\(\beta=0.30\)} \\
\cmidrule(lr){3-5}\cmidrule(l){6-8}
\(q\) & \(\sigma\) & Exact & Revealed & Estimated & Exact & Revealed & Estimated \\
\midrule
0.1 & 0.25 & 2,041 & 1,045 & 145 & $\infty$ & $\infty$ & 1,710 \\
 & 0.50 & 47,641 & 2,050 & 143 & $\infty$ & $\infty$ & 5,723 \\
 & 1.00 & $\infty$ & $\infty$ & 165 & $\infty$ & $\infty$ & $\infty$ \\
\addlinespace
0.5 & 0.25 & 4,704 & 2,425 & 1,539 & 51,047 & 35,547 & 15,952 \\
 & 0.50 & 5,159 & 2,541 & 1,603 & 1,191,041 & 106,592 & 23,159 \\
 & 1.00 & 8,416 & 3,139 & 1,832 & $\infty$ & $\infty$ & $\infty$ \\
\addlinespace
0.8 & 0.25 & 5,970 & 4,708 & 3,803 & 60,671 & 52,700 & 39,284 \\
 & 0.50 & 6,243 & 4,876 & 4,006 & 109,195 & 85,830 & 57,135 \\
 & 1.00 & 7,641 & 5,689 & 4,581 & $\infty$ & $\infty$ & $\infty$ \\
\bottomrule
\end{tabular}}
\par\smallskip\parbox{\linewidth}{\footnotesize \(\infty\): all finite sizes satisfy the criterion.}
\end{table}

\paragraph{Accounting and validation.}
For the scalar model, revealing the random minibatch gives
\begin{equation}\label{eq:scalar_rdp_v2}
 \mathcal R^{\mathrm{flag}}_\lambda=
 \frac{\log\{1-q+q\exp[\lambda(\lambda-1)(c/(\sigma R))^2/2]\}}{\lambda-1}.
\end{equation}
The conditional shift is zero when the replaced record is absent and at most $c/(\sigma R)$ when present.
We evaluate 31 orders from $1.01$ to $256$, using the same bounds for the direct binary envelope, DP conversion at \(\delta=10^{-6}\) and the accountant radius on 200 geometric levels from \(10^{-12}\) to \(1/2\).
The orders are \(1.01+0.09j\) for \(0\le j\le11\), the integers \(3,\ldots,16\), and \(24,32,64,128,256\).
The plotted DP bound is \(\min\{1,e^\varepsilon\alpha+\delta,1-e^{-\varepsilon}(1-\alpha-\delta)\}\), with \(\varepsilon\) from the conversion of \citet{balle2020hypothesis}.
The exact-curve validation uses $200{,}000$ independent runs per hypothesis and public size and an analytic level-$0.05$ threshold.
Its prespecified tolerance is six binomial standard errors plus one observation.
All checks pass, including monotonicity and each integer boundary and its successor.

\FloatBarrier
\subsection{A matched replace-one audit}\label{sec:matched_audit_v2}

We audit the zero-background pair of Section~\ref{sec:benchmark} at $q=0.5$, $\sigma=0.5$ and the other public settings there ($n=20$, $c=0.9$).
Each training run produces one release-only score, its sample mean.
Runs are independent, and each contains one target under test.
The public release sizes are $2{,}541$, $5{,}159$ and $1{,}000{,}000$.

For each size, $20{,}000$ independent null training runs calibrate the threshold.
We use their $19{,}072$nd ascending score and reject above it.
Proposition~\ref{prop:audit_orderstat_v2} shows that the threshold's population false-positive rate is at most $0.05$ with probability $0.990406$ over calibration.
A separate set of $200{,}000$ null runs and $200{,}000$ alternative runs evaluates this fixed threshold.
We report the TPR, or power, and a one-sided 99\% Clopper--Pearson upper bound for the FPR \citep{clopper1934use}.
Coverage is marginal for each size, and we make no simultaneous coverage claim.

\begin{proposition}[Order-statistic false-positive control]\label{prop:audit_orderstat_v2}
Let a release-only score have continuous null distribution $F_0$, and let $S_1,\ldots,S_N$ be independent null calibration scores.
For $\alpha,\delta\in(0,1)$ choose the smallest $k\in\{1,\ldots,N\}$ with \(\mathbb P\{\operatorname{Bin}(N,1-\alpha)\ge k\}\le\delta\).
Use threshold $T=S_{(k)}$ and rejection event $S>T$, and set $T=+\infty$ if no such $k$ exists.
Then the threshold's population false-positive rate satisfies \(\mathbb P_{\mathrm{cal}}\{1-F_0(T)\le\alpha\}\ge1-\delta\).
Independent null and alternative evaluation runs, with one decision per run, give binomial counts conditional on $T$ and hence valid marginal Clopper--Pearson intervals.
\end{proposition}

For $N=20{,}000$, $\alpha=0.05$ and $\delta=0.01$, the rank is $19{,}072$.
The probability of exceeding the target population level is $0.00959433$, whereas the preceding rank would give $0.01048178$.
In the scalar model a threshold $T$ has population level $a(T)=1-\Phi(T/\sqrt{v_m})$ and exact power $(1-q)a(T)+qB_{a(T)}(d_m)$.

\begin{table}[!htbp]
\centering
\footnotesize
\caption{Matched replace-one audit in the scalar model, with thresholds from independent null calibration runs.
  Exact power is evaluated at the threshold's population false-positive rate, available analytically here, not at the random evaluation FPR.
  The coverage of the 99\% upper FPR bound is described in the text.}
\label{tab:matched_audit_v2}
{\footnotesize\setlength{\tabcolsep}{4pt}%
\begin{tabular}{@{}rcccc@{}}
\toprule
\(m\) & Evaluation FPR & 99\% upper FPR & TPR & Exact power \\
\midrule
2,541 & 0.0467 & 0.0478 & 0.0755 & 0.0762 \\
5,159 & 0.0472 & 0.0483 & 0.0943 & 0.0942 \\
1,000,000 & 0.0452 & 0.0463 & 0.2864 & 0.2861 \\
\bottomrule
\end{tabular}}
\end{table}

Every reported 99\% false-positive upper bound is below $0.05$ (Table~\ref{tab:matched_audit_v2}).
The measured powers agree with the exact powers at the achieved population levels.
At \(m=10^6\) the power exceeds the cap \(0.10\).

\FloatBarrier
\subsection{Neural data, generators and baselines} \label{sec:exp_setup}

MNIST \citep{lecun1998gradient} and Adult \citep{adult} are standard benchmarks.
Adult's six continuous features are standardized, and each categorical feature is dummy-coded with one category dropped.
The \(n\) training rows are drawn from its \(30{,}162\) complete training rows, and macro-F1 is reported because the label is imbalanced.
The standardization constants and the category levels are computed from the full training file.
We treat them as public, so for Adult the accounting bounds cover replacing one encoded record with this preprocessing fixed.
Simu has a known law: a latent \(z\sim\mathcal N(0,\operatorname{diag}(1,\ldots,5))\) is mapped into \(\mathbb R^{10}\) linearly for class \(1\), giving a rank-five Gaussian, and by nonlinear coordinate maps (trigonometric, hyperbolic, logarithmic, square-root, arctangent, quadratic and pairwise-product) for class \(0\), with balanced classes.
Downstream classifiers are a convolutional network for MNIST and multilayer perceptrons for the tables, scored on the official or full test sets.

\paragraph{Generators and training.}
All runs compute the reference path by full-batch gradient descent and train privately by NoisySGD \eqref{eq:noisysgd_main} from the same initialization, with the settings of Section~\ref{sec:neural_results_v3}.
MNIST images have \(28\times28\) pixels, Adult has \(96\) features (six continuous, the rest dummy indicators), and Simu has \(10\).
For MNIST the generator is an optimal-transport flow-matching model \citep{lipman2023flowmatching} whose U-Net has \(16\) channels, channel multipliers \(1\), \(2\) and \(4\), and \(969{,}233\) parameters.
For Adult it is a flow-matching model trained with the TabbyFlow objective under fixed loss weights \citep{guzmancordero2025tabbyflow}, whose network is a multilayer perceptron with hidden width \(256\), four residual blocks and \(447{,}328\) parameters.
For Simu it is a conditional variational autoencoder (VAE) \citep{kingma2014auto,sohn2015learning} with hidden width \(128\), four layers, latent dimension \(16\) and \(128{,}714\) parameters.
All three generators are label-conditional: a released record draws a label from a public prior and then the features given the label.

\paragraph{Computing the estimate.}
The accounting bounds are those of Proposition~\ref{prop:rdp_fswor}, evaluated at \(29\) R\'enyi orders between \(1.01\) and \(256\) with truncation orders \(J_{\mathrm{acc}}\in\{3,4,5,6\}\) and no \((\varepsilon,\delta)\) conversion, and \(\accRadius\) is \eqref{eq:nu_main} on \(200\) geometrically spaced levels in \([10^{-12},1/2]\).
The eight directions of Section~\ref{sec:neural_results_v3} are the leading Hessian and Fisher eigenvectors at the end of the reference path.
\(\Sighat\) averages each Hessian over one random subsample of \(n_H=1{,}024\) records, and \(\Gamhat\) uses \(N=48\) score draws and \(\varrho=10^{-6}\).
Exact scores of the release samplers are costly to compute, so \(\Gamhat\) uses surrogate log-densities.
These integrate a discretized probability-flow ordinary differential equation for MNIST and Adult, treating Adult's indicator columns as continuous, and use a VAE likelihood with Gaussian decoder noise for Simu.
The estimate is computed on \(20\) sizes per decade between \(1\) and \(10^{12}\).
Beyond training, it costs a noise-free reference path, Hessian--vector products and score evaluations.
These are the analysis settings for the reported designs.

\paragraph{Baselines.}
\emph{DP-only} keeps the training settings of Section~\ref{sec:neural_results_v3} and raises \(\sigma\) to the values in Table~\ref{tab:same_noise}, near the one-sided DP cutoff \(\varepsilon\le\log\{(\beta-\delta)/\alpha\}\) at \(\delta=1/n\), using \citet{balle2020hypothesis}.
At the printed noise multipliers, the one-sided bounds differ from the targets by less than \(7\times10^{-5}\).
Noise multipliers at two decimal places that meet the one-sided targets for fixed settings and a public size are \(39.93,94.75\) for MNIST, \(26.36,60.75\) for Adult and \(10.76,23.73\) for Simu, in cap order \(0.30,0.10\).
On MNIST it is evaluated both at the ODP release size of the same seed and at all \(60{,}000\) records.
\emph{Direct LDP} perturbs every record, label included, once by an \(\varepsilon\)-LDP randomizer with \(\varepsilon=\log(\beta/\alpha)\).
The label receives \(30\%\) of the budget through generalized randomized response \citep{wang2017locally} and the features receive the rest, so the two budgets sum to \(\varepsilon\).
For MNIST, with pixels scaled to \([-1,1]\), the randomizer adds Laplace noise either to the \(49\) means of \(4\times4\) pixel blocks, as in pixelization \citep{dppix}, or to the \(16\) lowest-frequency discrete cosine transform (DCT) coefficients, clipped to \([-8,8]\).
The noise is calibrated to coordinatewise upper bounds on the \(L_1\) distance between feature vectors, \(98\) for the block means and \(256\) for the coefficients.
The guarantee therefore covers the whole image, whereas \citet{dppix} protects a fixed number of pixels.
For the tables the feature budget is divided equally among the attributes.
A continuous attribute is clipped to a public range and released by the piecewise mechanism \citep{wang2019collecting}, and a categorical attribute by generalized randomized response.

\paragraph{Evaluation.}
Each classifier is trained only on the release, with early stopping on a held-out tenth of it.
Seeds, scoring and the real-data reference are as stated with Table~\ref{tab:utility}.

\FloatBarrier
\subsection{Same noise: the DP bound and the estimated release size}\label{sec:exp_index}

\begin{table}[!htbp]
\centering
\footnotesize
\caption{The DP bound and the estimated release size of the same trained generators.
  DP bound: \(e^{\varepsilon}\alpha+\delta\) for the \((\varepsilon,\delta=1/n)\) guarantee of the training noise, at \(\alpha=0.05\).
  \(B_\alpha(\accRadius)\): limit of the index as \(m\to\infty\), the Gaussian envelope for the retained parameter coordinates.
  \(\widehat m\) is the largest grid size with projected Gaussian power index at most \(\beta\), as in Algorithm~\ref{alg:release}.
  Values summarize three private-training seeds.}
\label{tab:same_noise}
{\footnotesize\setlength{\tabcolsep}{3pt}%
\begin{tabular}{@{}lcccc@{}}
\toprule
& MNIST, \(R=7\) & MNIST, \(R=3\) & Adult, \(n=10000\) & Simu, \(n=5000\) \\
\midrule
\(s\) & 0.02 & 0.02 & 0.005 & 0.005 \\
\(T\) & 1{,}500 & 1{,}500 & 750 & 500 \\
\(b\) (\(q\)) & 12{,}000 (0.2) & 12{,}000 (0.2) & 2{,}000 (0.2) & 500 (0.1) \\
\(R\) & 7 & 3 & 40 & 3 \\
\(\sigma\) & 15 & 15 & 3.5 & 4.84 \\
DP-only \(\sigma\) & 39.93 & 94.74 & 26.36, 60.75 & 10.75, 23.72 \\
\(\varepsilon\) & 5.79 & 5.79 & 57.2 & 5.65 \\
DP bound & 16 & 16 & \(3.6\times10^{23}\) & 14 \\
\addlinespace
\(\accRadius\) & 1.30 & 1.30 & 7.54 & 1.43 \\
\(B_\alpha(\accRadius)\) & 0.36 & 0.36 & 1.00 & 0.42 \\
\(\widehat m(0.30)\) & 35{,}481--44{,}668 & \(2.5\times10^{5}\)--\(2.8\times10^{5}\) & \(4.5\times10^{7}\)--\(5.0\times10^{7}\) & \(2.8\times10^{10}\)--\(3.2\times10^{10}\) \\
\(\widehat m(0.10)\) & 1{,}000--1{,}259 & 7{,}079--7{,}943 & \(4.5\times10^{6}\)--\(5.0\times10^{6}\) & \(1.3\times10^{9}\)--\(1.4\times10^{9}\) \\
Released size & \(\widehat m(0.30)\) & \(\widehat m(0.10)\) & 10{,}000 & 5{,}000 \\
\bottomrule
\end{tabular}}
\par\smallskip\parbox{\linewidth}{\footnotesize \(\varepsilon\) and \(\accRadius\) as in Section~\ref{sec:neural_results_v3}. The displayed powers use the unrounded accountant outputs. A one-sided DP bound above one is uninformative. DP-only \(\sigma\) is the noise multiplier of the DP-only baseline, for the cap \(0.30\) in the first MNIST column, \(0.10\) in the second, and for the caps \(0.30\) and \(0.10\) in that order for Adult and Simu. \(d_\beta=1.12\) for \(\beta=0.30\) and \(0.36\) for \(\beta=0.10\).}
\end{table}

For the same fitted generator, the ratio of continuous cutoffs in \eqref{eq:mhat_closed} at caps \(0.30\) and \(0.10\) cancels the information scale.
It is about \(35\) for MNIST, \(9.70\) for Adult and \(22.8\) for Simu.
Rounding the cutoffs to the release grid also affects their ratio.

\paragraph{Sensitivity of the Adult and Simu cutoffs.}

For Simu we repeated the projected sizing calculations with three fresh fits of the generator using the archived training configurations.
For Adult we used the three fits of Table~\ref{tab:utility}.
The Simu ranges reproduce Table~\ref{tab:same_noise} at its reported precision.
Table~\ref{tab:adult_simu_ridge} compares two ridges using the same fitted parameters, eight directions, propagated covariance and \(48\) score draws within each fit.

With \(48\) draws, the empirical Fisher has rank at most \(48\).
Components of the analysis basis outside the sampled score span contribute to the projected inverse Fisher with weight \(\varrho^{-1}\).
The estimates can therefore depend strongly on \(\varrho\).
For Adult, the last Gaussian noise injection alone gives \(\widehat\Sigma_{\mathrm{full}}\succeq (s\sigma R/b)^2I\) in the ambient plug-in calculation.
With \(F_\varrho=\widehat F_N+\varrho I\), this implies
\[
 \lambda_{\max}\!\left(F_\varrho^{1/2}\widehat\Sigma_{\mathrm{full}}F_\varrho^{1/2}\right)
 \ge (s\sigma R/b)^2\lambda_{\max}(F_\varrho).
\]
Using the same score draws, this lower bound on the information scale puts the ambient plug-in cutoff below one record at both targets for all three Adult fits.
This is a diagnostic of the fitted Gaussian index.
A privacy guarantee for the release requires control of the omitted directions and the comparison error.

\begin{table}[!htbp]
\centering
\footnotesize
\caption{Estimated maximum release sizes for Adult and Simu under the projected Gaussian power index at \(\alpha=0.05\).
  Values summarize three private fits per dataset, each evaluated at both caps and both ridges.}
\label{tab:adult_simu_ridge}

\begin{tabular}{lccc}
\toprule
Dataset & \(\beta\) & \(\varrho=10^{-6}\) & \(\varrho=10^{-4}\) \\
\midrule
Adult & \(0.30\) & \((4.5\text{--}5.0)\times10^{7}\) & \((4.5\text{--}5.0)\times10^{5}\) \\
Adult & \(0.10\) & \((4.5\text{--}5.0)\times10^{6}\) & \((4.5\text{--}5.0)\times10^{4}\) \\
Simu & \(0.30\) & \((2.8\text{--}3.2)\times10^{10}\) & \(7.9\times10^{8}\) \\
Simu & \(0.10\) & \((1.3\text{--}1.4)\times10^{9}\) & \(3.5\times10^{7}\) \\
\bottomrule
\end{tabular}

\end{table}

\FloatBarrier
\subsection{Utility}\label{app:exp_utility}

In the utility tables below, ``ODP'' uses the projected size for MNIST and \(m=n\) for Adult and Simu.
Audit summaries report the mean \(\pm\) sd when multiple private-training seeds are available.
Table~\ref{tab:utility_seeds} gives the per-seed values of Table~\ref{tab:utility}.

 \paragraph{A sensitivity calculation with fixed release information.}
Figure~\ref{fig:u_curve} evaluates the bound of Appendix~\ref{app:u_curve} for the MNIST design at \(\beta=0.30\).
The radius \(\accRadius(\sigma)\) is computed by the accountant at each \(\sigma\).
Because \(\Sighat\) is proportional to \(\sigma^2\) along the fixed reference path, \(\tauhat_1\) is scaled as \(\sigma^2\) from its value at \(\sigma=15\), anchored at a continuous cutoff of \(40{,}000\) there (near the center of the range in Table~\ref{tab:same_noise}), and \(\Gamhat\) is held at its value at \(\sigma=15\).
Here \(\sigma_\beta\) is the noise multiplier at which \(\accRadius(\sigma)\) reaches \(d_\beta\), beyond which every size qualifies.
\begin{figure}[!htbp]
\centering
\includegraphics[width=0.90\linewidth]{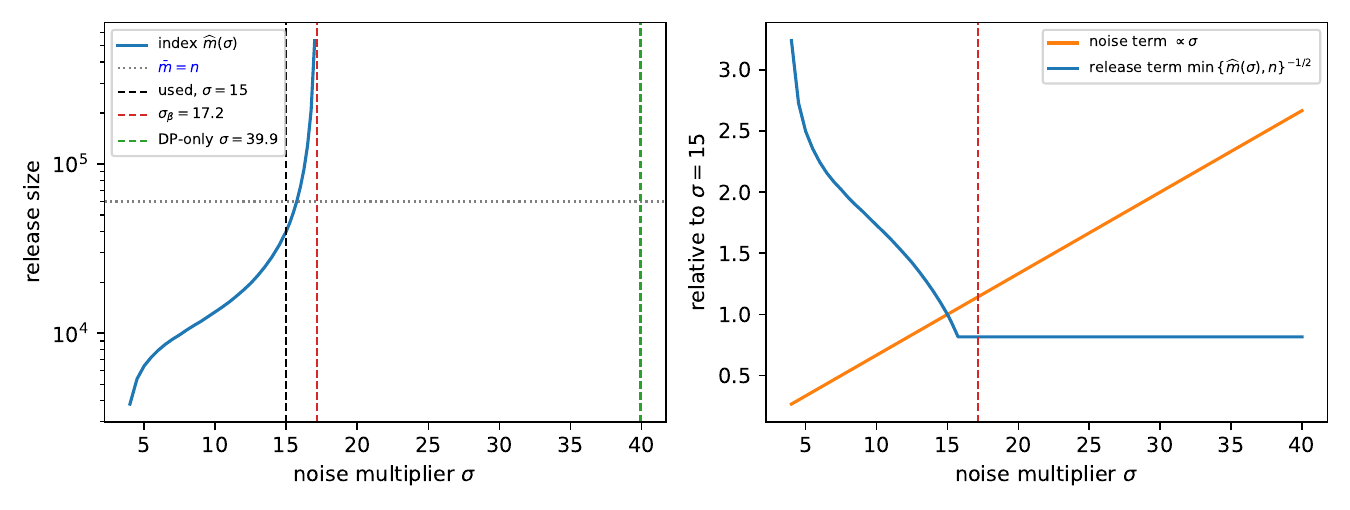}
\caption{The {generator error--sampling error trade-off} of Appendix~\ref{app:u_curve} for the MNIST design (\(n=60{,}000\), \(b=12{,}000\), \(T=1500\), \(\beta=0.30\), \(R=7\)).
  Left shows the continuous cutoff from \eqref{eq:mhat_closed}, with \(\tauhat_1\) extrapolated from \(\sigma=15\) as described in the text.
  The dotted line is \(\bar m=n\), and the dashed lines are \(\sigma=15\) (used in Section~\ref{sec:experiments}), \(\sigma_\beta\) and the DP-only noise multiplier.
  Right: the noise term (\(\propto\sigma\)) and the release term \(r(m_{\mathrm{rel}}(\sigma))\) with the downstream rate \(r(m)=m^{-1/2}\), each relative to its value at \(\sigma=15\).
  Their weights in the error are not known, so their sum is not drawn.}
\label{fig:u_curve}
\figurealttext{The estimated cutoff climbs sharply toward a noise multiplier of 17.2.
  The relative noise term increases linearly, while the relative release term drops and levels off once the cutoff reaches the training sample size.}
\end{figure}

 \begin{table}[!htbp]
\centering
\footnotesize
\caption{Per-seed utility of Table~\ref{tab:utility} for the three private-training seeds, with each entry averaged over 5 classifier seeds.}
\label{tab:utility_seeds}
{\footnotesize\setlength{\tabcolsep}{4pt}%
\begin{tabular}{@{}llccc@{}}
\toprule
Method & \(\beta\) & Seed 1 & Seed 2 & Seed 3 \\
\midrule
\multicolumn{5}{@{}l}{\emph{MNIST}} \\
ODP $\sigma15$ $R7$ & 0.30 & 0.751 (39{,}811) & 0.743 (35{,}481) & 0.736 (44{,}668) \\
ODP $\sigma15$ $R3$ & 0.10 & 0.709 (7{,}943) & 0.706 (7{,}943) & 0.719 (7{,}079) \\
DP-only $\sigma39.93$ $R7$, same size & 0.30 & 0.501 & 0.612 & 0.585 \\
DP-only $\sigma39.93$ $R7$, 60{,}000 & 0.30 & 0.497 & 0.595 & 0.586 \\
DP-only $\sigma94.74$ $R3$, same size & 0.10 & 0.646 & 0.599 & 0.597 \\
DP-only $\sigma94.74$ $R3$, 60{,}000 & 0.10 & 0.492 & 0.460 & 0.431 \\
\addlinespace
\multicolumn{5}{@{}l}{\emph{Adult, $n=10000$ (F1)}} \\
ODP $\sigma3.5$ & both & 0.712 & 0.664 & 0.692 \\
DP-only $\sigma26.36$ & 0.30 & 0.679 & 0.713 & 0.558 \\
DP-only $\sigma60.75$ & 0.10 & 0.559 & 0.457 & 0.455 \\
\addlinespace
\multicolumn{5}{@{}l}{\emph{Simu, $n=5000$}} \\
ODP $\sigma4.84$ & both & 0.782 & 0.735 & 0.787 \\
DP-only $\sigma10.75$ & 0.30 & 0.761 & 0.719 & 0.776 \\
DP-only $\sigma23.72$ & 0.10 & 0.708 & 0.759 & 0.727 \\
\bottomrule
\end{tabular}}
\par\smallskip\parbox{\linewidth}{\footnotesize Parentheses give the MNIST release sizes.}
\end{table}

\FloatBarrier
\subsection{Membership audits}\label{app:exp_audits}

Tables~\ref{tab:canary_confirm} and~\ref{tab:mia_mnist} give the declared-pair audits of Section~\ref{sec:exp_audits} on Adult and MNIST.

Table~\ref{tab:canary_dose} adds \(k\) records to the Adult training data and recomputes the estimate, with \(20\) training runs and fresh seeds at each \(k\).
To limit computation, it uses the smaller design of the Adult audits, with \(n=5{,}000\), \(b=1{,}000\), \(T=1000\), \(\sigma=13\) and \(R=20\).
Far outliers place the continuous Adult columns at their observed minimum or maximum.
Tail records are real records outside the training data whose distance to the nearest training record with the same label lies between the \(0.97\) and \(0.995\) quantiles of that distance among held-out records.
The sets are nested, so each level keeps the records of the lower levels.
Up to \(k=25\) the median estimate changes by less than a factor of two.
At \(k=100\) it is about ten times smaller than without added records, for both sets.
Table~\ref{tab:certificate_canaries} repeats this on Simu with the design of the utility evaluation, \(n=5{,}000\), \(b=500\), \(T=500\), \(\sigma=4.84\) and \(R=3\).
There, far outliers lie \(1.2\) times the \(0.999\)-quantile radius from the class mean, and tail records are chosen as for Adult.
At every level the median estimate stays within a factor of two of its value without added records.
The largest change is for \(50\) or \(100\) tail records, which lower it about \(1.6\)-fold.

\begin{table}[!htbp]
\centering
\footnotesize
\caption{Estimated release sizes of Adult training runs with \(k\) added records, on the smaller design (\(n=5{,}000\), \(\sigma=13\)).
  Median and range over \(20\) training runs per level.}
\label{tab:canary_dose}
{\footnotesize\setlength{\tabcolsep}{2.5pt}%
\begin{tabular}{@{}>{\raggedright\arraybackslash}p{2.2cm}ccccc@{}}
\toprule
& & \multicolumn{2}{c}{\(\widehat m(0.30)\)} & \multicolumn{2}{c}{\(\widehat m(0.10)\)} \\
\cmidrule(lr){3-4}\cmidrule(l){5-6}
Added records & \(\mathrm{cond}(\Sighat)\) & Median & Range & Median & Range \\
\midrule
\multicolumn{6}{@{}l}{\emph{Far outliers}} \\
\(k=0\) & 270--1{,}054 & $3.5\times10^{9}$ & $1.6\times10^{9}$--$5.6\times10^{9}$ & $8.9\times10^{7}$ & $4.0\times10^{7}$--$1.3\times10^{8}$ \\
\(k=1\) & 270--630 & $3.8\times10^{9}$ & $2.5\times10^{9}$--$5.6\times10^{9}$ & $8.9\times10^{7}$ & $6.3\times10^{7}$--$1.4\times10^{8}$ \\
\(k=5\) & 451--3{,}550 & $2.1\times10^{9}$ & $4.5\times10^{8}$--$3.5\times10^{9}$ & $5.0\times10^{7}$ & $1.0\times10^{7}$--$8.9\times10^{7}$ \\
\(k=10\) & 424--1{,}247 & $2.1\times10^{9}$ & $1.3\times10^{9}$--$3.5\times10^{9}$ & $5.0\times10^{7}$ & $3.2\times10^{7}$--$8.9\times10^{7}$ \\
\(k=25\) & 313--582 & $4.0\times10^{9}$ & $2.8\times10^{9}$--$5.6\times10^{9}$ & $8.9\times10^{7}$ & $7.1\times10^{7}$--$1.3\times10^{8}$ \\
\(k=50\) & 1{,}000--4{,}116 & $1.1\times10^{9}$ & $4.5\times10^{8}$--$1.8\times10^{9}$ & $2.4\times10^{7}$ & $1.0\times10^{7}$--$4.0\times10^{7}$ \\
\(k=100\) & 2{,}459--26{,}052 & $3.4\times10^{8}$ & $8.9\times10^{7}$--$1.0\times10^{9}$ & $6.7\times10^{6}$ & $1.8\times10^{6}$--$2.0\times10^{7}$ \\
\(k=200\) & 2{,}818--218{,}048 & $4.7\times10^{8}$ & $1.3\times10^{7}$--$1.0\times10^{9}$ & $7.5\times10^{6}$ & $2.0\times10^{5}$--$1.6\times10^{7}$ \\
\addlinespace
\multicolumn{6}{@{}l}{\emph{Tail records}} \\
\(k=0\) & 298--1{,}265 & $3.4\times10^{9}$ & $1.3\times10^{9}$--$5.6\times10^{9}$ & $7.9\times10^{7}$ & $3.2\times10^{7}$--$1.3\times10^{8}$ \\
\(k=1\) & 270--545 & $4.0\times10^{9}$ & $3.2\times10^{9}$--$6.3\times10^{9}$ & $9.5\times10^{7}$ & $7.1\times10^{7}$--$1.4\times10^{8}$ \\
\(k=5\) & 389--1{,}491 & $2.2\times10^{9}$ & $1.0\times10^{9}$--$4.0\times10^{9}$ & $5.3\times10^{7}$ & $2.5\times10^{7}$--$8.9\times10^{7}$ \\
\(k=10\) & 515--1{,}660 & $2.1\times10^{9}$ & $1.0\times10^{9}$--$3.2\times10^{9}$ & $5.0\times10^{7}$ & $2.5\times10^{7}$--$7.1\times10^{7}$ \\
\(k=25\) & 241--468 & $4.7\times10^{9}$ & $3.2\times10^{9}$--$6.3\times10^{9}$ & $1.1\times10^{8}$ & $7.1\times10^{7}$--$1.4\times10^{8}$ \\
\(k=50\) & 660--2{,}891 & $1.3\times10^{9}$ & $6.3\times10^{8}$--$2.5\times10^{9}$ & $2.8\times10^{7}$ & $1.3\times10^{7}$--$5.6\times10^{7}$ \\
\(k=100\) & 2{,}727--17{,}383 & $3.5\times10^{8}$ & $1.3\times10^{8}$--$7.1\times10^{8}$ & $7.1\times10^{6}$ & $2.5\times10^{6}$--$1.6\times10^{7}$ \\
\bottomrule
\end{tabular}}
\end{table}

\begin{table}[!htbp]
\centering
\footnotesize
\caption{Estimated release sizes of Simu training runs with \(k\) added records, on the design of the utility evaluation (\(n=5{,}000\), \(\sigma=4.84\)).
  Median and range over \(20\) training runs per level.
  The condition number is the same for all runs at a level.}
\label{tab:certificate_canaries}
{\footnotesize\setlength{\tabcolsep}{2.5pt}%
\begin{tabular}{@{}>{\raggedright\arraybackslash}p{2.2cm}ccccc@{}}
\toprule
& & \multicolumn{2}{c}{\(\widehat m(0.30)\)} & \multicolumn{2}{c}{\(\widehat m(0.10)\)} \\
\cmidrule(lr){3-4}\cmidrule(l){5-6}
Added records & \(\mathrm{cond}(\Sighat)\) & Median & Range & Median & Range \\
\midrule
\multicolumn{6}{@{}l}{\emph{Far outliers}} \\
\(k=0\) & 3.8 & $3.5\times10^{10}$ & $3.2\times10^{10}$--$3.5\times10^{10}$ & $1.6\times10^{9}$ & $1.4\times10^{9}$--$1.6\times10^{9}$ \\
\(k=1\) & 3.8 & $3.5\times10^{10}$ & $3.2\times10^{10}$--$3.5\times10^{10}$ & $1.6\times10^{9}$ & $1.4\times10^{9}$--$1.6\times10^{9}$ \\
\(k=5\) & 4.2 & $3.4\times10^{10}$ & $3.2\times10^{10}$--$3.5\times10^{10}$ & $1.4\times10^{9}$ & $1.4\times10^{9}$--$1.6\times10^{9}$ \\
\(k=10\) & 4.1 & $3.2\times10^{10}$ & $3.2\times10^{10}$--$3.5\times10^{10}$ & $1.4\times10^{9}$ & $1.4\times10^{9}$--$1.6\times10^{9}$ \\
\(k=25\) & 4.0 & $3.5\times10^{10}$ & $3.2\times10^{10}$--$3.5\times10^{10}$ & $1.4\times10^{9}$ & $1.4\times10^{9}$--$1.6\times10^{9}$ \\
\(k=50\) & 5.9 & $2.8\times10^{10}$ & $2.5\times10^{10}$--$2.8\times10^{10}$ & $1.1\times10^{9}$ & $1.1\times10^{9}$--$1.3\times10^{9}$ \\
\(k=100\) & 4.8 & $3.5\times10^{10}$ & $3.2\times10^{10}$--$3.5\times10^{10}$ & $1.4\times10^{9}$ & $1.4\times10^{9}$--$1.4\times10^{9}$ \\
\(k=200\) & 4.6 & $4.0\times10^{10}$ & $4.0\times10^{10}$--$4.5\times10^{10}$ & $1.6\times10^{9}$ & $1.4\times10^{9}$--$1.6\times10^{9}$ \\
\addlinespace
\multicolumn{6}{@{}l}{\emph{Tail records}} \\
\(k=0\) & 3.8 & $3.5\times10^{10}$ & $3.2\times10^{10}$--$3.5\times10^{10}$ & $1.6\times10^{9}$ & $1.4\times10^{9}$--$1.6\times10^{9}$ \\
\(k=1\) & 3.8 & $3.5\times10^{10}$ & $3.2\times10^{10}$--$3.5\times10^{10}$ & $1.6\times10^{9}$ & $1.4\times10^{9}$--$1.6\times10^{9}$ \\
\(k=5\) & 4.2 & $3.2\times10^{10}$ & $3.2\times10^{10}$--$3.5\times10^{10}$ & $1.4\times10^{9}$ & $1.3\times10^{9}$--$1.6\times10^{9}$ \\
\(k=10\) & 4.4 & $3.2\times10^{10}$ & $2.8\times10^{10}$--$3.2\times10^{10}$ & $1.4\times10^{9}$ & $1.3\times10^{9}$--$1.4\times10^{9}$ \\
\(k=25\) & 4.4 & $3.2\times10^{10}$ & $2.8\times10^{10}$--$3.5\times10^{10}$ & $1.4\times10^{9}$ & $1.3\times10^{9}$--$1.6\times10^{9}$ \\
\(k=50\) & 7.5 & $2.2\times10^{10}$ & $2.0\times10^{10}$--$2.5\times10^{10}$ & $1.0\times10^{9}$ & $8.9\times10^{8}$--$1.1\times10^{9}$ \\
\(k=100\) & 10.2 & $2.2\times10^{10}$ & $2.2\times10^{10}$--$2.5\times10^{10}$ & $1.0\times10^{9}$ & $8.9\times10^{8}$--$1.0\times10^{9}$ \\
\bottomrule
\end{tabular}}
\end{table}

Table~\ref{tab:canary_confirm} audits one declared pair at the Adult design of Table~\ref{tab:utility}.
The background is the set of \(10{,}000\) training records.
The records \(x'\) and \(z\) are held-out records of the same label.
For each of them, the distance to the nearest training record of that label lies between the \(0.45\) and \(0.55\) quantiles of this distance over held-out records.
Each run trains on the background with \(x'\) under the null or with \(z\) under the alternative, with fresh training and sampling seeds, and draws one stream of synthetic records.
The audit reads nested prefixes of this stream at \(13\) sizes from \(m=10\) to \(m=10^7\), spaced by half a decade.
The score is minus the Euclidean distance, in the encoding used for training, from \(z\) to the nearest released record of its label.
There are \(200\) null and \(200\) alternative runs.
At each size, the threshold is the \(11\)th largest null score, so at most \(10\) of the \(200\) null scores exceed it.
A separate set of \(200\) null runs, not used for the threshold, gives the measured FPR \(\widehat\alpha\) with a Clopper--Pearson 95\% interval.
The \(200\) alternative runs give the TPR with the same interval.
The index at level \(a\) is \(B_a(\accRadius\sqrt{\etahat_1(m)})\), evaluated at \(a=0.05\), at \(\widehat\alpha\) and at the upper end of the interval for \(\widehat\alpha\).
It uses \(\accRadius=7.54\) and the middle of the three fitted values of \(\tauhat_1\).
The other two fits change the index at \(m=10^7\) from \(0.128\) to \(0.124\) and \(0.131\).
The AUC compares the \(200\) alternative runs with all \(400\) null runs, with a percentile bootstrap interval from \(2{,}000\) resamples.

In Table~\ref{tab:canary_confirm}, \(\widehat\alpha\) lies between \(0.055\) and \(0.105\).
Under this threshold rule its expectation is \(11/201\approx0.055\), and the excess reflects the sampling variation of the threshold and of \(\widehat\alpha\).
At every size, the lower end of the 95\% interval of the TPR is at most \(\bhat(\widehat\alpha)\).
The observed attack results are consistent with the fitted index at the measured false-positive rates.
At level \(0.05\), the index rises with the release size, from \(0.050\) at \(m=10\) to \(0.128\) at \(m=10^7\).
From \(m=10^4\) to \(10^7\), the AUC also rises, from \(0.517\) to \(0.532\), consistent with the growth of the index.

\begin{table}[!htbp]
\centering
\footnotesize
\caption{Adult declared-pair audit at the design of Table~\ref{tab:utility}, nearest-distance attack.
  The threshold comes from \(200\) null runs.
  \(\widehat\alpha\) is the FPR on \(200\) further null runs, and the TPR is read on \(200\) alternative runs, both with Clopper--Pearson 95\% intervals.
  \(\bhat(a)\) is the index at level \(a\), evaluated at \(0.05\), at \(\widehat\alpha\) and at the upper end \(\widehat\alpha_{\mathrm{up}}\) of the interval for \(\widehat\alpha\).
  The AUC compares the alternative runs with all \(400\) null runs, with a bootstrap 95\% interval.
  An estimate \(x\) with 95\% interval \([L,U]\) is written \({}_{L}\,x\,{}_{U}\).}
\label{tab:canary_confirm}
{\footnotesize\setlength{\tabcolsep}{4pt}%
\begin{tabular}{@{}rcccccc@{}}
\toprule
\(m\) & \(\bhat(0.05)\) & \(\widehat\alpha\) & \(\bhat(\widehat\alpha)\) & \(\bhat(\widehat\alpha_{\mathrm{up}})\) & TPR & AUC \\
\midrule
\(10\) & 0.050 & \({}_{0.054}\,0.090\,{}_{0.139}\) & 0.090 & 0.139 & \({}_{0.062}\,0.100\,{}_{0.150}\) & \({}_{0.466}\,0.514\,{}_{0.564}\) \\
\(30\) & 0.050 & \({}_{0.054}\,0.090\,{}_{0.139}\) & 0.090 & 0.139 & \({}_{0.046}\,0.080\,{}_{0.127}\) & \({}_{0.483}\,0.534\,{}_{0.584}\) \\
\(100\) & 0.050 & \({}_{0.035}\,0.065\,{}_{0.109}\) & 0.065 & 0.109 & \({}_{0.024}\,0.050\,{}_{0.090}\) & \({}_{0.497}\,0.548\,{}_{0.598}\) \\
\(300\) & 0.050 & \({}_{0.028}\,0.055\,{}_{0.096}\) & 0.055 & 0.097 & \({}_{0.031}\,0.060\,{}_{0.102}\) & \({}_{0.481}\,0.531\,{}_{0.579}\) \\
\(10^3\) & 0.051 & \({}_{0.066}\,0.105\,{}_{0.156}\) & 0.106 & 0.157 & \({}_{0.054}\,0.090\,{}_{0.139}\) & \({}_{0.483}\,0.532\,{}_{0.579}\) \\
\(3\times10^3\) & 0.051 & \({}_{0.046}\,0.080\,{}_{0.127}\) & 0.081 & 0.129 & \({}_{0.062}\,0.100\,{}_{0.150}\) & \({}_{0.479}\,0.527\,{}_{0.574}\) \\
\(10^4\) & 0.052 & \({}_{0.046}\,0.080\,{}_{0.127}\) & 0.082 & 0.130 & \({}_{0.046}\,0.080\,{}_{0.127}\) & \({}_{0.468}\,0.517\,{}_{0.566}\) \\
\(3\times10^4\) & 0.053 & \({}_{0.050}\,0.085\,{}_{0.133}\) & 0.089 & 0.139 & \({}_{0.054}\,0.090\,{}_{0.139}\) & \({}_{0.470}\,0.518\,{}_{0.567}\) \\
\(10^5\) & 0.055 & \({}_{0.046}\,0.080\,{}_{0.127}\) & 0.088 & 0.138 & \({}_{0.062}\,0.100\,{}_{0.150}\) & \({}_{0.476}\,0.525\,{}_{0.573}\) \\
\(3\times10^5\) & 0.060 & \({}_{0.043}\,0.075\,{}_{0.121}\) & 0.088 & 0.139 & \({}_{0.054}\,0.090\,{}_{0.139}\) & \({}_{0.480}\,0.529\,{}_{0.577}\) \\
\(10^6\) & 0.069 & \({}_{0.046}\,0.080\,{}_{0.127}\) & 0.107 & 0.163 & \({}_{0.046}\,0.080\,{}_{0.127}\) & \({}_{0.480}\,0.529\,{}_{0.577}\) \\
\(3\times10^6\) & 0.086 & \({}_{0.043}\,0.075\,{}_{0.121}\) & 0.123 & 0.186 & \({}_{0.043}\,0.075\,{}_{0.121}\) & \({}_{0.481}\,0.529\,{}_{0.576}\) \\
\(10^7\) & 0.128 & \({}_{0.050}\,0.085\,{}_{0.133}\) & 0.194 & 0.273 & \({}_{0.050}\,0.085\,{}_{0.133}\) & \({}_{0.484}\,0.532\,{}_{0.580}\) \\
\bottomrule
\end{tabular}}
\end{table}

Table~\ref{tab:mia_mnist} applies the same audit to MNIST at the design of Table~\ref{tab:utility} with \(R=7\).
The background is the set of \(60{,}000\) training images.
The records \(x'\) and \(z\) are test images of the same label, chosen by the quantile rule used for Adult.
The score is minus the Euclidean distance in pixel space from \(z\) to the nearest released image of its label.
The audit reads the sizes \(m=10^3\), \(10^4\), \(39{,}811\), \(60{,}000\) and \(2\times10^5\).
The third lies in the projected range for cap \(0.30\), and the fourth equals \(n\).
There are \(50\) null runs for the threshold, \(50\) further null runs for \(\widehat\alpha\) and \(50\) alternative runs for the TPR.
At each size, the threshold is the third largest null score, so at most two of the \(50\) null scores exceed it.
The index uses \(\accRadius=1.30\) and the middle of the three fitted values of \(\tauhat_1\).
The other two fits change the index at \(m=2\times10^5\) from \(0.347\) to \(0.346\) and \(0.349\).
The AUC compares the \(50\) alternative runs with the \(100\) null runs, with a percentile bootstrap interval from \(2{,}000\) resamples.

In Table~\ref{tab:mia_mnist}, \(\widehat\alpha\) lies between \(0.040\) and \(0.120\).
Under this threshold rule its expectation is \(3/51\approx0.059\).
At every size except \(m=10^3\), the TPR is at most \(\bhat(\widehat\alpha)\).
At \(m=10^3\), the TPR is \(0.100\) and \(\bhat(\widehat\alpha)=0.078\), and the 95\% interval of the TPR, \([0.033,0.218]\), contains \(0.078\).
The observed attack results are consistent with the fitted index at the measured false-positive rates.
At level \(0.05\), the index rises from \(0.095\) at \(m=10^3\) to \(0.347\) at \(m=2\times10^5\).
The AUC lies between \(0.50\) and \(0.55\) at every size, and each of its intervals contains \(0.5\).

\begin{table}[!htbp]
\centering
\footnotesize
\caption{MNIST declared-pair audit at the design of Table~\ref{tab:utility} with \(R=7\), nearest-distance attack.
  The threshold comes from \(50\) null runs.
  \(\widehat\alpha\) is the FPR on \(50\) further null runs, and the TPR is read on \(50\) alternative runs, both with Clopper--Pearson 95\% intervals.
  The index columns and the interval notation are as in Table~\ref{tab:canary_confirm}.
  The AUC compares the alternative runs with all \(100\) null runs, with a bootstrap 95\% interval.}
\label{tab:mia_mnist}
{\footnotesize\setlength{\tabcolsep}{4pt}%
\begin{tabular}{@{}rcccccc@{}}
\toprule
\(m\) & \(\bhat(0.05)\) & \(\widehat\alpha\) & \(\bhat(\widehat\alpha)\) & \(\bhat(\widehat\alpha_{\mathrm{up}})\) & TPR & AUC \\
\midrule
\(10^3\) & 0.095 & \({}_{0.005}\,0.040\,{}_{0.137}\) & 0.078 & 0.223 & \({}_{0.033}\,0.100\,{}_{0.218}\) & \({}_{0.405}\,0.502\,{}_{0.600}\) \\
\(10^4\) & 0.209 & \({}_{0.005}\,0.040\,{}_{0.137}\) & 0.179 & 0.397 & \({}_{0.001}\,0.020\,{}_{0.106}\) & \({}_{0.404}\,0.506\,{}_{0.607}\) \\
\(39{,}811\) & 0.297 & \({}_{0.005}\,0.040\,{}_{0.137}\) & 0.262 & 0.508 & \({}_{0.005}\,0.040\,{}_{0.137}\) & \({}_{0.442}\,0.542\,{}_{0.640}\) \\
\(60{,}000\) & 0.316 & \({}_{0.022}\,0.080\,{}_{0.192}\) & 0.405 & 0.616 & \({}_{0.001}\,0.020\,{}_{0.106}\) & \({}_{0.438}\,0.540\,{}_{0.641}\) \\
\(2\times10^5\) & 0.347 & \({}_{0.045}\,0.120\,{}_{0.243}\) & 0.531 & 0.711 & \({}_{0.033}\,0.100\,{}_{0.218}\) & \({}_{0.442}\,0.536\,{}_{0.632}\) \\
\bottomrule
\end{tabular}}
\end{table}

\FloatBarrier
\section{Auxiliary results}\label{app:aux}

This appendix states the auxiliary results, with proofs in Appendix~\ref{app:proofs}.

\subsection{Leakage}\label{app:aux_leak}

\subsubsection{The envelope and the remainder}

\begin{proposition}[Exact optimum over the accounting ellipsoid]\label{prop:baseline}
Let \(\Sigma,\Gamma\in\mathbb R^{r\times r}\) be positive definite, let \(\nu\ge0\), and let \(M_m=\Sigma+\Gamma/m\) for \(m>0\).
Then, with \(d_{\mathrm{base}}(m)=\nu\sqrt{\eta_1(m)}\) as defined in Appendix~\ref{app:baseline},
\begin{equation}\label{eq:d_base}
  d_{\mathrm{base}}^2(m)
  =\max_{\Delta^\top\Sigma^{-1}\Delta\le\nu^2}\Delta^\top M_m^{-1}\Delta
  =\nu^2\lambda_{\max}\bigl(\Sigma^{1/2}M_m^{-1}\Sigma^{1/2}\bigr)
  =\nu^2\,\eta_1(m),
\end{equation}
and the maximum is attained at \(\Delta_*=\nu\Sigma^{1/2}u_1\).
\end{proposition}

\begin{lemma}[A uniform level-transfer constant]\label{lem:asy_level}
Let \(0<\alpha<1/2\) and \(C_\alpha:=\exp\{\Phi^{-1}(\alpha)^2/2\}\).
For every \(a\in[\alpha,1]\) and every \(d\ge0\), \(0\ \le\ B_a(d)-B_\alpha(d)\ \le\ C_\alpha\,(a-\alpha)\), with \(B_a(d)\) as in \eqref{eq:np_main}.
At \(\alpha=0.05\), \(C_\alpha=3.868\).
\end{lemma}

\begin{lemma}[The radius gap in terms of the training comparison errors]\label{lem:asy_radius_gap}
Let \(\accRadius\) be given by \eqref{eq:nu_main} on the finite level grid \(\mathcal A\), attained at \(a_*\in\mathcal A\), and put \(U_*:=U_{\mathrm{RDP}}(a_*)<1\) with \(U_{\mathrm{RDP}}\) as in \eqref{eq:rdp_envelope}.
Let \(\nu\) be the radius \eqref{eq:radius_rdp_finite} of Corollary~\ref{cor:radius_rdp_finite}, computed on the levels of \(\mathcal A\) admissible there, with training comparison errors \(e_{\mathrm{tr},0},e_{\mathrm{tr},1}\).
If \(a_*+e_{\mathrm{tr},0}\le1\) and
\[
  \bar u:=\Bigl(1+\frac{e_{\mathrm{tr},0}}{a_*}\Bigr)U_*+e_{\mathrm{tr},1}<1,
\]
then
\[
  0\ \le\ \Delta_\nu=\nu-\accRadius\ \le\
  \frac{e_{\mathrm{tr},0}\,U_*/a_*+e_{\mathrm{tr},1}}{\min\bigl\{\varphi\bigl(\Phi^{-1}(U_*)\bigr),\ \varphi\bigl(\Phi^{-1}(\bar u)\bigr)\bigr\}} .
\]
\end{lemma}

Write \(Q_{D,m}:=\mathcal M_\sigma^{(m)}(D)\), and \(M_m=\Sigma+\Gamma/m\).

\begin{lemma}[Composition of the comparison errors]\label{lem:exp_composition}
Under the training comparison \eqref{eq:exp_train} and Condition~\ref{cond:exp}, for \(i\in\{0,1\}\) and every integer \(m\ge1\),
\[
  d_{\mathrm{TV}}\bigl(Q_{D_n^{(i)},m},\ \mathcal N_r(\muDV_{D_n^{(i)}},M_m)\,\mathcal K_m\bigr)
  \le\ecmp{i}(m).
\]
Consequently, for every measurable test \(\phi:\mathcal X^m\to[0,1]\), the single test \(\psi_m(w):=\int\phi(y)\,\mathcal K_m(w,dy)\), \(w\in\mathbb R^r\), satisfies
\[
  \bigl|\mathbb E_{Q_{D_n^{(i)},m}}[\phi]-\mathbb E_{\mathcal N_r(\muDV_{D_n^{(i)}},M_m)}[\psi_m]\bigr|
  \le\ecmp{i}(m),\qquad i=0,1 .
\]
\end{lemma}

\subsubsection{Training-experiment comparison}

\begin{lemma}[Exact stopped recursion]\label{lem:stopped}
Under Condition~\ref{cond:loc}, on \(\{k<\tex\}\),
\begin{equation}\label{eq:stopped}
  \Delta_{D,k+1}=(I_p-sH_{D,k})\Delta_{D,k}-s\xi_{D,k}-s(H_{\mathcal B_k,k}-H_{D,k})\Delta_{D,k}-s\mathfrak r_k-s\zeta_k,
\end{equation}
with \(\|\mathfrak r_k\|\le L_3\|\Delta_{D,k}\|^2/2\le L_3r_K\|\Delta_{D,k}\|\).
\end{lemma}

\begin{lemma}[Conditional moments of the two fluctuations]\label{lem:action}
Let \(\mathcal H_k\) be generated by \(D\) and everything drawn before \(\mathcal B_k\), and write
\[
  \chi_{n,b}:=\frac{n-b}{b(n-1)}\le\frac{1}{b} .
\]
Then \(\mathbb E[\xi_{D,k}\mid\mathcal H_k]=0\), \(\mathbb E[\|\xi_{D,k}\|^2\mid\mathcal H_k]=\chi_{n,b}S_{g,k}\le S_{g,k}/b\), \(\mathbb E[H_{\mathcal B_k,k}\mid\mathcal H_k]=H_{D,k}\), and for every \(\mathcal H_k\)-measurable random vector \(v\),
\begin{equation}\label{eq:action}
  \mathbb E\bigl[\|(H_{\mathcal B_k,k}-H_{D,k})v\|^2\bigm|\mathcal H_k\bigr]
  =\chi_{n,b}\,v^\top\mathsf S_{H,k}v\le\frac{1}{b}\,v^\top\mathsf S_{H,k}v\le\frac{S_{H,k}}{b}\|v\|^2 .
\end{equation}
The factor \(\chi_{n,b}\) is the finite-population correction of fixed-size sampling without replacement.
If \(\|\nabla^2\ell(\cdot;X_i)\|_{\mathrm{op}}\le L_2\) then \(S_{H,k}\le L_2^2\).
\end{lemma}

\begin{lemma}[Stopped state moments and exit probability]\label{lem:states}
Under Condition~\ref{cond:loc}, let \(S_g^*=\max_kS_{g,k}\), \(S_H^*=\max_kS_{H,k}\), \(\gammaloc=\kappa+s\sqrt{S_H^*/b}+sL_3r_K\), \(\bloc:=s\sqrt{S_g^*/b}+s\tilde\sigma\sqrt p\) and \(\Mloc{k}:=\bloc\sum_{j<k}\gammaloc^j\), so that \(\Mloc{0}=0\) and \(\Mloc{k+1}=\gammaloc\Mloc{k}+\bloc\).
Write, for \(k\ge1\), \(w_k:=\mathbb E\bigl[\mathbf 1\{k-1<\tex\}\|\Delta_{D,k}\|^2\bigm| D\bigr]\), the second moment on the event that the \emph{previous} step was still inside \(K\), so that \(v_k\le w_k\).
Then
\[
  \sqrt{w_{k+1}}\le\gammaloc\sqrt{v_k}+\bloc,
  \qquad \sqrt{v_k}\le\sqrt{w_k}\le\Mloc{k},
  \qquad
  \pex(D)\le\sum_{k=1}^{\Tsgd-1}\frac{w_k}{\kappa_K^2}\le\sum_{k=1}^{\Tsgd-1}\frac{\Mloc{k}^2}{\kappa_K^2}.
\]
If \(\gammaloc<1\) then \(\sqrt{v_k}\le\sqrt{w_k}\le \Cloc:=\bloc/(1-\gammaloc)\) for all \(k\le \Tsgd\) and \(\pex(D)\le(\Tsgd-1)\Cloc^2/\kappa_K^2\).
\end{lemma}

\begin{proposition}[Release reconstruction from a sufficient statistic]
\label{prop:sample_gaussian_reduction}
Let \(\mathcal X\) be a standard Borel space and suppose there are a measurable statistic \(S_m:\mathcal X^m\to\mathbb R^{p}\), a positive definite \(\Gamma\), and a constant \(\Delta_m\ge0\) such that:
\begin{enumerate}[label=(\roman*)]
\item \(S_m\) is sufficient for \(\theta\) in \(\{P_\theta^{(m)}:\theta\in\Theta\}\), in the sense that there is a Markov kernel \(\mathcal K^S_m\) from \(\mathbb R^{p}\) to \(\mathcal X^m\), \emph{not depending on \(\theta\)}, with
\[
  P_\theta^{(m)}=P_{\theta,S_m}\mathcal K^S_m\quad\text{for every }\theta\in\Theta,
  \qquad P_{\theta,S_m}(A):=P_\theta^{(m)}(S_m\in A).
\]
\item \(\sup_{\theta\in\Theta}d_{\mathrm{TV}}\bigl(P_{\theta,S_m},\mathcal N(\theta,m^{-1}\Gamma)\bigr)\le\Delta_m\).
\end{enumerate}
Then, writing \(G_\theta^{(m)}:=\mathcal N(\theta,m^{-1}\Gamma)\),
\begin{equation}\label{eq:suff_kernel}
  \sup_{\theta\in\Theta}
  d_{\mathrm{TV}}\bigl(P_\theta^{(m)},\ G_\theta^{(m)}\mathcal K^S_m\bigr)\le\Delta_m,
\end{equation}
so \eqref{eq:exp_release} holds with \(\mathcal K_m=\mathcal K^S_m\) and \(e_{\mathrm{rel}}(m)=\Delta_m\) when \(V=I_p\) and \(r=p\).
For a basis with \(r<p\), hypotheses (i)--(ii) must instead hold for an \(r\)-dimensional statistic, with \(V^\top\theta\) and an \(r\times r\) covariance in place of \(\theta\) and \(\Gamma\).
In particular, for every measurable test \(\phi_m:\mathcal X^m\to[0,1]\) the single test \(\psi_m(s)=\int\phi_m\,d\mathcal K^S_m(s,\cdot)\) satisfies
\[
  \sup_{\theta\in\Theta}
  \bigl|\E_{P_\theta^{(m)}}[\phi_m]-\E_{G_\theta^{(m)}}[\psi_m]\bigr|\le\Delta_m .
\]
\end{proposition}

\begin{proposition}[Gaussian comparison for the private training output]
\label{prop:verifiable_train_gaussian}
Under Conditions~\ref{cond:train_gaussian} and~\ref{cond:loc}, the right-hand side of \eqref{eq:train_tv} also bounds \(d_{\mathrm{TV}}(\Pi^V_D,\mathcal N_r(\muDV_D,V^\top\Sigma_{n,D}V))\), which supplies \eqref{eq:exp_train} once a common covariance is fixed as in Remark~\ref{rem:common_cov}.
\end{proposition}

\begin{lemma}[Inactive clipping and local empirical derivative control]
\label{lem:inactive_clip_local}
Under Condition~\ref{cond:train_gaussian}, for either test dataset \(D\), every \(\theta\in K\), and every \(i=1,\ldots,n\), \(\clipR{\nabla_\theta \ell(\theta;X_i)} = \nabla_\theta \ell(\theta;X_i)\).
Hence, on \(K\), \(\frac{1}{n}\sum_{i=1}^n \clipR{\nabla_\theta \ell(\theta;X_i)} = \nabla_{\theta}\widehat{\loss}_D(\theta)\).
Moreover, for all \(\theta,\vartheta\in K\), \(\|\nabla^2 \widehat{\loss}_D(\theta)\|_{\mathrm{op}}\le h_+, \quad \|\nabla^2 \widehat{\loss}_D(\theta)-\nabla^2 \widehat{\loss}_D(\vartheta)\|_{\mathrm{op}} \le L_3\|\theta-\vartheta\|_2\).
\end{lemma}

\begin{lemma}[Contraction of the linearized recursion]
\label{lem:psi_contraction}
Under Condition~\ref{cond:train_gaussian}, for either test dataset \(D\), \(h_-I_p\preceq H_{D,k}\preceq h_+I_p, \quad \|\Psi_{D,\Tsgd,k+1}\|_{\mathrm{op}} \le \rhoref^{\Tsgd-k-1}, \quad k=0,\ldots,\Tsgd-1\).
\end{lemma}

\begin{lemma}[Reference-path and Hessian stability across the test pair]
\label{lem:pair_path_hessian}

Under Condition~\ref{cond:train_gaussian},
\[
  \max_{0\le k\le \Tsgd}\|\mu_{k,D_n^{(1)}}-\mu_{k,D_n^{(0)}}\|_2
  =
  O_{\mathbb P_{D_n}}(n^{-1}),
\]
and
\[
  \max_{0\le k\le \Tsgd-1}\|H_{D_n^{(1)},k}-H_{D_n^{(0)},k}\|_{\mathrm{op}}
  =
  O_{\mathbb P_{D_n}}(n^{-1}).
\]
\end{lemma}

\begin{proposition}[Covariance comparison across the membership test pair]
\label{prop:pairwise_covariance}
Work in the analysis basis of Appendix~\ref{sec:power_bound} and write \(\Sigma_i:=V^\top\Sigma_{n,D_n^{(i)}}V\) for \(i=0,1\), assumed positive definite.
Let
\[
  E:=\Sigma_0^{-1/2}\Sigma_1\Sigma_0^{-1/2}-I_r,
  \qquad \|E\|_{\mathrm{op}}\le\rhocov<1 .
\]
Then, for every \(\mu\in\mathbb R^r\),
\begin{equation}\label{eq:cov_tv}
\begin{aligned}
  d_{\mathrm{TV}}\bigl(\mathcal N_r(\mu,\Sigma_1),\mathcal N_r(\mu,\Sigma_0)\bigr)
  &\le\min\Bigl\{1,\ \tfrac12\sqrt{\operatorname{tr}(E)-\log\det(I_r+E)}\Bigr\}\\
  &\le\min\Bigl\{1,\ \frac{\|E\|_{\mathrm F}}{\sqrt{8(1-\rhocov)}}\Bigr\}
  \le\min\Bigl\{1,\ \frac{\sqrt r\,\|E\|_{\mathrm{op}}}{\sqrt{8(1-\rhocov)}}\Bigr\}.
\end{aligned}
\end{equation}
Under Condition~\ref{cond:train_gaussian}, Lemma~\ref{lem:pair_path_hessian} gives \(\|E\|_{\mathrm{op}}=O_{\mathbb P_{D_n}}(n^{-1})\), so the right-hand side is \(O_{\mathbb P_{D_n}}(\sqrt r/n)\).
\end{proposition}

\begin{remark}[Dimension is not optional here]\label{rem:cov_dimension}
The displayed bound is stated with the dimension visible because closeness in operator norm does not imply closeness in total variation uniformly in the dimension.
For \(C_0=I_p\) and \(C_1=(1+e)I_p\) with \(e=p^{-1/4}\), the relative operator error tends to zero while the Hellinger affinity is \(\{2\sqrt{1+e}/(2+e)\}^{p/2}=\exp\{-pe^2/16+O(pe^3)\}\to0\), so the total variation distance tends to one.
\end{remark}

\begin{remark}[One covariance for the pair]\label{rem:common_cov}
The training comparison \eqref{eq:exp_train} uses a single \(\Sigma\) for both hypotheses, whereas Condition~\ref{cond:train_gaussian} gives a separate \(\Sigma_{n,D}\) for each dataset.
Corollary~\ref{cor:train_cmp_route} takes \(\Sigma:=\Sigma_0\) and, by the triangle inequality for total variation, adds a right-hand side of \eqref{eq:cov_tv} to \(e_{\mathrm{tr},1}\).
\end{remark}

\subsubsection{Radius calibration}

\begin{lemma}[Accounting bounds survive the projection]\label{lem:rdp_projection}
For measurable \(f\) and \(\lambda>1\), \(D_\lambda(Q\circ f^{-1}\|P\circ f^{-1})\le D_\lambda(Q\|P)\).
In particular, under Proposition~\ref{prop:rdp_fswor},
\[
  D_\lambda\bigl(\Pi^V_{D_n^{(1)}}\,\big\|\,\Pi^V_{D_n^{(0)}}\bigr)\le\mathcal R^{(\Tsgd)}_\lambda,
  \qquad\lambda\in\Lambda_{\mathrm{acc}} .
\]
\end{lemma}

\begin{lemma}[An accounting bound is an all-level testing envelope]\label{lem:rdp_envelope}
Let \(Q_0,Q_1\) be any probability measures with \(D_\lambda(Q_1\|Q_0)\le\mathcal R_\lambda\), and let \(\phi\) be any test, possibly randomized, with \(0\le\phi\le1\).
Then
\begin{equation}\label{eq:rdp_holder}
  \mathbb E_{Q_1}[\phi]
  \le\exp\Bigl\{\tfrac{\lambda-1}{\lambda}\mathcal R_\lambda\Bigr\}\,
      \bigl(\mathbb E_{Q_0}[\phi]\bigr)^{1-1/\lambda} .
\end{equation}
Consequently, under Proposition~\ref{prop:rdp_fswor} and Lemma~\ref{lem:rdp_projection}, the function
\begin{equation}\label{eq:rdp_envelope}
  U_{\mathrm{RDP}}(a):=\min\Bigl\{1,\ \inf_{\lambda\in\Lambda_{\mathrm{acc}}}
  \exp\Bigl\{\tfrac{\lambda-1}{\lambda}\mathcal R^{(\Tsgd)}_\lambda\Bigr\}a^{1-1/\lambda}\Bigr\}
\end{equation}
is a nondecreasing all-level power envelope for the actual projected training pair, valid for randomized tests, and satisfies \(U_{\mathrm{RDP}}(a)\ge a\) for \(a\in[0,1]\).
\end{lemma}

\begin{proposition}[Error-aware inversion]\label{prop:radius_envelope}
Suppose the projected actual training pair has a nondecreasing power envelope \(U(\cdot)\) valid for all randomized tests, so that any test of actual null size at most \(a'\) has actual power at most \(U(a')\), and assume \eqref{eq:exp_train}.
Let \(a\in(0,1)\) satisfy \(a+e_{\mathrm{tr},0}\le1\) and \(u_a:=U(a+e_{\mathrm{tr},0})+e_{\mathrm{tr},1}<1\).
Then
\begin{equation}\label{eq:radius_inversion}
  \|\Sigma^{-1/2}\Delta\|_2\le\Phi^{-1}(u_a)-\Phi^{-1}(a).
\end{equation}
The minimum of the right-hand side over any finite collection of admissible \(a\) is again valid.
\end{proposition}

\subsubsection{Normalization of the FSwoR accountant}\label{app:fswor_map}

Proposition~\ref{prop:rdp_fswor} imports \citet[Theorem 3.5]{birrell2024fixedsize}.
Its conventions map to ours as follows.
Dataset size \(|D|=n\).
Minibatch size \(|B|=b\) with the same fixed-size sampling without replacement at every step.
Sampling ratio \(q=|B|/|D|=b/n\), required to satisfy \(q<1\).
Clipping in the \(\ell_2\) norm at radius \(C=R\).
Horizon \(T=\Tsgd\).
R\'enyi order \(\alpha=\lambda>1\).
Replace-one adjacency on datasets of equal size, which is this paper's membership pair.

With \(C=R\) and \(\sigma_k\equiv\sigma\) the two updates are the same random map (proof of Proposition~\ref{prop:rdp_fswor}).
The replace-one sensitivity is \(2R\) at the sum scale in both, which produces the \(e^{2/\sigma^2}\) and \(e^{4/\sigma^2}\) factors in the cited bound.

The cited theorem carries an integer truncation order, written \(m\) there, which sets the order of a Taylor expansion and a remainder term.
Because \(m\) denotes the synthetic release size throughout this paper, that integer is written \(J_{\mathrm{acc}}\ge3\) here.
It is a tuning parameter of the accountant, not of the mechanism: every admissible \(J_{\mathrm{acc}}\) gives a valid bound.
The smallest value over several orders may therefore be taken.

\subsubsection{Asymptotic validity of the estimate}\label{app:asymptotic}

These lemmas, outlined in Appendix~\ref{app:asy_contraction}, prove Theorem~\ref{thm:asy_index} through Proposition~\ref{prop:asy_reduction}.

\paragraph{Training side.}

\begin{lemma}[Long-horizon localization]\label{lem:asy_exit}
Assume Assumption~\ref{ass:asy_loss}(i)--(ii).
Put \(u_0:=\min\{\kappa_K,(1-\rho)/(4sL_3)\}\) (with \(1/0=\infty\)) and \(v_M^2:=s^2\{\tilde\sigma_n^2+4(R-\dclip)^2/b_n\}/(1-\rho^2)\).
For every \(u\in(0,u_0]\) and every \(D\in\mathfrak D_n\),
\[
  \mathbb P\Bigl(\max_{k\le T_n}\|\widetilde\theta_{D,k}-\mu_{k,D}\|_2\ge u\ \Bigm|\ D\Bigr)
  \le 5^p(T_n+1)\Bigl[\exp\Bigl\{-\frac{u^2}{32v_M^2}\Bigr\}
     +\exp\Bigl\{-\frac{(1-\rho^2)\,b_n}{512\,s^2L_2^2}\Bigr\}\Bigr].
\]
The same bound with \(u=u_0\) bounds the exit probability \(\pex(D)\) of Condition~\ref{cond:loc}.
Under Assumption~\ref{ass:asy_tuning}(i), (ii), (iii) and~(v) the right-hand side tends to zero for every fixed \(u\).
\end{lemma}

\begin{lemma}[Training comparison]\label{lem:asy_training}
Under Assumptions~\ref{ass:asy_tuning}--\ref{ass:asy_loss}, the constants \(e_{\mathrm{tr},0},e_{\mathrm{tr},1}\) of Corollary~\ref{cor:train_cmp_route} satisfy \(\sup e_{\mathrm{tr},i}\to0\), the supremum over declared pairs.
Moreover \(\sup_{D\in\mathfrak D_n}\mathbb P(\|\widehat\theta_{\sigma,D}-\mu_{T_n,D}\|_2\ge\epsilon\mid D)\to0\) for every \(\epsilon>0\), and Condition~\ref{cond:asy_inputs}(a)--(d) holds, with (e) under Assumption~\ref{ass:asy_plugin}(i).
\end{lemma}

\paragraph{Release side.}

For \(\psi_*\in\Theta^V_c\), \(C>0\) and \(m\ge1\), consider the local release experiment \(\mathcal E_{m,\psi_*}:=\{Q^{\otimes m}_{\psi_*+h/\sqrt m}:\|h\|\le C\}\) and the Gaussian shift \(\mathcal G_{\psi_*}:=\{\mathcal N_r(h,J(\psi_*)^{-1}):\|h\|\le C\}\), and the deficiency
\[
  \delta_m(\psi_*):=\inf_{\mathcal K}\ \sup_{\|h\|\le C}
  d_{\mathrm{TV}}\bigl(\mathcal N_r(h,J(\psi_*)^{-1})\mathcal K,\ Q^{\otimes m}_{\psi_*+h/\sqrt m}\bigr),
\]
the infimum over Markov kernels \(\mathcal K\) from \(\mathbb R^r\) to \(\mathcal X^m\).
Both experiments are dominated and have Polish sample spaces, so \(\delta_m(\psi_*)\) is Le Cam's deficiency of \(\mathcal G_{\psi_*}\) with respect to \(\mathcal E_{m,\psi_*}\) \citep[Section~2]{mariucci2016lecam}.
Write \(H^2(P,Q):=\int(\sqrt{\mathrm dP}-\sqrt{\mathrm dQ})^2\), so that \(d_{\mathrm{TV}}(P,Q)\le H(P,Q)\) by the Cauchy--Schwarz inequality, and \(\dot\ell_\psi:=2\dot\xi_\psi/\xi_\psi\) for the score of the release family.

\begin{lemma}[Local asymptotic equivalence on bounded sets, uniformly in the centre]\label{lem:asy_lae}
Under Assumption~\ref{ass:asy_release}, for every \(C>0\), \(\omega_{\mathrm{rel}}(m):=\sup_{\psi_*\in\Theta^V_c}\delta_m(\psi_*)\ \to\ 0\quad(m\to\infty)\).
The same holds in the other direction: with
\[
  \delta'_m(\psi_*):=\inf_{\mathcal L}\ \sup_{\|h\|\le C}
  d_{\mathrm{TV}}\bigl(Q^{\otimes m}_{\psi_*+h/\sqrt m}\mathcal L,\ \mathcal N_r(h,J(\psi_*)^{-1})\bigr),
\]
the infimum over Markov kernels \(\mathcal L\) from \(\mathcal X^m\) to \(\mathbb R^r\), also \(\omega'_{\mathrm{rel}}(m):=\sup_{\psi_*\in\Theta^V_c}\delta'_m(\psi_*)\to0\).
\end{lemma}

\begin{lemma}[Release reconstruction from local asymptotic normality]\label{lem:asy_release}
Assume Assumption~\ref{ass:asy_release} and parts (a)--(d) of Condition~\ref{cond:asy_inputs}, and fix \(C>0\) and \(0<\kappa_{\mathrm{lo}}\le\kappa_{\mathrm{hi}}<\infty\).
For a declared pair put \(\psi_*:=V^\top\mu_{T_n,D^{(0)}}\), \(\Gamma:=J(\psi_*)^{-1}\), \(\Sigma:=V^\top\Sigma_{n,D^{(0)}}V\), let \(\tau_1\) be the top generalized eigenvalue \eqref{eq:spectrum_hat_main} of \((\Sigma,\Gamma)\), and put \(\mathcal I_n:=\{m\in\mathbb Z_{>0}:\kappa_{\mathrm{lo}}\le m\tau_1\le\kappa_{\mathrm{hi}}\}\) and \(\Theta_*(m):=\bigl\{\theta:\ \|\theta-\mu_{T_n,D^{(0)}}\|_2\le r_0/2,\ \sqrt m\,\|V^\top\theta-\psi_*\|_2\le C\bigr\}\).
Then there are Markov kernels \(\mathcal K_m\) from \(\mathbb R^r\) to \(\mathcal X^m\), depending only on \((\psi_*,m,C)\), such that
\[
  \sup_{\text{pairs}}\ \sup_{m\in \mathcal I_n}\ \sup_{\theta\in\Theta_*(m)}
  d_{\mathrm{TV}}\bigl(P_\theta^{(m)},\ \mathcal N_r(V^\top\theta,\Gamma/m)\,\mathcal K_m\bigr)\ \to\ 0,
\]
and, for \(i\in\{0,1\}\),
\[
  \limsup_{n\to\infty}\ \sup_{\text{pairs}}\ \sup_{m\in \mathcal I_n}\ \Pi_{D^{(i)}}\bigl(\Theta\setminus\Theta_*(m)\bigr)
  \ \le\ \omega(C):=\mathbb P\Bigl\{\|Z_r\|_2\ge C\sqrt{j_-/\kappa_{\mathrm{hi}}}-\nu_\infty\Bigr\},
\]
with \(Z_r\sim\mathcal N_r(0,I_r)\).
In particular, for every \(m\in \mathcal I_n\), Condition~\ref{cond:exp} holds with \(\Theta_*=\Theta_*(m)\), with an \(e_{\mathrm{rel}}(m)\) bounded by the first display, and with \(\pi_i^{\mathrm{out}}\le\omega(C)+o(1)\), and \(\omega(C)\to0\) as \(C\to\infty\).
Condition~\ref{cond:exp} is applied at each \(m\) separately, so \(\Theta_*\) and \(\pi_i^{\mathrm{out}}\) are allowed to depend on \(m\).
Moreover \(\nu\to\nu_\infty\) for the radius \(\nu\) of Corollary~\ref{cor:radius_rdp_finite}.
\end{lemma}

\begin{lemma}[Post-processing bound without release reconstruction]\label{lem:asy_post}
Assume \eqref{eq:exp_train}, Condition~\ref{cond:rad} and Assumption~\ref{ass:asy_release}(i), and put \(\pi_i^{\mathcal U}:=\Pi_{D^{(i)}}(\Theta\setminus\mathcal U)\).
Then for every \(m\ge1\) and every declared pair,
\[
  \mathrm{ODP}_\alpha(m,\mathcal M_\sigma)\le
  \min\Bigl\{1,\ B_{\min\{1,\alpha+e_{\mathrm{tr},0}+\pi_0^{\mathcal U}\}}(\nu)+e_{\mathrm{tr},1}+\pi_1^{\mathcal U}\Bigr\}.
\]
\end{lemma}

\paragraph{Plug-in spectrum.}

\begin{lemma}[Consistency of the plug-in generalized eigenvalue]\label{lem:asy_plugin}
Under Assumptions~\ref{ass:asy_release} and~\ref{ass:asy_plugin} and Condition~\ref{cond:asy_inputs}, \(\sup|\log(\tauhat_1/\tau_1)|\to0\) in probability, the supremum over declared pairs, with \(\tau_1\) as in Lemma~\ref{lem:asy_release}.
\end{lemma}

\subsection{Fidelity}\label{app:aux_fid}

\subsubsection{Release and downstream auxiliaries}

\begin{proposition}[Empirical Wasserstein error for finite synthetic release]\label{prop:w1_mc}
Assume $d_x\ge 3$ and that $P_{\widehat\theta_{\sigma}}$ is supported on a fixed compact subset of $\mathbb{R}^{d_x}$.
Then
\[
W_1\!\big(P_{\widehat\theta_{\sigma}},\widehat P_m\big)=\mathcal{O}_{\mathbb P_{D,\Omtr,\mathrm{syn}}}\!\left(m^{-1/d_x}\right).
\]
\end{proposition}

\begin{proposition}[Risk transfer under Wasserstein proximity]\label{prop:risk_transfer}
Assume Assumption~\ref{ass:lip} and define $C:=\sup_{\varphi\in\taskclass} C_\varphi < \infty$.
Let \(P,Q\) have finite first moments.
When either optimal risk is finite, the per-rule inequality below implies
\begin{equation}\label{eq:risk_transfer}
\left|
\inf_{\varphi\in\taskclass} \mathbb{E}_{Z \sim P}\big[\ell(\varphi;Z)\big]
-
\inf_{\varphi\in\taskclass} \mathbb{E}_{Z \sim Q}\big[\ell(\varphi;Z)\big]
\right|
\leq
C \, W_1(P, Q).
\end{equation}
More precisely, $|\mathbb E_{Z\sim P}[\ell(\varphi;Z)]-\mathbb E_{Z\sim Q}[\ell(\varphi;Z)]|\le C\,W_1(P,Q)$ for every $\varphi\in\taskclass$, and the same inequality in both directions shows that the two optimal risks are finite simultaneously.
\end{proposition}

\section{Proofs}\label{app:proofs}\label{app:main_proofs}

The proofs follow the order of the main text.
Appendix~\ref{app:proofs_leak} proves the leakage results of Section~\ref{sec:privacy_theory}, in the order of Appendix~\ref{app:construction}, with the auxiliary results of Appendix~\ref{app:aux} before the results that use them.
Theorem~\ref{thm:asy_nd}, Corollary~\ref{cor:public_capacity} and Remark~\ref{rem:nd_necessary} are proved in Appendix~\ref{app:proof_thm_nd} and Theorem~\ref{thm:asy_index} in Appendix~\ref{app:proof_thm1}.
The proof of Theorem~\ref{thm:asy_nd} borrows steps from the proof of Theorem~\ref{thm:asy_index}, which follows it.
Appendix~\ref{app:proofs_fid} proves the fidelity results of Section~\ref{sec:fidelity_main}, Appendix~\ref{app:proofs_dp} the testing bounds of Section~\ref{sec:dp_compare}, Appendix~\ref{app:stationary_v3} the Bernoulli results of Section~\ref{sec:stationary_v3}, and Appendix~\ref{app:proofs_exp} the results of Appendix~\ref{app:additional_results}.

\subsection{Leakage}\label{app:proofs_leak}

\subsubsection{The training comparison}

\begin{proof}[Proof of Lemma~\ref{lem:stopped}]
On \(\{k<\tex\}\), \(\widetilde\theta_{D,k},\mu_{k,D}\in K\), so clipping is inactive by Condition~\ref{cond:loc}, and Taylor's theorem with integral remainder on the segment between them gives, for \(i\in\mathcal B_k\),
\[
  g(\widetilde\theta_{D,k};X_i)=g(\mu_{k,D};X_i)+\nabla^2\ell(\mu_{k,D};X_i)\Delta_{D,k}+\mathfrak r_{k,i},
  \qquad\|\mathfrak r_{k,i}\|\le\tfrac{L_3}{2}\|\Delta_{D,k}\|^2 .
\]
Averaging over \(\mathcal B_k\), with \(\mathfrak r_k:=b^{-1}\sum_{i\in\mathcal B_k}\mathfrak r_{k,i}\), \(b^{-1}\sum_{i\in\mathcal B_k}g(\widetilde\theta_{D,k};X_i) =\nabla\widehat{\loss}_D(\mu_{k,D})+\xi_{D,k}+H_{\mathcal B_k,k}\Delta_{D,k}+\mathfrak r_k\).
Subtracting \(\mu_{k+1,D}=\mu_{k,D}-s\nabla\widehat{\loss}_D(\mu_{k,D})\) from the update gives \(\Delta_{D,k+1}=\Delta_{D,k}-sH_{\mathcal B_k,k}\Delta_{D,k}-s\xi_{D,k}-s\mathfrak r_k-s\zeta_k\), which is \eqref{eq:stopped} after writing \(H_{\mathcal B_k,k}=H_{D,k}+(H_{\mathcal B_k,k}-H_{D,k})\).
Finally \(\|\mathfrak r_k\|\le L_3\|\Delta_{D,k}\|^2/2\le L_3r_K\|\Delta_{D,k}\|\), since \(\|\Delta_{D,k}\|\le2r_K\).
\end{proof}

\begin{proof}[Proof of Lemma~\ref{lem:action}]
Conditionally on \(\mathcal H_k\), \(\mathcal B_k\) is a uniformly random subset of size \(b\) of \(\{1,\ldots,n\}\), so \(\PP(i\in\mathcal B_k\mid\mathcal H_k)=b/n\) and \(\PP(i,j\in\mathcal B_k\mid\mathcal H_k)=b(b-1)/\{n(n-1)\}\) for \(i\ne j\).
The two conditional means follow from the first.
Let \(u_1,\ldots,u_n\in\mathbb R^p\) be \(\mathcal H_k\)-measurable with \(\sum_iu_i=0\) and \(S=n^{-1}\sum_i\|u_i\|^2\).
Then \(\sum_{i\ne j}u_i^\top u_j=-nS\) and
\[
  \mathbb E\Bigl[\Bigl\|\frac{1}{b}\sum_{i\in\mathcal B_k}u_i\Bigr\|^2\Bigm|\mathcal H_k\Bigr]
  =\frac{1}{b^2}\Bigl\{\frac{b}{n}\,nS-\frac{b(b-1)}{n(n-1)}\,nS\Bigr\}
  =\frac{n-b}{b(n-1)}\,S=\chi_{n,b}S .
\]
Taking \(u_i=g(\mu_{k,D};X_i)-\nabla\widehat\loss_D(\mu_{k,D})\), whose mean square is \(S_{g,k}\), gives the second claim, and taking \(u_i=(\nabla^2\ell(\mu_{k,D};X_i)-H_{D,k})v\), for which \(n^{-1}\sum_i\|u_i\|^2=v^\top\mathsf S_{H,k}v\), gives \eqref{eq:action}.
Finally \(\mathsf S_{H,k}=n^{-1}\sum_i\nabla^2\ell(\mu_{k,D};X_i)^2-H_{D,k}^2\preceq L_2^2I_p\).
\end{proof}

\begin{proof}[Proof of Lemma~\ref{lem:states}]
Fix \(k\) and work on \(\{k<\tex\}\), where \eqref{eq:stopped} is available.
Applying Minkowski's inequality in \(L^2\) to the five terms of \eqref{eq:stopped} multiplied by \(\mathbf 1\{k<\tex\}\) gives \(\bigl\|\mathbf 1\{k<\tex\}\Delta_{D,k+1}\bigr\|_{L^2}\le\gammaloc\sqrt{v_k}+\bloc\).
The first term contributes at most \(\kappa\sqrt{v_k}\) by the curvature bound \(\sup_{\theta\in K}\|I_p-s\nabla^2\widehat{\loss}_D(\theta)\|_{\mathrm{op}}\le\kappa\) of Condition~\ref{cond:loc} at \(\mu_{k,D}\).
The second and third are handled by Lemma~\ref{lem:action} with the \(\mathcal H_k\)-measurable multipliers \(\mathbf 1\{k<\tex\}\) and \(\mathbf 1\{k<\tex\}\Delta_{D,k}\).
The fourth is at most \(sL_3r_K\sqrt{v_k}\) by Lemma~\ref{lem:stopped}, and the fifth has \(L^2\) norm \emph{at most} \(s\tilde\sigma\sqrt p\), since \(\zeta_k\) is independent of \(\mathcal H_k\) and \(\mathbb E\|\zeta_k\|^2=p\tilde\sigma^2\).
The left-hand side is exactly \(\sqrt{w_{k+1}}\) by definition, which is the first display.
Since \(\{k+1<\tex\}\subseteq\{k<\tex\}\) we also get \(v_{k+1}\le w_{k+1}\).
Starting from \(w_1\le \bloc^2=\Mloc{1}^2\) and \(v_0=0\), induction gives \(\sqrt{v_k}\le\sqrt{w_k}\le\Mloc{k}\), and \(\Mloc{k}\le\Cloc\) when \(\gammaloc<1\).

For the exit bound, \(\widetilde\theta_{D,0}=\theta_0\in K\) gives \(\tex\ge1\), and \(\{\tex=k\}\subseteq\{k-1<\tex\}\cap\{\|\Delta_{D,k}\|\ge\kappa_K\}\), because \(\widetilde\theta_{D,k}\notin K\) while \(\|\mu_{k,D}-\theta_0\|\le r_K-\kappa_K\).
Markov's inequality applied to \(\mathbf 1\{k-1<\tex\}\|\Delta_{D,k}\|^2\), whose conditional mean is \(w_k\), gives \(\mathbb P(\tex=k\mid D)\le w_k/\kappa_K^2\le\Mloc{k}^2/\kappa_K^2\).
Summing over \(k=1,\ldots,\Tsgd-1\) completes the proof.
\end{proof}

\begin{proof}[Proof of Theorem~\ref{thm:train_tv}]
Write \(Y=\widetilde\theta_{D,\Tsgd-1}-sb^{-1}\sum_{i\in \mathcal B_{\Tsgd-1}}\clipR{g(\widetilde\theta_{D,\Tsgd-1};X_i)}\), \(Z=-s\zeta_{\Tsgd-1}\), and \(\widetilde Y=\mu_D-s\sum_{k=0}^{\Tsgd-2}\Psi_{D,\Tsgd,k+1}\zeta_k\).
Then \(\widetilde\theta_{\sigma,D}=Y+Z\) by construction, and \(\widetilde Y+Z\) has law \(\mathcal N(\mu_D,\Sigma_{n,D})\) exactly, because the \(\Psi\) are deterministic given \(D\) and \(\Psi_{D,\Tsgd,\Tsgd}=I_p\).
Both \(Y\) and \(\widetilde Y\) are functions of \((\mathcal B_0,\ldots,\mathcal B_{\Tsgd-1},\zeta_0,\ldots,\zeta_{\Tsgd-2})\), hence each is independent of the fresh \(\zeta_{\Tsgd-1}\).
Representing the two laws as mixtures of \(\mathcal N(y,Q)\) and \(\mathcal N(\widetilde y,Q)\) with \(Q=s^2\tilde\sigma^2I_p\) under this coupling, convexity of total variation and the equal-covariance Gaussian formula give
\[
  d_{\mathrm{TV}}\le\mathbb E\Bigl[2\Phi\Bigl(\frac{\|E\|}{2s\tilde\sigma}\Bigr)-1\Bigr],
  \qquad E=Y-\widetilde Y,
\]
and \(2\Phi(x/2)-1=\int_{-x/2}^{x/2}\phi\le x/\sqrt{2\pi}\).

Let \(S=-s\sum_{k=0}^{\Tsgd-1}\Psi_{D,\Tsgd,k+1}\mathbf 1\{k<\tex\}\{\xi_{D,k}+(H_{\mathcal B_k,k}-H_{D,k})\Delta_{D,k}+\mathfrak r_k\}\).
On \(\{\tex>\Tsgd-1\}\), Lemma~\ref{lem:stopped} holds at every step, and unrolling it shows \(E=S\) there.
Splitting the expectation, and using that the integrand is at most one,
\[
  d_{\mathrm{TV}}\le\pex(D)+\frac{\mathbb E[\mathbf 1\{\tex>\Tsgd-1\}\|E\|]}{s\tilde\sigma\sqrt{2\pi}}
  \le\pex(D)+\frac{\mathbb E\|S\|}{s\tilde\sigma\sqrt{2\pi}} .
\]
In \(S\), the first two summands are martingale-difference sums, since \(\mathbf 1\{k<\tex\}\) and \(\mathbf 1\{k<\tex\}\Delta_{D,k}\) are \(\mathcal H_k\)-measurable and both fluctuations are conditionally centred.
Cross terms across \(k\) vanish, so by Lemma~\ref{lem:action} their \(L^2\) norms are at most \(s\{\sum_k\aPsi{k}^2S_{g,k}/b\}^{1/2}\) and \(s\{\sum_k\aPsi{k}^2S_{H,k}v_k/b\}^{1/2}\).
The third summand is bounded pathwise by Lemma~\ref{lem:stopped}.
By the triangle inequality, \(\mathbb E\|S\|\le s\,\mathrm{Rem}_D\) and the factor \(s\) cancels.
\end{proof}

\begin{proof}[Proof of Proposition~\ref{prop:sample_gaussian_reduction}]
For \eqref{eq:suff_kernel}, apply the common Markov kernel \(\mathcal K^S_m\) to both arguments of hypothesis (ii): total variation does not increase under a Markov kernel, and \(P_{\theta,S_m}\mathcal K^S_m=P_\theta^{(m)}\) by hypothesis (i), so \(d_{\mathrm{TV}}(P_\theta^{(m)},G_\theta^{(m)}\mathcal K^S_m) \le d_{\mathrm{TV}}(P_{\theta,S_m},G_\theta^{(m)})\le\Delta_m\), uniformly in \(\theta\).

For the test reduction, \(\psi_m(s)=\int\phi_m\,d\mathcal K^S_m(s,\cdot)\) is measurable, takes values in \([0,1]\) and does not depend on \(\theta\).
By hypothesis (i) and Fubini, \(\E_{P_\theta^{(m)}}[\phi_m]=\E_{P_{\theta,S_m}}[\psi_m]\), so \(0\le\psi_m\le1\) and hypothesis (ii) give \(|\E_{P_\theta^{(m)}}[\phi_m]-\E_{G_\theta^{(m)}}[\psi_m]|\le d_{\mathrm{TV}}(P_{\theta,S_m},G_\theta^{(m)})\le\Delta_m\) for every \(\theta\in\Theta\).
\end{proof}

\begin{proof}[Proof of Proposition~\ref{prop:verifiable_train_gaussian}]
This is Theorem~\ref{thm:train_tv} together with the data-processing inequality for total variation under \(\theta\mapsto V^\top\theta\).
\end{proof}

\begin{proof}[Proof of Corollary~\ref{cor:train_cmp_route}]
Fix \(i\in\{0,1\}\) and write \(D=D_n^{(i)}\).
By Proposition~\ref{prop:verifiable_train_gaussian}, \(d_{\mathrm{TV}}(\Pi^V_{D},\mathcal N_r(\muDV_{D},\Sigma_i))\le\allowbreak\min\{1,\allowbreak\pex(D)+\allowbreak\mathrm{Rem}_{D}/(\tilde\sigma\sqrt{2\pi})\}\).
For \(i=0\) this is the assertion, since \(\Sigma=\Sigma_0\).
For \(i=1\), add and subtract \(\mathcal N_r(\muDV_{D_n^{(1)}},\Sigma_0)\), use the triangle inequality for total variation and \eqref{eq:cov_tv} of Proposition~\ref{prop:pairwise_covariance} at \(\mu=\muDV_{D_n^{(1)}}\), and cap at one.
\end{proof}

\begin{proof}[Proof of Lemma~\ref{lem:inactive_clip_local}]
Condition~\ref{cond:train_gaussian}(i) gives \(\|\nabla_\theta\ell(\theta;x)\|_2\le R-\dclip<R\) on \(K\), so clipping is inactive, and averaging over \(D\) gives the second display.
The operator-norm bound is Condition~\ref{cond:train_gaussian}(ii), and the Lipschitz bound follows from the third-derivative bound in Condition~\ref{cond:train_gaussian}(i) by the mean value theorem on the convex set \(K\).
\end{proof}

\begin{proof}[Proof of Lemma~\ref{lem:psi_contraction}]
By the margin of Condition~\ref{cond:train_gaussian}, \(\mu_{k,D}\in K\) for every \(k\le\Tsgd\), and Condition~\ref{cond:train_gaussian}(ii) at \(\mu_{k,D}\) gives \(h_-I_p\preceq H_{D,k}\preceq h_+I_p\), since \(H_{D,k}=\nabla^2 \widehat{\loss}_D(\mu_{k,D})\).
Hence every eigenvalue of \(I_p-sH_{D,k}\) lies in \([1-sh_+,\,1-sh_-]\), so \(\|I_p-sH_{D,k}\|_{\mathrm{op}}\le\max\{|1-sh_-|,\,|1-sh_+|\}=\rhoref\), and submultiplicativity of the operator norm over the \(\Tsgd-k-1\) factors of \(\Psi_{D,\Tsgd,k+1}\) gives \(\|\Psi_{D,\Tsgd,k+1}\|_{\mathrm{op}}\le\rhoref^{\Tsgd-k-1}\).
\end{proof}

\begin{proof}[Proof of Lemma~\ref{lem:pair_path_hessian}]
Because \(D_n^{(0)}\) and \(D_n^{(1)}\) share \(n-1\) records and differ in one entry, for every \(\theta\in K\), \(\|\nabla \widehat{\loss}_{D_n^{(1)}}(\theta)-\nabla \widehat{\loss}_{D_n^{(0)}}(\theta)\|_2\le2(R-\dclip)/n\) and \(\|\nabla^2 \widehat{\loss}_{D_n^{(1)}}(\theta)-\nabla^2 \widehat{\loss}_{D_n^{(0)}}(\theta)\|_{\mathrm{op}}\le2L_2/n\).
Now write \(\Delta_k:=\mu_{k,D_n^{(1)}}-\mu_{k,D_n^{(0)}}\), so that \(\Delta_0=0\).
Both reference paths lie in \(K\) (proof of Lemma~\ref{lem:psi_contraction}) and \(K\) is convex, so the integral Hessian \(\bar H_k:=\int_0^1\nabla^2\widehat{\loss}_{D_n^{(1)}}(\mu_{k,D_n^{(0)}}+t\Delta_k)\,dt\) satisfies \(h_-I_p\preceq\bar H_k\preceq h_+I_p\) by Condition~\ref{cond:train_gaussian}(ii), and \(\|I_p-s\bar H_k\|_{\mathrm{op}}\le\rhoref\).
The exact identity
\[
  \Delta_{k+1}
  =
  (I_p-s\bar H_k)\Delta_k
  -
  s\bigl(
    \nabla \widehat{\loss}_{D_n^{(1)}}(\mu_{k,D_n^{(0)}})
    -
    \nabla \widehat{\loss}_{D_n^{(0)}}(\mu_{k,D_n^{(0)}})
  \bigr)
\]
and the one-entry gradient bound give \(\|\Delta_{k+1}\|_2\le\rhoref\|\Delta_k\|_2+2s(R-\dclip)/n\), hence, by induction, \(\max_{0\le k\le \Tsgd}\|\Delta_k\|_2\le2s(R-\dclip)/\{n(1-\rhoref)\}\), a deterministic bound of order \(n^{-1}\) that does not depend on \(\Tsgd\).

For the Hessian difference, add and subtract \(\nabla^2 \widehat{\loss}_{D_n^{(1)}}(\mu_{k,D_n^{(0)}})\) in \(H_{D_n^{(1)},k}-H_{D_n^{(0)},k}\).
The first resulting term has norm at most \(L_3\|\Delta_k\|_2\le2sL_3(R-\dclip)/\{n(1-\rhoref)\}\) by the \(L_3\)-Lipschitz Hessian bound from Lemma~\ref{lem:inactive_clip_local}, and the second at most \(2L_2/n\) by the one-entry difference bound above.
This proves the claim.
\end{proof}

\begin{proof}[Proof of Proposition~\ref{prop:pairwise_covariance}]
Write
\[
  W_D:=\frac{\Sigma_{n,D}}{s^2\tilde\sigma^2}
  =\sum_{k=0}^{\Tsgd-1}\Psi_{D,\Tsgd,k+1}\Psi_{D,\Tsgd,k+1}^\top,
  \qquad
  \delta_H:=\max_{0\le j\le \Tsgd-1}\bigl\|H_{D_n^{(1)},j}-H_{D_n^{(0)},j}\bigr\|_{\mathrm{op}} .
\]
Since \(\Psi_{D,\Tsgd,\Tsgd}=I_p\) we have \(W_D\succeq I_p\), and Lemma~\ref{lem:pair_path_hessian} gives \(\delta_H=O_{\mathbb P_{D_n}}(n^{-1})\).

\emph{Step 1: ordered telescoping.}
Fix \(k\) and let \(\ell=\Tsgd-1-k\) be the number of factors in \(\Psi_{D,\Tsgd,k+1}=\prod_{j=k+1}^{\Tsgd-1}(I_p-sH_{D,j})\), the empty product being \(I_p\).
Writing \(A_j=I_p-sH_{D_n^{(1)},j}\) and \(J_j=I_p-sH_{D_n^{(0)},j}\), and keeping the order of the factors (later factors on the left),
\[
  \prod_{j=k+1}^{\Tsgd-1}A_j-\prod_{j=k+1}^{\Tsgd-1}J_j
  =\sum_{i=k+1}^{\Tsgd-1}
  \Bigl(\prod_{j=i+1}^{\Tsgd-1}A_j\Bigr)(A_i-J_i)\Bigl(\prod_{j=k+1}^{i-1}J_j\Bigr).
\]
By the spectral bounds of Lemma~\ref{lem:psi_contraction}, every eigenvalue of each factor lies in \([1-sh_+,1-sh_-]\), so each factor has operator norm at most \(\rhoref\), and \(A_i-J_i=-s(H_{D_n^{(1)},i}-H_{D_n^{(0)},i})\) has norm at most \(s\delta_H\).
The two flanking products contribute \(\ell-1\) factors in total.
Hence each of the \(\ell\) summands has norm at most \(s\delta_H\rhoref^{\ell-1}\), and
\begin{equation}\label{eq:psi_diff}
  \bigl\|\Psi_{D_n^{(1)},\Tsgd,k+1}-\Psi_{D_n^{(0)},\Tsgd,k+1}\bigr\|_{\mathrm{op}}
  \le s\,\delta_H\,\ell\,\rhoref^{\ell-1},
  \qquad \ell=\Tsgd-1-k .
\end{equation}

\emph{Step 2: summing the covariance products.}
From \(XX^\top-YY^\top=(X-Y)X^\top+Y(X-Y)^\top\) we get \(\|XX^\top-YY^\top\|_{\mathrm{op}}\le\|X-Y\|_{\mathrm{op}}(\|X\|_{\mathrm{op}}+\|Y\|_{\mathrm{op}})\).
Using \(\|\Psi_{D,\Tsgd,k+1}\|_{\mathrm{op}}\le\rhoref^{\ell}\) and \eqref{eq:psi_diff}, and noting that the term with \(\ell=0\) vanishes because both propagators equal \(I_p\),
\begin{equation}\label{eq:W_diff}
  \bigl\|W_{D_n^{(1)}}-W_{D_n^{(0)}}\bigr\|_{\mathrm{op}}
  \le\sum_{\ell=1}^{\Tsgd-1}2\rhoref^{\ell}\cdot s\delta_H\,\ell\,\rhoref^{\ell-1}
  \le 2s\,\delta_H\sum_{\ell\ge1}\ell\,\rhoref^{2\ell-1}
  =\frac{2s\,\delta_H\,\rhoref}{(1-\rhoref^2)^2},
\end{equation}
using \(\sum_{\ell\ge1}\ell x^{\ell-1}=(1-x)^{-2}\) with \(x=\rhoref^2\).
The bound does not involve \(\Tsgd\), so \(\|W_{D_n^{(1)}}-W_{D_n^{(0)}}\|_{\mathrm{op}}=O_{\mathbb P_{D_n}}(n^{-1})\) with a constant depending only on \(s\) and \(\rhoref\).

\emph{Step 3: relative covariance in the analysis basis.}
Let \(\Sigma_i=V^\top\Sigma_{n,D_n^{(i)}}V\) and \(E=\Sigma_0^{-1/2}\Sigma_1\Sigma_0^{-1/2}-I_r=\Sigma_0^{-1/2}(\Sigma_1-\Sigma_0)\Sigma_0^{-1/2}\).
Because \(W_{D}\succeq I_p\) gives \(\Sigma_0\succeq s^2\tilde\sigma^2V^\top V=s^2\tilde\sigma^2I_r\), and because \(\|V^\top MV\|_{\mathrm{op}}\le\|M\|_{\mathrm{op}}\),
\begin{equation}\label{eq:E_rate}
  \|E\|_{\mathrm{op}}
  \le\frac{\|\Sigma_1-\Sigma_0\|_{\mathrm{op}}}{s^2\tilde\sigma^2}
  \le\bigl\|W_{D_n^{(1)}}-W_{D_n^{(0)}}\bigr\|_{\mathrm{op}}
  =O_{\mathbb P_{D_n}}(n^{-1}).
\end{equation}
Assume \(\|E\|_{\mathrm{op}}\le\rhocov<1\).
For two Gaussians with a common mean the Kullback--Leibler divergence is \(2\,\mathrm{KL}=\operatorname{tr}(E)-\log\det(I_r+E)=\sum_i\{e_i-\log(1+e_i)\}\), with \(e_i\) the eigenvalues of \(E\), and Pinsker's inequality gives the first bound in \eqref{eq:cov_tv}.
For \(|e|\le\rhocov\), integrating \(t\mapsto t/(1+t)\) between \(0\) and \(e\) gives \(e-\log(1+e)\le e^2/\{2(1-\rhocov)\}\) for either sign, so \(2\,\mathrm{KL}\le\|E\|_{\mathrm F}^2/\{2(1-\rhocov)\}\), which is the Frobenius bound.
Finally \(\|E\|_{\mathrm F}\le\sqrt r\,\|E\|_{\mathrm{op}}\).
Combining with \eqref{eq:E_rate} gives the stated \(O_{\mathbb P_{D_n}}(\sqrt r/n)\) rate.
\end{proof}

\subsubsection{The radius}

\begin{proof}[Proof of Proposition~\ref{prop:rdp_fswor}]
Let \(\mathcal T_D\) be the law of the trajectory \((\widetilde\theta_{D,0},\ldots,\widetilde\theta_{D,\Tsgd})\).
With the conventions of Appendix~\ref{app:fswor_map}, \citet[Theorem 3.5]{birrell2024fixedsize} gives \(D_\lambda(\mathcal T_{D_n^{(1)}}\|\mathcal T_{D_n^{(0)}})\le\mathcal R^{(\Tsgd)}_\lambda\) for the update
\[
  \theta_{k+1}=\theta_k-s\,b^{-1}\Bigl\{\sum_{i\in\mathcal B_k}\operatorname{clip}_C\bigl(\nabla_\theta\ell(\theta_k;X_i)\bigr)+Z_k\Bigr\},
  \qquad Z_k\sim\mathcal N(0,C^2\sigma_k^2I_p).
\]
With \(C=R\) and \(\sigma_k\equiv\sigma\), \(b^{-1}Z_k\sim\mathcal N(0,R^2\sigma^2b^{-2}I_p)=\mathcal N(0,\tilde\sigma^2I_p)\), the law of \(\zeta_k\), so this update is \eqref{eq:noisysgd_main}.
Since \(\widehat\theta_{\sigma,D}=\widetilde\theta_{D,\Tsgd}\) is a coordinate of the trajectory, Lemma~\ref{lem:rdp_projection} gives \(D_\lambda(\Pi_{D_n^{(1)}}\|\Pi_{D_n^{(0)}})\le D_\lambda(\mathcal T_{D_n^{(1)}}\|\mathcal T_{D_n^{(0)}})\le\mathcal R^{(\Tsgd)}_\lambda\).
\end{proof}

\begin{proof}[Proof of Lemma~\ref{lem:rdp_projection}]
This is the data-processing inequality for R\'enyi divergence.
If \(D_\lambda(Q\|P)<\infty\), then \(Q\ll P\), the pushforwards \(Q_f,P_f\) satisfy \(Q_f\ll P_f\) with \((dQ_f/dP_f)\circ f=\mathbb E_P[dQ/dP\mid f]\), and conditional Jensen for the convex map \(t\mapsto t^\lambda\) gives \(\int(dQ_f/dP_f)^\lambda\,dP_f\le\int(dQ/dP)^\lambda\,dP\).
Apply this to \(f:\theta\mapsto V^\top\theta\).
\end{proof}

\begin{proof}[Proof of Lemma~\ref{lem:rdp_envelope}]
Let \(f_1,f_0\) be densities of \(Q_1,Q_0\) with respect to a common dominating measure.
If \(\mathcal R_\lambda=\infty\) the bound is trivial.
Otherwise \(Q_1\ll Q_0\), so \(f_1=0\) almost everywhere on \(\{f_0=0\}\), and all integrals below are taken over \(\{f_0>0\}\), and H\"older's inequality with exponents \(\lambda\) and \(\lambda/(\lambda-1)\), applied to the factorization \(\phi f_1=(\phi^{1/\lambda}f_1f_0^{-(\lambda-1)/\lambda})(\phi^{(\lambda-1)/\lambda}f_0^{(\lambda-1)/\lambda})\), gives
\[
  \int\phi f_1
  \le\Bigl(\int\phi\,f_1^{\lambda}f_0^{1-\lambda}\Bigr)^{1/\lambda}
     \Bigl(\int\phi\,f_0\Bigr)^{(\lambda-1)/\lambda}
  \le\Bigl(\int f_1^{\lambda}f_0^{1-\lambda}\Bigr)^{1/\lambda}
     \bigl(\mathbb E_{Q_0}\phi\bigr)^{(\lambda-1)/\lambda},
\]
using \(\phi\le1\) in the first factor, and \(\int f_1^\lambda f_0^{1-\lambda}=\exp\{(\lambda-1)D_\lambda(Q_1\|Q_0)\}\) gives \eqref{eq:rdp_holder}.
Applied to the projected training pair, which satisfies the hypothesis with \(\mathcal R_\lambda=\mathcal R^{(\Tsgd)}_\lambda\) by Proposition~\ref{prop:rdp_fswor} and Lemma~\ref{lem:rdp_projection}, \eqref{eq:rdp_holder} bounds the power of every test of null size at most \(a\) by \(U_{\mathrm{RDP}}(a)\), after taking the infimum over \(\lambda\in\Lambda_{\mathrm{acc}}\) and capping at one.
Each map \(a\mapsto a^{1-1/\lambda}\) is nondecreasing, and an infimum of nondecreasing functions is nondecreasing.
Finally \(a^{1-1/\lambda}\ge a\) for \(a\in[0,1]\) and the exponential factor is at least one, so \(U_{\mathrm{RDP}}(a)\ge a\).
\end{proof}

\begin{proof}[Proof of Proposition~\ref{prop:radius_envelope}]
Apply the Gaussian Neyman--Pearson test of size \(a\) for \(\mathcal N_r(\muDV_{D_n^{(0)}},\Sigma)\) against \(\mathcal N_r(\muDV_{D_n^{(1)}},\Sigma)\) to the actual projected output.
By \eqref{eq:exp_train} its actual null size is at most \(a+e_{\mathrm{tr},0}\) and its actual power is at least \(B_a(d)-e_{\mathrm{tr},1}\) with \(d=\|\Sigma^{-1/2}\Delta\|\).
Since \(U\) is a valid envelope and nondecreasing, \(B_a(d)-e_{\mathrm{tr},1}\le U(a+e_{\mathrm{tr},0})\), so \(B_a(d)\le u_a\).
Inverting \(B_a(d)=\Phi(\Phi^{-1}(a)+d)\) gives \eqref{eq:radius_inversion}.
\end{proof}

\begin{proof}[Proof of Corollary~\ref{cor:radius_rdp_finite}]
Combine Lemma~\ref{lem:rdp_envelope}, which makes \(U_{\mathrm{RDP}}\) an admissible envelope, with Proposition~\ref{prop:radius_envelope} at each \(a\in\mathcal A_{\mathrm{rad}}\), and take the minimum.
\end{proof}

\subsubsection{The envelope and the remainder}

\begin{proof}[Proof of Proposition~\ref{prop:baseline}]
Substituting \(x=\Sigma^{-1/2}\Delta\), a bijection of \(\mathbb R^r\), turns the constraint into \(\|x\|_2\le\nu\) and the objective into \(x^\top W_mx\) with
\[
  W_m=\Sigma^{1/2}M_m^{-1}\Sigma^{1/2}
  =\bigl(I_r+\Sigma^{-1/2}\Gamma\Sigma^{-1/2}/m\bigr)^{-1}
  =U\operatorname{diag}\bigl(\eta_1(m),\ldots,\eta_r(m)\bigr)U^\top,
\]
the last step by \eqref{eq:spectrum_hat_main}.
Since \(t\mapsto mt/(1+mt)\) is increasing, \(\lambda_{\max}(W_m)=\eta_1(m)\), and the Rayleigh characterization gives \eqref{eq:d_base} together with attainment.
\end{proof}

\begin{proof}[Proof of Lemma~\ref{lem:exp_composition}]
Write \(\lambda_i:=\muDV_{D_n^{(i)}}\), \(\Pi:=\Pi_{D_n^{(i)}}\) and \(\mathcal G_m(w,\cdot):=\mathcal N_r(w,\Gamma/m)\).
Since \(Q_{D_n^{(i)},m}=\int P^{(m)}_\theta\,\Pi(d\theta)\) and \(\int\mathcal N_r(V^\top\theta,\Gamma/m)\mathcal K_m\,\Pi(d\theta)=\Pi^V\mathcal G_m\mathcal K_m\), convexity of total variation, \eqref{eq:exp_release} and \eqref{eq:exp_support} give
\[
\begin{aligned}
  d_{\mathrm{TV}}\bigl(Q_{D_n^{(i)},m},\ \Pi^V\mathcal G_m\mathcal K_m\bigr)
  &\le\int d_{\mathrm{TV}}\bigl(P^{(m)}_\theta,\ \mathcal N_r(V^\top\theta,\Gamma/m)\mathcal K_m\bigr)\,\Pi(d\theta)\\
  &\le e_{\mathrm{rel}}(m)+\Pi(\Theta\setminus\Theta_*)\le e_{\mathrm{rel}}(m)+\pi_i^{\mathrm{out}},
\end{aligned}
\]
and, by \eqref{eq:exp_train}, since Markov kernels do not increase total variation,
\[
  d_{\mathrm{TV}}\bigl(\Pi^V\mathcal G_m\mathcal K_m,\ \mathcal N_r(\lambda_i,\Sigma)\mathcal G_m\mathcal K_m\bigr)
  \le d_{\mathrm{TV}}\bigl(\Pi^V,\ \mathcal N_r(\lambda_i,\Sigma)\bigr)\le e_{\mathrm{tr},i}.
\]
As \(\mathcal N_r(\lambda_i,\Sigma)\mathcal G_m=\mathcal N_r(\lambda_i,M_m)\), the triangle inequality and \(d_{\mathrm{TV}}\le1\) give the first display.
For the second, \(\mathbb E_{\mathcal N_r(\lambda_i,M_m)\mathcal K_m}[\phi]=\mathbb E_{\mathcal N_r(\lambda_i,M_m)}[\psi_m]\) by Fubini, and \(|\mathbb E_P\phi-\mathbb E_Q\phi|\le d_{\mathrm{TV}}(P,Q)\) for \(0\le\phi\le1\).
\end{proof}

\begin{proof}[Proof of Theorem~\ref{thm:power}]
Fix a declared pair, \(a\in[0,1]\) and a test \(\phi\) with \(\mathbb E_{Q_0}\phi\le a\), where \(Q_i:=Q_{D_n^{(i)},m}\).
Put \(a':=\min\{1,a+\ecmp{0}(m)\}\), \(\lambda_i:=\muDV_{D_n^{(i)}}\) and \(d_m:=\|M_m^{-1/2}(\lambda_1-\lambda_0)\|\).
By Lemma~\ref{lem:exp_composition} and \(0\le\psi_m\le1\), the test \(\psi_m\) has size at most \(a'\) under \(\mathcal N_r(\lambda_0,M_m)\), and \(\mathbb E_{Q_1}\phi\le\mathbb E_{\mathcal N_r(\lambda_1,M_m)}\psi_m+\ecmp{1}(m)\).
The statistic \((\lambda_1-\lambda_0)^\top M_m^{-1}(Y-\lambda_0)/d_m\) is \(\mathcal N(0,1)\) when \(Y\sim\mathcal N_r(\lambda_0,M_m)\) and \(\mathcal N(d_m,1)\) when \(Y\sim\mathcal N_r(\lambda_1,M_m)\), so by the Neyman--Pearson lemma \(\mathbb E_{\mathcal N_r(\lambda_1,M_m)}\psi_m\le B_{a'}(d_m)\).
This also holds for \(d_m=0\), since \(B_{a'}(0)=a'\).
Proposition~\ref{prop:baseline} and Condition~\ref{cond:rad} give \(d_m\le d_{\mathrm{base}}(m)\), and \(B_{a'}\) is nondecreasing, so \(\mathbb E_{Q_1}\phi\le\min\bigl\{1,\ B_{a'}\bigl(d_{\mathrm{base}}(m)\bigr)+\ecmp{1}(m)\bigr\} =\mathcal F_m\bigl(a;d_{\mathrm{base}}(m)\bigr)\), and the supremum over \(\phi\) gives \eqref{eq:power_bound_all_levels}.
For \(m=0\), \(Q_0=Q_1\), so \(\mathbb E_{Q_1}\phi\le a\).
Finally, write \(\alpha'=\min\{1,\alpha+\ecmp{0}(m)\}\ge\alpha\).
The map \((a,d)\mapsto B_a(d)=\Phi(\Phi^{-1}(a)+d)\) is nondecreasing in each argument, and \(d_{\mathrm{base}}(m)\le\dhatg(m)+\Dd(m)\) by \eqref{eq:delta_d}, so \(B_{\alpha'}(d_{\mathrm{base}}(m))+\ecmp{1}(m)\le B_{\alpha'}(\dhatg(m)+\Dd(m))+\ecmp{1}(m)=B_\alpha(\dhatg(m))+\esig(m)\), where the equality is \eqref{eq:e_sigma}, and \(\esig(m)\ge\ecmp{1}(m)\ge0\).
Applying the nondecreasing map \(x\mapsto\min\{1,x\}\), which turns the left-hand side into \(\bar\beta_\sigma(m)\), and using \(B_\alpha(\dhatg(m))=\bhat_\sigma(m)\) by \eqref{eq:beta_hat} gives the first line of \eqref{eq:power_beta_hat}.
The second follows from \eqref{eq:power_bound_all_levels}.
\end{proof}

\begin{proof}[Proof of Proposition~\ref{prop:monotone_closure}]
Let \(k\ge m\) and \(Q_{D,j}:=\int P_\theta^{\otimes j}\,\Pi_D(d\theta)\).
For a test \(\phi\) on \(\mathcal X^m\) put \(\phi'(y_{1:k}):=\phi(y_{1:m})\).
The image of \(Q_{D,k}\) under \(y_{1:k}\mapsto y_{1:m}\) is \(Q_{D,m}\), so \(\mathbb E_{Q_{D,k}}\phi'=\mathbb E_{Q_{D,m}}\phi\) for \(D\in\{D_n^{(0)},D_n^{(1)}\}\), and hence \(\mathrm{ODP}_\alpha(m,\mathcal M_\sigma)\le\mathrm{ODP}_\alpha(k,\mathcal M_\sigma)\le U(k)\).
Taking the minimum over \(k\in\mathcal M_{\mathrm{grid}}\) with \(k\ge m\) gives \(\mathrm{ODP}_\alpha(m,\mathcal M_\sigma)\le U_\uparrow(m)\).
For \(m\le m'\), \(\{k\ge m'\}\subseteq\{k\ge m\}\), so \(U_\uparrow(m)\le U_\uparrow(m')\).
\end{proof}

\begin{proof}[Proof of Corollary~\ref{cor:base_composite}]
Let \(\sup_{P\in\mathcal Q_0}\mathbb E_P\phi\le a\), and let \((P,Q)\) be the null and alternative release laws of a pair in \(\mathcal P\), with its \(d_{\mathrm{base}}(m)\).
Then \(\mathbb E_P\phi\le a\).
The constants \(\ecmp{i}(m)\) are common to the declared pairs and \(d\mapsto\mathcal F_m(a;d)\) is nondecreasing, so \eqref{eq:power_bound_all_levels} gives \(\mathbb E_Q\phi\le\mathcal F_m\bigl(a;d_{\mathrm{base}}(m)\bigr)\le\mathcal F_m\bigl(a;\bar d_{\mathrm{base}}(m)\bigr)\).
Take the supremum over \((P,Q)\) and \(\phi\).
At \(a=\alpha\) this is the ODP statement.
\end{proof}

\begin{proof}[Proof of Corollary~\ref{cor:base_mixture}]
Let \(\phi\) satisfy \(\int a(x')P_0(dx')\le a\), where \(a(x'):=\mathbb E_{Q_{x',m}}\phi\), and put \(b:=\mathbb E_{Q_{z,m}}\phi\).
Then \(P_0\{a(X')\le a\}>0\), since otherwise \(\int a\,dP_0>a\).
As \(P_0(\mathcal X_*)=1\), there is \(x'\in\mathcal X_*\) with \(a(x')\le a\).
If \(x'=z\), then \(b=a(z)\le a\le\mathcal F_m(a;\bar d_{\mathrm{base}}(m))\), because \(B_{a'}(d)\ge a'\ge a\).
Otherwise \((D_{n-1}\cup\{x'\},D_{n-1}\cup\{z\})\) is a declared pair with null law \(Q_{x',m}\) and alternative law \(Q_{z,m}\), so the proof of Corollary~\ref{cor:base_composite} gives \(b\le\mathcal F_m(a;\bar d_{\mathrm{base}}(m))\).
Take the supremum over \(\phi\).
\end{proof}

\begin{proof}[Proof of Proposition~\ref{prop:remainder_decomp}]
(i) The two displayed terms telescope with \(\ecmp{1}(m)\) to \eqref{eq:e_sigma}, and each is nonnegative by the monotonicity of \(B_a(d)\) in \(a\) and in \(d\).
For the Lipschitz bound, \(\partial_dB_a(d)=\varphi(\Phi^{-1}(a)+d)\le1/\sqrt{2\pi}\) uniformly in \(a,d\), with \(\varphi\) the standard normal density, so the mean value theorem gives \(e_{\mathrm{dist}}(m)\le\Dd(m)/\sqrt{2\pi}\).

(ii) By Lemma~\ref{lem:rdp_envelope}, \(U_{\mathrm{RDP}}\) is nondecreasing, so for any level \(a\) admissible in Corollary~\ref{cor:radius_rdp_finite}, \(u_a=U_{\mathrm{RDP}}(a+e_{\mathrm{tr},0})+e_{\mathrm{tr},1}\ge U_{\mathrm{RDP}}(a)\).
In particular \(U_{\mathrm{RDP}}(a)\le u_a<1\), so \(a\) is admissible in \eqref{eq:nu_main} as well, and \(\Phi^{-1}(u_a)-\Phi^{-1}(a)\ge\Phi^{-1}(U_{\mathrm{RDP}}(a))-\Phi^{-1}(a)\).
Taking the minimum of the left side over the grid of Corollary~\ref{cor:radius_rdp_finite}, which is contained in \(\mathcal A\), and of the right side over all of \(\mathcal A\), gives \(\nu\ge\accRadius\).

(iii) Write \(d_{\mathrm{base}}(m)-\dhatg(m)=(\nu-\accRadius)\sqrt{\eta_1(m)}+\accRadius(\sqrt{\eta_1(m)}-\sqrt{\etahat_1(m)})\).
By (ii) the first coefficient is \(\Delta_\nu\ge0\), and \(\sqrt{\eta_1(m)}\le1\) by \eqref{eq:eta_def}, so the first term is at most \(\Delta_\nu\).
The second is at most \(\accRadius[\sqrt{\eta_1(m)}-\sqrt{\etahat_1(m)}]_+\) because \(\accRadius\ge0\).
The right-hand side is nonnegative, so it also dominates the positive part.
\end{proof}

\begin{proof}[Proof of Lemma~\ref{lem:asy_level}]
For \(a\in(0,1)\) put \(z=\Phi^{-1}(a)\).
Since \(\mathrm d\Phi^{-1}(a)/\mathrm da=1/\varphi(z)\),
\[
  \partial_aB_a(d)=\frac{\varphi(z+d)}{\varphi(z)}=\exp\Bigl\{-zd-\frac{d^2}{2}\Bigr\}.
\]
If \(z\ge0\) the exponent is nonpositive for \(d\ge0\), so the derivative is at most \(1\le C_\alpha\).
If \(z<0\), the exponent is maximized over \(d\ge0\) at \(d=-z\), where it equals \(z^2/2\).
For \(a\in[\alpha,1/2)\) we have \(\Phi^{-1}(\alpha)\le z<0\), hence \(z^2\le\Phi^{-1}(\alpha)^2\).
Thus \(0\le\partial_aB_a(d)\le C_\alpha\) on \([\alpha,1)\), and the mean value theorem gives the claim for \(a<1\).
For \(a=1\), \(B_1(d)=1=\lim_{a\uparrow1}B_a(d)\) when \(d\ge0\), and the bound passes to the limit.
\end{proof}

\begin{proof}[Proof of Lemma~\ref{lem:asy_radius_gap}]
Nonnegativity is Proposition~\ref{prop:remainder_decomp}(ii).
For each \(\lambda\) in \eqref{eq:rdp_envelope}, \(\exp\{\tfrac{\lambda-1}{\lambda}\mathcal R_\lambda^{(\Tsgd)}\}(a+e)^{1-1/\lambda} \le(1+e/a)\exp\{\tfrac{\lambda-1}{\lambda}\mathcal R_\lambda^{(\Tsgd)}\}a^{1-1/\lambda}\), because \(0<1-1/\lambda<1\) and \(1+e/a\ge1\).
Taking the infimum over \(\lambda\), and using \(U_*<1\), \(U_{\mathrm{RDP}}(a_*+e_{\mathrm{tr},0})\le(1+e_{\mathrm{tr},0}/a_*)U_*\).
Hence \(u_{a_*}:=U_{\mathrm{RDP}}(a_*+e_{\mathrm{tr},0})+e_{\mathrm{tr},1}\le\bar u<1\), so \(a_*\) is admissible in Corollary~\ref{cor:radius_rdp_finite} and
\[
  \nu-\accRadius\le\bigl\{\Phi^{-1}(u_{a_*})-\Phi^{-1}(a_*)\bigr\}-\bigl\{\Phi^{-1}(U_*)-\Phi^{-1}(a_*)\bigr\}
  \le\Phi^{-1}(\bar u)-\Phi^{-1}(U_*).
\]
The derivative of \(\Phi^{-1}\) is \(1/\varphi(\Phi^{-1}(\cdot))\), and \(\varphi\circ\Phi^{-1}\) is unimodal on \((0,1)\), so on \([U_*,\bar u]\) it is bounded below by its smaller endpoint value.
The mean value theorem and \(\bar u-U_*=e_{\mathrm{tr},0}U_*/a_*+e_{\mathrm{tr},1}\) complete the proof.
\end{proof}

\begin{proof}[Proof of Proposition~\ref{prop:asy_reduction}]
By Proposition~\ref{prop:remainder_decomp}(i), \(\esig(m)=e_{\mathrm{lev}}(m)+e_{\mathrm{dist}}(m)+\ecmp{1}(m)\) with \(e_{\mathrm{dist}}(m)\le\Dd(m)/\sqrt{2\pi}\).
Since \(\alpha'(m)=\min\{1,\alpha+\ecmp{0}(m)\}\in[\alpha,1]\), Lemma~\ref{lem:asy_level} gives \(e_{\mathrm{lev}}(m)=B_{\alpha'(m)}(\dhatg(m))-B_\alpha(\dhatg(m))\le C_\alpha\ecmp{0}(m)\).
By Proposition~\ref{prop:remainder_decomp}(iii), \(\Dd(m)=\Delta_\nu+\accRadius[\sqrt{\eta_1(m)}-\sqrt{\etahat_1(m)}]_+\), and \(\eta_1(m)=\eta(m;\tau_1)\), \(\etahat_1(m)=\eta(m;\tauhat_1)\).
Here \(\sqrt{\eta(m;\tau)}=g(\log(m\tau))\) with \(g(u):=\{e^u/(1+e^u)\}^{1/2}\), and \(g'(u)=\tfrac12x^{1/2}(1+x)^{-3/2}\) with \(x=e^u\) is maximized at \(x=1/2\), with value \(c_\eta=3^{-3/2}\).
The mean value theorem therefore bounds the bracket by \(c_\eta|\log(\tauhat_1/\tau_1)|\).
\end{proof}

\subsubsection{The lemmas of Appendix~\ref{app:asymptotic}}\label{app:proof_asy_lemmas}

\begin{proof}[Proof of Lemma~\ref{lem:asy_exit}]
Write \(\Delta_k:=\widetilde\theta_{D,k}-\mu_{k,D}\), so \(\Delta_0=0\), and \(t_u:=\inf\{k:\|\Delta_k\|\ge u\}\).
For \(k<t_u\), \(\|\widetilde\theta_{D,k}-\theta_0\|\le r_K-\kappa_K+u\le r_K\), so clipping is inactive (Lemma~\ref{lem:inactive_clip_local}) and the recursion of Appendix~\ref{app:train_gaussian_repair} holds:
\[
  \Delta_{k+1}=(I_p-sH_{D,k})\Delta_k-s\xi_{D,k}-s\zeta_k+\Xi_k-s\mathfrak r_k,\qquad
  \Xi_k:=-s(H_{\mathcal B_k,k}-H_{D,k})\Delta_k,
\]
with \(\|\mathfrak r_k\|\le\tfrac{L_3}{2}\|\Delta_k\|^2\) (Taylor's theorem on the convex set \(K\)).
Let \(A_{k,j}:=\prod_{i=j+1}^{k-1}(I_p-sH_{D,i})\), so \(\|A_{k,j}\|\le\rho^{k-1-j}\) by Condition~\ref{cond:train_gaussian}(ii).
For \(k\le t_u\),
\[
\begin{aligned}
  &\Delta_k=S^{\mathrm{noise}}_k+S^{\mathrm{hess}}_k+S^{\mathrm{quad}}_k,\qquad
  S^{\mathrm{noise}}_k:=-s\sum_{j<k}A_{k,j}(\xi_{D,j}+\zeta_j),\\
  &S^{\mathrm{hess}}_k:=\sum_{j<k}A_{k,j}\Xi_j\mathbf 1\{j<t_u\},\qquad
  S^{\mathrm{quad}}_k:=-s\sum_{j<k}A_{k,j}\mathfrak r_j .
\end{aligned}
\]
Let \(\mathcal C_{\mathrm{net}}\) be a \(1/2\)-net of the unit sphere with \(|\mathcal C_{\mathrm{net}}|\le5^p\), so that \(\|x\|\le2\max_{w\in\mathcal C_{\mathrm{net}}}w^\top x\).

\emph{Noise term.}
For a unit vector \(w\), \(w^\top\zeta_j\sim\mathcal N(0,\tilde\sigma_n^2)\), and \(w^\top\xi_{D,j}\) is the mean of \(b_n\) values drawn without replacement from the centred population \(\{w^\top(g(\mu_{j,D};X_i)-\nabla\widehat\loss_D(\mu_{j,D}))\}_{i\le n}\subset[-2(R-\dclip),2(R-\dclip)]\).
By \citet[Theorem~4]{hoeffding1963probability} its moment generating function is dominated by that of the with-replacement mean, so it is sub-Gaussian with variance proxy \(4(R-\dclip)^2/b_n\).
The pairs \((\xi_{D,j},\zeta_j)\) are independent across \(j\), hence \(w^\top S^{\mathrm{noise}}_k\) is sub-Gaussian with proxy at most \(v_M^2\), and \(\mathbb P(\|S^{\mathrm{noise}}_k\|\ge u/2)\le5^p\exp\{-u^2/(32v_M^2)\}\).

\emph{Sampled-Hessian term.}
Given the history up to step \(j\), the minibatch \(\mathcal B_j\) is fresh, \(\mathbb E[\Xi_j\mathbf 1\{j<t_u\}\mid\text{history}]=0\), and for a unit \(w\), \(w^\top \Xi_j\mathbf 1\{j<t_u\}\) is \(s\) times the mean of \(b_n\) values drawn without replacement from a centred population bounded by \(2L_2u\).
It is therefore conditionally sub-Gaussian with proxy \(4s^2L_2^2u^2/b_n\).
For fixed \(k\), \(S^{\mathrm{hess}}_k\) is a martingale sum with deterministic weights, and the Azuma--Hoeffding inequality gives a sub-Gaussian proxy at most \(4s^2L_2^2u^2/\{b_n(1-\rho^2)\}\) for \(w^\top S^{\mathrm{hess}}_k\).
Hence \(\mathbb P(\|S^{\mathrm{hess}}_k\|\ge u/4)\le5^p\exp\{-(1-\rho^2)b_n/(512s^2L_2^2)\}\).
The factor \(u\) cancels.

\emph{Quadratic term.}
For \(k\le t_u\), \(\|S^{\mathrm{quad}}_k\|\le\sum_{j<k}\rho^{k-1-j}\tfrac{sL_3}{2}u^2\le\tfrac{sL_3u^2}{2(1-\rho)}\le u/8\), because \(u\le(1-\rho)/(4sL_3)\).

\emph{Conclusion.}
On the event \(\Omega_u\) that \(\|S^{\mathrm{noise}}_k\|<u/2\) and \(\|S^{\mathrm{hess}}_k\|<u/4\) for all \(k\le T_n\), suppose \(t_u\le T_n\).
At \(k=t_u\) the decomposition still applies, because it uses only steps \(j<t_u\), and gives \(\|\Delta_{t_u}\|<u/2+u/4+u/8<u\), a contradiction.
Hence \(t_u>T_n\) on \(\Omega_u\), and a union bound over \(k\le T_n\) gives the display.
Since \(u_0\le\kappa_K\), the iterates do not leave \(K\) on \(\Omega_u\) when \(u=u_0\), which bounds \(\pex(D)\).
Finally, \(p\) is fixed and \(4(R-\dclip)^2/b_n\le4R^2/b_n=4\tilde\sigma_n^2\,b_n/\sigma_n^2\).
Hence \(v_M^2\to0\) and \(b_n\to\infty\) by Assumption~\ref{ass:asy_tuning}(i)--(iii), and \((\log T_n)(v_M^2+b_n^{-1})\to0\) by parts (ii) and~(v).
These limits make each term on the right-hand side tend to zero.
\end{proof}

\begin{proof}[Proof of Lemma~\ref{lem:asy_training}]
\emph{Condition~\ref{cond:train_gaussian}(iii) is automatic.}
Since
\[
  S_{g,D}\le\sup_{\theta\in K}n^{-1}\sum_i\|\nabla_\theta\ell(\theta;X_i)\|^2\le(R-\dclip)^2,
\]
we have
\[
  \frac{s^2}{b_n}\sum_{j}\rho^{2j}S_{g,D}\le\frac{s^2(R-\dclip)^2}{b_n(1-\rho^2)}
  =\tilde\sigma_n^2\cdot\frac{s^2(R-\dclip)^2}{(1-\rho^2)R^2}\cdot\frac{b_n}{\sigma_n^2}
  =o(\tilde\sigma_n^2)
\]
by Assumption~\ref{ass:asy_tuning}(ii).
Condition~\ref{cond:train_gaussian} holds by Assumption~\ref{ass:asy_loss}(i)--(ii), with part (iii) shown above, and Condition~\ref{cond:loc} holds with \(\kappa=\rho\) and the same margin, so Theorem~\ref{thm:train_tv} and Corollary~\ref{cor:train_cmp_route} apply.

\emph{Residual.}
Here \(\aPsi{k}\le\rho^{T_n-1-k}\), \(S_{g,k}\le(R-\dclip)^2\) and \(S_{H,k}\le L_2^2\).
In Lemma~\ref{lem:states}, \(\gammaloc\le\gamma_*+sL_2/\sqrt{b_n}<1\) for large \(n\), and \(\bloc\le s(R-\dclip)/\sqrt{b_n}+s\tilde\sigma_n\sqrt p\), so \(v_k\le\Cloc^2\) with \(\Cloc=\bloc/(1-\gammaloc)\).
Dividing the three parts of \(\mathrm{Rem}_D\) by \(\tilde\sigma_n=\sigma_nR/b_n\),
\[
\begin{aligned}
  \frac{1}{\tilde\sigma_n\sqrt{b_n}}\Bigl(\sum_k\aPsi{k}^2S_{g,k}\Bigr)^{1/2}
  &\le\frac{R-\dclip}{R\sqrt{1-\rho^2}}\cdot\frac{\sqrt{b_n}}{\sigma_n},\\
  \frac{1}{\tilde\sigma_n\sqrt{b_n}}\Bigl(\sum_k\aPsi{k}^2S_{H,k}v_k\Bigr)^{1/2}
  &\le\frac{sL_2}{(1-\gammaloc)\sqrt{1-\rho^2}}
     \Bigl\{\frac{R-\dclip}{\sigma_nR}+\sqrt{\frac{p}{b_n}}\Bigr\},\\
  \frac{L_3}{2\tilde\sigma_n}\sum_k\aPsi{k}v_k
  &\le\frac{L_3s^2}{(1-\gammaloc)^2(1-\rho)}
     \Bigl\{\frac{(R-\dclip)^2}{\sigma_nR}+\frac{\sigma_nRp}{b_n}\Bigr\},
\end{aligned}
\]
and each right-hand side tends to zero by Assumption~\ref{ass:asy_tuning}(i)--(iii), noting that \(\sigma_n\to\infty\) and that \(R/\sigma_n=\tilde\sigma_nb_n/\sigma_n^2\to0\).
The exit term \(\pex(D)\) tends to zero by Lemma~\ref{lem:asy_exit}.

\emph{Common covariance.}
By the proofs of Lemma~\ref{lem:pair_path_hessian} and Proposition~\ref{prop:pairwise_covariance}, which use only parts (i) and (ii) and \(\mu_{k,D}\in K\), the path difference is at most \(2s(R-\dclip)/\{n(1-\rho)\}\), \(\delta_H\le\{2L_2+2sL_3(R-\dclip)/(1-\rho)\}/n\) and \(\|E\|_{\mathrm{op}}\le2s\rho\,\delta_H/(1-\rho^2)^2=O\{(1+R)/n\}\), uniformly over pairs, and \eqref{eq:cov_tv} gives \(\mathrm{TV}_{\mathrm{cov}}=O\{\sqrt r(1+R)/n\}\).
Both bounds, and the path difference, tend to zero, because \(R/n\le R/b_n\le(R^2/b_n)^{1/2}\) and \(R^2/b_n=\tilde\sigma_n^2\,b_n/\sigma_n^2\to0\) by Assumption~\ref{ass:asy_tuning}(ii)--(iii).

\emph{Concentration of the trained parameter.}
Apply Lemma~\ref{lem:asy_exit} with \(u=\min\{\epsilon,u_0\}\) and \(k=T_n\).

\emph{Condition~\ref{cond:asy_inputs}.}
Part (a) holds as \(\lambda_{\max}(V^\top\Sigma_{n,D}V)\le s^2\tilde\sigma_n^2/(1-\rho^2)\to0\) (Lemma~\ref{lem:psi_contraction}), (b) by the path bound above, (c) is shown above and (d) is Assumption~\ref{ass:asy_tuning}(iv).
For (e), let \(H_{S,k}\) be the subsampled Hessians and \(\varepsilon_H:=\max_{k<T_n}\|H_{S,k}-H_{D,k}\|_{\mathrm{op}}\) for the released dataset \(D\).
The summands are symmetric \(p\times p\) matrices within \(2L_2\) of their mean, so the matrix Hoeffding inequality \citep{tropp2012userfriendly}, which extends to sampling without replacement \citep{grossnesme2010note}, and a union bound over the \(T_n\) steps give \(\varepsilon_H=O_{\mathbb P}(\{\log(pT_n)/n_{H,n}\}^{1/2})=o_{\mathbb P}(1)\) by Assumption~\ref{ass:asy_plugin}(i).
With \(\rho':=\rho+s\varepsilon_H<1\), the argument used above for the common covariance gives \(\|\Sigma_D^{-1/2}\Sighat\Sigma_D^{-1/2}-I_r\|\le2s\rho'\varepsilon_H/(1-\rho'^2)^2\), and the same argument gives \(\|\Sigma^{-1/2}\Sigma_D\Sigma^{-1/2}-I_r\|=O\{(1+R)/n\}\).
\end{proof}

\begin{proof}[Proof of Lemma~\ref{lem:asy_lae}]
Let \(m_{\mathrm{loc}}:=(C/r_0)^2\).
For \(m\ge m_{\mathrm{loc}}\), \(\psi_*\in\Theta^V_c\) and \(\|h\|\le C\), the ball of radius \(C/\sqrt m\) around \(\psi_*\) lies in \(\Theta^{V,r_0}_c\).

\emph{Step 1: uniform differentiability.}
For \(\psi\in\Theta^V_c\) and \(\|g\|\le r_0\), \(\xi_{\psi+g}-\xi_\psi-\dot\xi_\psi g=\int_0^1(\dot\xi_{\psi+\varsigma g}-\dot\xi_\psi)g\,\mathrm d\varsigma\) in \(L^2(\mathfrak m)\), so \(\|\xi_{\psi+g}-\xi_\psi-\dot\xi_\psi g\|\le\|g\|\operatorname{osc}(\|g\|)\), where \(\operatorname{osc}\) is the modulus of continuity of \(\psi\mapsto\dot\xi_\psi\) on the compact set \(\Theta^{V,r_0}_c\).
Thus \(\operatorname{osc}(x)\to0\) as \(x\downarrow0\).
Since \(\|\dot\xi_\psi u\|^2=u^\top J(\psi)u/4\le j_+\|u\|^2/4\), also \(\|\xi_a-\xi_b\|\le\sqrt{j_+}\,\|a-b\|/2\) whenever the segment from \(a\) to \(b\) lies in \(\Theta^{V,r_0}_c\).
Finally \(\psi\mapsto J(\psi)\) is continuous, and \(\mathbb E_{Q_\psi}\dot\ell_\psi=\int2\dot\xi_\psi\xi_\psi\,\mathrm d\mathfrak m=\nabla_\psi\|\xi_\psi\|^2=0\).

\emph{Step 2: equicontinuity.}
With affinities \(\mathrm{aff}_i=1-H_i^2/2\), \(H^2(\otimes_iP_i,\otimes_iQ_i)=2(1-\prod_i\mathrm{aff}_i)\le\sum_iH^2(P_i,Q_i)\).
Hence, for \(m\ge m_{\mathrm{loc}}\) and \(\|h\|,\|h'\|\le C\), by Step 1,
\[
  d_{\mathrm{TV}}\bigl(Q^{\otimes m}_{\psi_*+h/\sqrt m},Q^{\otimes m}_{\psi_*+h'/\sqrt m}\bigr)
  \le\sqrt m\,\|\xi_{\psi_*+h/\sqrt m}-\xi_{\psi_*+h'/\sqrt m}\|\le\tfrac12\sqrt{j_+}\,\|h-h'\|,
\]
and by Pinsker's inequality \(d_{\mathrm{TV}}(\mathcal N_r(h,J^{-1}),\mathcal N_r(h',J^{-1}))\le\tfrac12\{(h-h')^\top J(h-h')\}^{1/2} \le\tfrac12\sqrt{j_+}\|h-h'\|\) for \(J=J(\psi)\), \(\psi\in\Theta^V_c\).

\emph{Step 3: local asymptotic normality along converging centres.}
Let \(\psi_m\in\Theta^V_c\) with \(\psi_m\to\bar\psi\), and \(h_m\to h\).
Under \(Q^{\otimes m}_{\psi_m}\),
\[
\begin{aligned}
  &\sum_{i=1}^m\log\frac{f_{\psi_m+h_m/\sqrt m}}{f_{\psi_m}}(Y_i)
  =h^\top\Delta_m-\tfrac12h^\top J(\bar\psi)h+o_P(1),\\
  &\Delta_m:=\frac{1}{\sqrt m}\sum_{i=1}^m\dot\ell_{\psi_m}(Y_i)\rightsquigarrow\mathcal N_r(0,J(\bar\psi)).
\end{aligned}
\]
At a fixed centre this is \citet[Theorem~7.2]{vandervaart1998asymptotic}.
Its proof uses the model only through (a) \(m\|\xi_{\psi+h_m/\sqrt m}-\xi_\psi-\dot\xi_\psi h_m/\sqrt m\|^2\to0\), (b) a central limit theorem for \(m^{-1/2}\sum_ih^\top\dot\ell_\psi(Y_i)\), and (c) a law of large numbers for \(m^{-1}\sum_i(h^\top\dot\ell_\psi(Y_i))^2\) together with \(\max_i|h^\top\dot\ell_\psi(Y_i)|/\sqrt m\to0\) in probability, so it applies verbatim with \(\psi\) replaced by \(\psi_m\) once (a)--(c) hold along \(\psi_m\).
Property (a) is Step 1.
For (b) and (c), the array \(U_{m,i}:=h^\top\dot\ell_{\psi_m}(Y_i)\) has mean zero and variance \(h^\top J(\psi_m)h\to h^\top J(\bar\psi)h\), so by the Lindeberg--Feller theorem and the weak law of large numbers for triangular arrays it suffices that the \(U_{m,1}^2\) under \(Q_{\psi_m}\) are uniformly integrable.
This follows from \(\sup_m\mathbb E_{Q_{\psi_m}}U_{m,1}^4\le\|h\|^4\sup_{\psi\in\Theta^{V,r_0}_c}\mathbb E_{Q_\psi}\|\dot\ell_\psi(Y)\|^4<\infty\), by Assumption~\ref{ass:asy_release}(iv).

\emph{Step 4: finite sets.}
Let \(\psi_m\to\bar\psi\) as in Step 3 and let \(F\ni0\) be a finite subset of \(\{\|h\|\le C\}\).
Both experiments \(\{Q^{\otimes m}_{\psi_m+h/\sqrt m}:h\in F\}\) and \(\{\mathcal N_r(h,J(\bar\psi)^{-1}):h\in F\}\) are dominated by their elements \(h=0\), as \(f_\psi>0\).
By Step 3, the likelihood-ratio vectors \((\Lambda_m(h))_{h\in F}\) of the former under \(h=0\) converge in law to \((\Lambda(h))_{h\in F}:=(\exp\{h^\top Z-\tfrac12h^\top J(\bar\psi)h\})_{h\in F}\), \(Z\sim\mathcal N_r(0,J(\bar\psi))\), the likelihood-ratio vector of the latter.
Skorokhod's representation, Fatou's lemma and Scheffé's lemma, with \(\Lambda_m(h)\ge0\) and \(\mathbb E\Lambda_m(h)\le1=\mathbb E\Lambda(h)\), give versions on one probability space with \(\mathbb E|\Lambda_m^*(h)-\Lambda^*(h)|\to0\).
The coupling bound of \citet[Property~3.7]{mariucci2016lecam}, which that paper attributes to \citet{lecamyang2000asymptotics}, bounds the Le Cam distance between the two experiments by \(\max_{h\in F}\mathbb E|\Lambda_m^*(h)-\Lambda^*(h)|\), which therefore tends to zero.
The Le Cam distance is the larger of the two deficiencies.
So there are Markov kernels \(\mathcal K_m\) with \(\max_{h\in F}d_{\mathrm{TV}}(\mathcal N_r(h,J(\bar\psi)^{-1})\mathcal K_m,Q^{\otimes m}_{\psi_m+h/\sqrt m})\to0\), and Markov kernels \(\mathcal L_m\) from \(\mathcal X^m\) to \(\mathbb R^r\) with \(\max_{h\in F}d_{\mathrm{TV}}(Q^{\otimes m}_{\psi_m+h/\sqrt m}\mathcal L_m,\mathcal N_r(h,J(\bar\psi)^{-1}))\to0\).

\emph{Step 5: the bounded set.}
Given \(\varepsilon>0\), let \(F\ni0\) be a finite \(\varepsilon\)-net of \(\{\|h\|\le C\}\) and \(\mathcal K_m\) as in Step 4.
For \(\|h\|\le C\) choose \(h_j\in F\) with \(\|h-h_j\|\le\varepsilon\).
Markov kernels do not increase total variation, so Step 2 and the continuity of \(J\) give
\[
\begin{aligned}
  &d_{\mathrm{TV}}\bigl(\mathcal N_r(h,J(\psi_m)^{-1})\mathcal K_m,Q^{\otimes m}_{\psi_m+h/\sqrt m}\bigr)\\
  &\qquad\le\sqrt{j_+}\,\varepsilon+\max_{h'\in F}d_{\mathrm{TV}}\bigl(\mathcal N_r(h',J(\bar\psi)^{-1})\mathcal K_m,
  Q^{\otimes m}_{\psi_m+h'/\sqrt m}\bigr)+o(1),
\end{aligned}
\]
the \(o(1)\) term being \(d_{\mathrm{TV}}(\mathcal N_r(0,J(\psi_m)^{-1}),\mathcal N_r(0,J(\bar\psi)^{-1}))\).
Hence \(\limsup_m\delta_m(\psi_m)\le\sqrt{j_+}\,\varepsilon\) for every \(\varepsilon>0\), that is, \(\delta_m(\psi_m)\to0\).
The same chain, with \(\mathcal L_m\) applied to the release experiment instead of \(\mathcal K_m\) to the Gaussian one, gives \(\delta'_m(\psi_m)\to0\).

\emph{Step 6: uniformity.}
If \(\omega_{\mathrm{rel}}(m)\not\to0\), there are \(c>0\) and a subsequence along which \(\omega_{\mathrm{rel}}(m)\ge c\), hence centres \(\psi_m\in\Theta^V_c\) with \(\delta_m(\psi_m)\ge c/2\).
By compactness a further subsequence converges to some \(\bar\psi\in\Theta^V_c\), and Steps 3--5, which hold along subsequences, contradict \(\delta_m(\psi_m)\ge c/2\).
The same argument applies to \(\omega'_{\mathrm{rel}}\).
\end{proof}

\begin{proof}[Proof of Lemma~\ref{lem:asy_release}]
\emph{Scale of the relevant sizes.}
Since \(\tau_1=\max_{x\ne0}x^\top\Gamma^{-1}x/x^\top\Sigma^{-1}x\), \(j_-\lambda_{\max}(\Sigma)\le\tau_1\le j_+\lambda_{\max}(\Sigma)\), and \(\lambda_{\max}(\Sigma)\to0\) by Condition~\ref{cond:asy_inputs}(a).
Hence \(\min \mathcal I_n\ge\kappa_{\mathrm{lo}}/\tau_1\to\infty\) uniformly over pairs, and \(m\lambda_{\max}(\Sigma)\le\kappa_{\mathrm{hi}}/j_-\) for \(m\in \mathcal I_n\).

\emph{Kernels.}
Let \(m\in \mathcal I_n\) and \(\theta\in\Theta_*(m)\).
By Assumption~\ref{ass:asy_release}(ii), \(\theta\in\mathcal U\), so \(P_\theta^{(m)}=Q_{\psi_*+h/\sqrt m}^{\otimes m}\) with \(h:=\sqrt m(V^\top\theta-\psi_*)\), \(\|h\|\le C\).
By Lemma~\ref{lem:asy_lae} there are Markov kernels \(\mathcal K'_m\) from \(\mathbb R^r\) to \(\mathcal X^m\), depending only on \((\psi_*,m,C)\), with \(\sup_{\|h\|\le C}d_{\mathrm{TV}}(\mathcal N_r(h,J(\psi_*)^{-1})\mathcal K'_m,Q^{\otimes m}_{\psi_*+h/\sqrt m}) \le\omega_{\mathrm{rel}}(m)+1/m\), where \(\omega_{\mathrm{rel}}(m)\to0\) is the uniform deficiency of Lemma~\ref{lem:asy_lae}.
Set \(\mathcal K_m(z,\cdot):=\mathcal K'_m(\sqrt m(z-\psi_*),\cdot)\).
If \(Z\sim\mathcal N_r(V^\top\theta,\Gamma/m)\), then \(\sqrt m(Z-\psi_*)\sim\mathcal N_r(h,J(\psi_*)^{-1})\), so \(\mathcal N_r(V^\top\theta,\Gamma/m)\mathcal K_m=\mathcal N_r(h,J(\psi_*)^{-1})\mathcal K'_m\).
The first display follows because \(\psi_*\in\Theta^V_c\) by Assumption~\ref{ass:asy_release}(ii) and \(\min \mathcal I_n\to\infty\).

\emph{Mass defect.}
\(\Pi_{D^{(i)}}(\Theta\setminus\Theta_*(m))\) is at most \(\mathbb P(\|\widehat\theta_{\sigma,D^{(i)}}-\mu_{T_n,D^{(0)}}\|>r_0/2)\) plus \(\mathbb P(\sqrt m\|V^\top\widehat\theta_{\sigma,D^{(i)}}-\psi_*\|>C)\).
The first tends to zero by Condition~\ref{cond:asy_inputs}(b)--(c).
By \eqref{eq:exp_train}, the second is at most \(e_{\mathrm{tr},i}\) plus the probability of the same event under \(\mathcal N_r(\muDV_{D^{(i)}},\Sigma)\).
There, \(V^\top\theta-\psi_*=(\muDV_{D^{(i)}}-\psi_*)+\Sigma^{1/2}Z_r\) with \(\|\muDV_{D^{(i)}}-\psi_*\|\le\|\Sigma^{1/2}\|\nu\) by Condition~\ref{cond:rad}, so \(\sqrt m\|V^\top\theta-\psi_*\|\le(m\lambda_{\max}(\Sigma))^{1/2}(\nu+\|Z_r\|)\le (\kappa_{\mathrm{hi}}/j_-)^{1/2}(\nu+\|Z_r\|)\).
Finally \(e_{\mathrm{tr},i}\to0\) by Condition~\ref{cond:asy_inputs}(c), and \(\nu\to\nu_\infty\): the level \(a_*\) attaining \(\accRadius\) lies in the fixed finite grid \(\mathcal A\subset(0,1/2]\), so \(a_*\ge\min\mathcal A\), \(U_*\ge a_*\), and \(\Phi^{-1}(U_*)=\accRadius+\Phi^{-1}(a_*)\le\accRadius\) keeps \(U_*\) bounded away from one.
Lemma~\ref{lem:asy_radius_gap} then gives \(\Delta_\nu\to0\), and \(\accRadius\to\nu_\infty\) by Condition~\ref{cond:asy_inputs}(d).
\end{proof}

\begin{proof}[Proof of Lemma~\ref{lem:asy_post}]
Let \(\phi\) be a test on \(\mathcal X^m\) with size at most \(\alpha\).
Put \(\bar\phi(\psi):=\int\phi\,\mathrm dQ_\psi^{\otimes m}\) for \(\psi\in\Theta^V_o\) and \(\bar\phi:=0\) elsewhere.
For \(\theta\in\mathcal U\), \(\mathbb E[\phi(\widetilde D_m)\mid\widehat\theta_\sigma=\theta]=\bar\phi(V^\top\theta)\), so \(|\mathbb E_{D^{(i)}}\phi-\mathbb E[\bar\phi(V^\top\widehat\theta_{\sigma,D^{(i)}})]|\le\pi_i^{\mathcal U}\).
The test \(\bar\phi\) on \(V^\top\widehat\theta_\sigma\) has size at most \(\alpha+\pi_0^{\mathcal U}\), hence at most \(\alpha+\pi_0^{\mathcal U}+e_{\mathrm{tr},0}\) under the Gaussian comparator of \eqref{eq:exp_train}, whose two means are at Mahalanobis distance at most \(\nu\).
By the Neyman--Pearson lemma its power under the alternative comparator is at most \(B_{\min\{1,\alpha+\pi_0^{\mathcal U}+e_{\mathrm{tr},0}\}}(\nu)\), and returning to the actual pair costs \(e_{\mathrm{tr},1}+\pi_1^{\mathcal U}\).
\end{proof}

\begin{proof}[Proof of Lemma~\ref{lem:asy_plugin}]
\emph{A comparison inequality.}
Since \(\tau_1=\max_{x\ne0}x^\top\Gamma^{-1}x/x^\top\Sigma^{-1}x\), if \((1-e_1)\Sigma\preceq\Sighat\preceq(1+e_1)\Sigma\) and \((1-e_2)\Gamma^{-1}\preceq\Gamhat^{-1}\preceq (1+e_2)\Gamma^{-1}\) then \((1-e_1)(1-e_2)\le\tauhat_1/\tau_1\le(1+e_1)(1+e_2)\).
It therefore suffices to show that \(e_1\) and \(e_2\) tend to zero in probability.

\emph{Training covariance.}
Condition~\ref{cond:asy_inputs}(e) gives \((1-e_1)\Sigma\preceq\Sighat\preceq(1+e_1)\Sigma\) with \(e_1\to0\) in probability.

\emph{Release covariance.}
On \(\{\widehat\theta_\sigma\in\mathcal U\}\), whose probability tends to one by Condition~\ref{cond:asy_inputs}(c) and Assumption~\ref{ass:asy_release}(ii), the chain rule gives \(g_j=V\dot\ell_j\) with \(\dot\ell_j:=\nabla_\psi\log f_\psi(Y_j)|_{\psi=\widehat\psi}\) and \(\widehat\psi:=V^\top\widehat\theta_\sigma\).
Hence \(\widehat F_N=V\widehat J_NV^\top\) with \(\widehat J_N:=N^{-1}\sum_j\dot\ell_j\dot\ell_j^\top\), and \(\Gamhat=V^\top(V\widehat J_NV^\top+\varrho_NI_p)^{-1}V=(\widehat J_N+\varrho_NI_r)^{-1}\) since \(V^\top V=I_r\).
By Condition~\ref{cond:asy_inputs}(c), \(\|\widehat\psi-V^\top\mu_{T_n,D}\|\le\|\widehat\theta_\sigma-\mu_{T_n,D}\|\to0\) in probability, and \(\|V^\top\mu_{T_n,D}-\psi_*\|\to0\) by Condition~\ref{cond:asy_inputs}(b).
Hence \(\widehat\psi\in\Theta^{V,r_0}_c\) with probability tending to one, by Assumption~\ref{ass:asy_release}(ii), and \(\|\widehat\psi-\psi_*\|\to0\) in probability.
Given \(\widehat\theta_\sigma\) with \(\widehat\psi\in\Theta^{V,r_0}_c\), \(\mathbb E\widehat J_N=J(\widehat\psi)\) and each entry of \(\widehat J_N\) has variance \(O(1/N)\) by Assumption~\ref{ass:asy_release}(iv), so \(\widehat J_N-J(\widehat\psi)=O_{\mathbb P}(N^{-1/2})\).
Since \(J\) is uniformly continuous on \(\Theta^{V,r_0}_c\), \(J(\psi_*)\succeq j_-I_r\) and \(\varrho_N\to0\), \(\|\Gamma^{1/2}\Gamhat^{-1}\Gamma^{1/2}-I_r\|\to0\) in probability.
\end{proof}

\subsubsection{Proofs of Theorem~\ref{thm:asy_nd}, Corollary~\ref{cor:public_capacity} and Remark~\ref{rem:nd_necessary}}\label{app:proof_thm_nd}

\begin{proof}[Proof of Lemma~\ref{lem:nd_compare}]
Let \(\bar\theta\) and \(Y\) be the chains of Step~2, which follow \(\widetilde\theta\) inside a tube around the reference path and linearize it around that path.
By the triangle inequality,
\begin{equation}\label{eq:nd_compare_split}
\begin{aligned}
  d_{\mathrm{TV}}\bigl(\mathcal L(\widetilde\theta_T),\mathcal N_p(\mu_T,\Sigma_{n,D})\bigr)
  \le{}&\underbrace{d_{\mathrm{TV}}\bigl(\mathcal L(\widetilde\theta_T),\mathcal L(\bar\theta_T)\bigr)}_{\mathrm{(a)}}
  +\underbrace{d_{\mathrm{TV}}\bigl(\mathcal L(\bar\theta_T),\mathcal L(Y_T)\bigr)}_{\mathrm{(b)}}\\
  &+\underbrace{d_{\mathrm{TV}}\bigl(\mathcal L(Y_T),\mathcal N_p(\mu_T,\Sigma_{n,D})\bigr)}_{\mathrm{(c)}} ,
\end{aligned}
\end{equation}
where (a) is the cost of leaving the tube (Steps~1 and~2), (b) that of the sampled Hessian and the Taylor remainder (Step~3), and (c) that of the gradient sampling error (Step~4).

\emph{Step 1: localization, for term~(a).}
Repeat the proof of Lemma~\ref{lem:asy_exit} with \(\|A_{k,j}\|\le(1+sL_2)^{k-1-j}\le e_T\) in place of \(\rho^{k-1-j}\), so that sums of \(\rho^{2(k-1-j)}\) over \(j<k\) become at most \(Te_T^2\).
This turns \(v_M^2\) into \(v_{\mathrm{loc}}\), the second exponent into \(b/(512e_T^2\,sT\,s\,L_2^2)\) and the condition \(u\le(1-\rho)/(4sL_3)\) into \(u\le1/(4e_TsTL_3)\), and gives \(\mathbb P(\max_{k\le T}\|\Delta_k\|\ge u\mid D)\le\pi_{\mathrm{loc}}(u)\).
On the complement the iterates stay in the tube \(\{\|\theta-\mu_k\|<u\}\).
It lies in \(K\) because \(u\le\kappa_K\) and \(\|\mu_k-\theta_0\|\le sk(R-\dclip)\le r_K-\kappa_K\), so clipping is inactive in the tube.

\emph{Step 2: the two chains and term~(a).}
Recall \(\widetilde\theta_{k+1}=\widetilde\theta_k-s\{\bar g_{\mathcal B_k}(\widetilde\theta_k)+\zeta_k\}\).
With the same minibatches \(\mathbf B=(\mathcal B_0,\ldots,\mathcal B_{T-1})\) and noise \((\zeta_k)\), let \(Y_0=\bar\theta_0=\theta_0\) and
\[
\begin{aligned}
  Y_{k+1}&=Y_k-s\bigl\{\bar g_{\mathcal B_k}(\mu_k)+H_k(Y_k-\mu_k)+\zeta_k\bigr\},\\
  \bar\theta_{k+1}&=
  \begin{cases}
    \bar\theta_k-s\bigl\{\bar g_{\mathcal B_k}(\bar\theta_k)+\zeta_k\bigr\}, & \|\bar\theta_k-\mu_k\|<u,\\
    \bar\theta_k-s\bigl\{\bar g_{\mathcal B_k}(\mu_k)+H_k(\bar\theta_k-\mu_k)+\zeta_k\bigr\}, & \text{otherwise}.
  \end{cases}
\end{aligned}
\]
Write \(d^Y_k(\theta):=\bar g_{\mathcal B_k}(\mu_k)+H_k(\theta-\mu_k)\) for the drift of \(Y\), and \(\bar d_k(\theta)\) for that of \(\bar\theta\), which is \(\bar g_{\mathcal B_k}(\theta)\) in the tube and \(d^Y_k(\theta)\) outside it.
In the tube \(\bar\theta\) moves exactly like \(\widetilde\theta\), so \(\bar\theta=\widetilde\theta\) on the event of Step~1, and \(\mathrm{(a)}\le\pi_{\mathrm{loc}}(u)\).
With \(\xi_k:=\bar g_{\mathcal B_k}(\mu_k)-\nabla\widehat\loss_D(\mu_k)\), subtracting \eqref{eq:refpath_main} gives \(Y_{k+1}-\mu_{k+1}=(I_p-sH_k)(Y_k-\mu_k)-s(\xi_k+\zeta_k)\).
Since \(\mathbf B\) is independent of the noise, unrolling and \eqref{eq:sigma_main} give \(Y_T\sim\mathcal N_p(\mu_T+M(\mathbf B),\Sigma_{n,D})\) given \(\mathbf B\), with \(M(\mathbf B):=-s\sum_{k<T}\Psi_{D,T,k+1}\xi_k\).

\emph{Step 3: term~(b), the sampled Hessian and the Taylor remainder.}
Both chains have Gaussian transitions \(\mathcal N_p(\theta-s\,d(\theta),s^2\tilde\sigma_n^2I_p)\), so the chain rule for the Kullback--Leibler divergence gives
\[
  \mathrm{KL}_{\mathbf B}:=\mathrm{KL}\bigl(\mathcal L(\bar\theta_{0:T}\mid\mathbf B)\,\big\|\,\mathcal L(Y_{0:T}\mid\mathbf B)\bigr)
  =\frac{1}{2\tilde\sigma_n^2}\sum_{k<T}\mathbb E\bigl[\|\bar d_k(\bar\theta_k)-d^Y_k(\bar\theta_k)\|^2\bigm|\mathbf B\bigr].
\]
Write \(\bar\Delta_k:=\bar\theta_k-\mu_k\).
Outside the tube the difference is zero.
Inside it, \(\bar d_k-d^Y_k=(H_{\mathcal B_k,k}-H_k)\bar\Delta_k+\mathfrak r_k\) with \(\|\mathfrak r_k\|\le\tfrac{L_3}{2}\|\bar\Delta_k\|^2\) by Taylor's theorem for each record on the segment from \(\mu_k\) to \(\bar\theta_k\), which lies in \(K\).
Hence \(\|\bar d_k-d^Y_k\|^2\le2\|(H_{\mathcal B_k,k}-H_k)\bar\Delta_k\|^2+\tfrac{L_3^2}{2}u^2\|\bar\Delta_k\|^2\).
Now average over \(\mathbf B\): \(\bar\Delta_k\) depends on \(\mathcal B_0,\ldots,\mathcal B_{k-1}\) and on the noise, not on \(\mathcal B_k\), so \eqref{eq:action} gives \(\mathbb E\|(H_{\mathcal B_k,k}-H_k)\bar\Delta_k\|^2\le(S_H/b)\,\mathbb E\|\bar\Delta_k\|^2\), and
\[
  \mathbb E_{\mathbf B}\mathrm{KL}_{\mathbf B}\ \le\ \Bigl(\frac{S_H}{b}+\frac{L_3^2u^2}{4}\Bigr)
  \frac{1}{\tilde\sigma_n^2}\sum_{k<T}\mathbb E\|\bar\Delta_k\|^2 .
\]
For the moments, \(\bar\Delta_k=\mathrm{lin}_k+\sum_{j<k}A_{k,j}(\Xi_j-s\mathfrak r_j)\mathbf 1\{\|\bar\Delta_j\|<u\}\), where \(\mathrm{lin}_k:=-s\sum_{j<k}A_{k,j}(\xi_j+\zeta_j)\) and \(\Xi_j:=-s(H_{\mathcal B_j,j}-H_j)\bar\Delta_j\).
The summands of \(\mathrm{lin}_k\) are independent and centred, with \(\mathbb E\|\xi_j\|^2\le\chi S_g\) (Lemma~\ref{lem:action}) and \(\mathbb E\|\zeta_j\|^2=p\tilde\sigma_n^2\).
The \(\Xi_j\mathbf 1\{\cdot\}\) are martingale differences with \(\mathbb E\|\Xi_j\mathbf 1\{\cdot\}\|^2\le s^2(S_H/b)u^2\), and \(\|s\mathfrak r_j\|\le sL_3u^2/2\).
Cross terms vanish within \(\mathrm{lin}_k\) by independence and within the \(\Xi\)-sum by the martingale property.
Combining the three parts by \(\|a+b+c\|^2\le3(\|a\|^2+\|b\|^2+\|c\|^2)\) gives
\[
  \mathbb E\|\bar\Delta_k\|^2\le3\Bigl[e_T^2\,k\,s^2\Bigl(\chi S_g+p\tilde\sigma_n^2+\frac{S_Hu^2}{b}\Bigr)
  +\Bigl(\frac{e_T\,k\,s\,L_3u^2}{2}\Bigr)^2\Bigr],
\]
and summing over \(k<T\) with \(\sum_kk\le T^2/2\), \(\sum_kk^2\le T^3/3\) and \(\chi\le1/b\) gives \(\mathbb E_{\mathbf B}\mathrm{KL}_{\mathbf B}\le\mathcal Q(u)\).
By the data-processing, Pinsker and Jensen inequalities, \(\mathrm{(b)}\le\mathbb E_{\mathbf B}(\mathrm{KL}_{\mathbf B}/2)^{1/2} \le(\mathcal Q(u)/2)^{1/2}\).

\emph{Step 4: term~(c), the gradient sampling error.}
By Step~2, \(\mathcal L(Y_T)\) is the mixture over \(\mathbf B\) of \(\mathcal N_p(\mu_T+M(\mathbf B),\Sigma_{n,D})\), \(\mathbb EM=0\), and \(d_{\mathrm{TV}}(\mathcal N_p(\mu+a,\Sigma),\mathcal N_p(\mu,\Sigma))\le\tfrac12\|\Sigma^{-1/2}a\|\) by Pinsker's inequality, so
\[
  d_{\mathrm{TV}}\bigl(\mathcal L(Y_T),\mathcal N_p(\mu_T,\Sigma_{n,D})\bigr)
  \le\tfrac12\bigl\{\mathbb E\|\Sigma_{n,D}^{-1/2}M\|^2\bigr\}^{1/2}
  =\tfrac12\bigl\{\operatorname{tr}(\Sigma_{n,D}^{-1}\operatorname{Cov}M)\bigr\}^{1/2}.
\]
The \(\xi_k\) are independent with \(\operatorname{Cov}\xi_k\preceq\chi S_gI_p\), so \(\operatorname{Cov}M\preceq\chi S_g\,s^2\sum_k\Psi_{D,T,k+1}\Psi_{D,T,k+1}^\top=(\chi S_g/\tilde\sigma_n^2)\Sigma_{n,D}\), and the trace is at most \(p\chi S_g/\tilde\sigma_n^2\).
When \(sL_2<1\), also \(\operatorname{tr}(\Sigma_{n,D}^{-1}\operatorname{Cov}M)=s^2\sum_k\operatorname{tr}(\Psi_{D,T,k+1}^\top\Sigma_{n,D}^{-1}\Psi_{D,T,k+1}\operatorname{Cov}\xi_k) \le(e_T^2/\underline e_T^{\,2})\,\chi S_g/\tilde\sigma_n^2\), by \(\operatorname{tr}\operatorname{Cov}\xi_k\le\chi S_g\) and \eqref{eq:nd_sigma_bounds}.
Inserting the bounds on (a), (b) and (c) into \eqref{eq:nd_compare_split} completes the proof.
\end{proof}

\begin{proof}[Proof of Lemma~\ref{lem:nd_training}]
The hypotheses of Lemma~\ref{lem:nd_compare} hold for large \(n\) by Assumption~\ref{ass:nd_loss} and the margin argument above, with \(S_g\le(R-\dclip)^2\) and \(S_H\le L_2^2\), and \(u_0\) is bounded below and \(sL_2<1\).

(a) First, \(v_{\mathrm{loc}}\asymp n^{-2}+s_n/b_n\), so \(u_n^2/v_{\mathrm{loc}}\gtrsim\min\{n,\,q_n/s_n\}/\omega_n\), which is large compared with \(\log T_n\) by the choice of \(\omega_n\), and \(T_n\exp\{-c\,b_n/s_n\}\to0\) for every \(c>0\), because \(\log T_n=\log(t/s_n)+o(1)=o(b_n/s_n)\).
Such \(\omega_n\) exist because \(\log T_n/n\to0\) and \(s_n\log T_n\to0\).
Hence \(\pi_{\mathrm{loc}}(u_n)\to0\).
Second, the minibatch term tends to zero by \eqref{eq:nd_scales}.
Third, in \(\mathcal Q(u_n)\) the prefactor \(S_H/b_n+L_3^2u_n^2/4\) tends to zero, the first part of the bracket stays bounded because \(b_n\tilde\sigma_n^2=\sigma_n^2R^2/b_n\to\infty\), and \(T_nL_3^2u_n^4/\tilde\sigma_n^2\asymp L_3^2/(R^2\sigma_{\mathrm{cal}}^2\omega_n^2)\to0\).
Finally \(u_n\le u_0\) for large \(n\).

(b) Let \(D'\) arise from \(D\) by replacing a record \(x\) with \(\tilde x\).
On \(K\) clipping is inactive and \(\nabla\widehat\loss_{D'}-\nabla\widehat\loss_D=n^{-1}\{\nabla\ell(\cdot;\tilde x)-\nabla\ell(\cdot;x)\}\), so the mean value theorem gives \(\|\mu_{k+1,D'}-\mu_{k+1,D}\|\le(1+sL_2)\|\mu_{k,D'}-\mu_{k,D}\|+2s(R-\dclip)/n\), which sums to the first claim.
For the second, \(\|H_{D',k}-H_{D,k}\|\le\|\nabla^2\widehat\loss_{D'}(\mu_{k,D'})-\nabla^2\widehat\loss_{D'}(\mu_{k,D})\|+2L_2/n \le L_3\|\mu_{k,D'}-\mu_{k,D}\|+2L_2/n\le\delta_H\).

(c) A product of at most \(T\) factors \(I_p-sH\) with \(\|H\|\le L_2\) changes by at most \(sT\,e_T\,\delta_H\) when each factor changes by at most \(s\delta_H\), so \(\|\Psi_{D'}\Psi_{D'}^\top-\Psi_D\Psi_D^\top\|\le2e_T^2\,sT\,\delta_H\) for every propagator in \eqref{eq:sigma_main}.
Hence \(\|\Sigma_{D'}-\Sigma_D\|\le2e_T^2\,sT\,\delta_H\cdot Ts^2\tilde\sigma_n^2\), while \(\Sigma_D\succeq\underline e_T^{\,2}Ts^2\tilde\sigma_n^2I_r\) by \eqref{eq:nd_sigma_bounds}.

(d) Projection by \(V^\top\) does not increase total variation, so the bound of (a) for \(D^{(i)}\) also bounds the distance between \(\Pi^V_{D^{(i)}}\) and \(\mathcal N_r(\muDV_{D^{(i)}},\Sigma_{D^{(i)}})\).
For \(i=1\) the change from \(\Sigma_{D^{(1)}}\) to \(\Sigma_{D^{(0)}}\) costs \eqref{eq:cov_tv}, which is \(O(\sqrt r/n)\) by (c).

(e) Apply the first claim of Lemma~\ref{lem:nd_compare} with \(u=\min\{\epsilon,u_0\}\) fixed.
Then \(u^2/v_{\mathrm{loc}}\gtrsim\min\{n^2,b_n/s_n\}\), and \(\pi_{\mathrm{loc}}(u)\to0\) as in (a).
\end{proof}

\begin{proof}[Proof of Lemma~\ref{lem:nd_shift}]
Write \(\mu^{(i)}_k:=\mu_{k,D^{(i)}}\) and \(\delta_k:=\mu^{(1)}_k-\mu^{(0)}_k\).
As in Lemma~\ref{lem:nd_training}(b), \(\delta_{k+1}=(I_p-s\bar H_k)\delta_k-(s/n)g_k\), with the secant Hessian \(\bar H_k:=\int_0^1\nabla^2\widehat\loss_{D^{(1)}}(\mu^{(0)}_k+\varsigma\delta_k)\,\mathrm d\varsigma\) and \(g_k:=\nabla\ell(\mu^{(0)}_k;z)-\nabla\ell(\mu^{(0)}_k;x')\), \(\|g_k\|\le2(R-\dclip)\).
Since \(\delta_0=0\), \(\delta_T=-(s/n)\sum_{k<T}\bar\Psi_{k}g_k\) with \(\bar\Psi_k:=\prod_{j=k+1}^{T-1}(I_p-s\bar H_j)\).
By the argument of Lemma~\ref{lem:nd_training}(b), \(\|\bar H_k-H_{D^{(0)},k}\|\le L_3\|\delta_k\|/2+2L_2/n\le\delta_H\), so, with \(\Psi_k:=\Psi_{D^{(0)},T,k+1}\), \(\|\bar\Psi_k-\Psi_k\|\le sT\,e_T\,\delta_H\) as in Lemma~\ref{lem:nd_training}(c).

\emph{Upper bound.}
For \(w\in\mathbb R^p\), the Cauchy--Schwarz inequality gives \((w^\top\delta_T)^2\le4(R-\dclip)^2(s/n)^2\,T\sum_k\|\bar\Psi_k^\top w\|^2\), while \(w^\top\Sigma_{n,D^{(0)}}w=s^2\tilde\sigma_n^2\sum_k\|\Psi_k^\top w\|^2\).
Since \(\|\Psi_k^\top w\|\ge\underline e_T\|w\|\), \(\|\bar\Psi_k^\top w\|\le\|\Psi_k^\top w\|(1+sT\,e_T\delta_H/\underline e_T)\).
Hence, for \(w=Vw'\),
\[
  \frac{(w'^\top\Delta)^2}{w'^\top\Sigma w'}\le\frac{4(R-\dclip)^2\,T}{n^2\tilde\sigma_n^2}
  \Bigl(1+\frac{sT\,e_T\delta_H}{\underline e_T}\Bigr)^2,
\]
and \(n\tilde\sigma_n=\sigma_nR/q_n\).
Taking the supremum over \(w'\) gives the first display, and its limit follows from Assumption~\ref{ass:nd_tuning}(iv) and \(\delta_H=O(1/n)\).

\emph{Lower bound.}
\(\Delta=V^\top\delta_T=-(sT/n)V^\top T^{-1}\sum_k\bar\Psi_kg_k\), and replacing \(\bar\Psi_k\) by \(\Psi_k\) changes the norm of the average by at most \(2(R-\dclip)\,sT\,e_T\,\delta_H\), so \(\|\Delta\|\ge(sT/n)\{c_{\mathrm{sig}}-2(R-\dclip)sTe_T\delta_H\}\).
By \eqref{eq:nd_sigma_bounds}, \(\lambda_{\max}(\Sigma)\le e_T^2Ts^2\tilde\sigma_n^2\), and \(\sqrt T/(n\tilde\sigma_n)=q_n\sqrt{T_n}/(\sigma_nR)\).
\end{proof}

\begin{proof}[Proof of Lemma~\ref{lem:nd_transfer}]
Part (a) of Condition~\ref{cond:asy_inputs} holds because \(\lambda_{\max}(V^\top\Sigma_{n,D}V)\le e_T^2Ts^2\tilde\sigma_n^2\asymp n^{-2}\) by \eqref{eq:nd_sigma_bounds} and \eqref{eq:nd_scales}.
Together with \(j_-\lambda_{\max}(\Sigma)\le\tau_1\le j_+\lambda_{\max}(\Sigma)\) (Lemma~\ref{lem:asy_release}) and \(\lambda_{\max}(\Sigma)\ge\lambda_{\min}(\Sigma_{n,D^{(0)}})\ge\underline e_T^{\,2}Ts^2\tilde\sigma_n^2\), valid once \(sL_2<1\), this also gives the bounds on \(\tau_1\).
Part (b) is Lemma~\ref{lem:nd_training}(b), which bounds the path difference by \(2sT(R-\dclip)e_T/n\).
Part (c) is Lemma~\ref{lem:nd_training}(d)--(e), and part (d) is Assumption~\ref{ass:nd_tuning}(iv).
For part (e), the matrix Hoeffding step in the proof of Lemma~\ref{lem:asy_training} gives \(\varepsilon_H=o_{\mathbb P}(1)\), because \((\log T_n)/n_{H,n}\to0\).
The subsampled Hessians are averages of matrices of norm at most \(L_2\), so the argument of Lemma~\ref{lem:nd_training}(c), with \(\varepsilon_H\) in place of \(\delta_H\), gives \(\|\Sigma_D^{-1/2}\Sighat\Sigma_D^{-1/2}-I_r\|\le2e_T^2\,sT\,\varepsilon_H/\underline e_T^{\,2}\) for the released dataset \(D\), and Lemma~\ref{lem:nd_training}(c) with \((D^{(0)},D)\) gives \(\|\Sigma^{-1/2}\Sigma_D\Sigma^{-1/2}-I_r\|=O(n^{-1})\).
\end{proof}

\begin{proof}[Proof of Lemma~\ref{lem:nd_release}]
Fix \(C>0\) and a declared pair, and let \(\psi_*\), \(\Theta_*(m)\) and the kernels \(\mathcal K_m\) be those of Lemma~\ref{lem:asy_release}, which applies by Lemma~\ref{lem:nd_transfer}, and put \(\pi_i^{\mathrm{out}}(m):=\Pi_{D^{(i)}}(\Theta\setminus\Theta_*(m))\).
For \(m\in\mathcal I_n\) let \(\mathcal R_i\) be the law of the release under \(D^{(i)}\), that is, \(\int P^{(m)}_\theta\,\Pi_{D^{(i)}}(\mathrm d\theta)\), and \(G_i:=\mathcal N_r(\muDV_{D^{(i)}},\Sigma+\Gamma/m)\).
The two Gaussians have a common covariance and Mahalanobis distance \(d_m(\Delta)\).

\emph{Upper bound.}
By \eqref{eq:exp_release} and \eqref{eq:exp_support}, the distance in total variation between \(\mathcal R_i\) and \(\int\mathcal N_r(V^\top\theta,\Gamma/m)\mathcal K_m\,\Pi_{D^{(i)}}(\mathrm d\theta)\) is at most \(e_{\mathrm{rel}}(m)+\pi_i^{\mathrm{out}}(m)\).
The latter law is \((\Pi^V_{D^{(i)}}*\mathcal N_r(0,\Gamma/m))\mathcal K_m\), and by \eqref{eq:exp_train} it is within \(e_{\mathrm{tr},i}\) of \(G_i\mathcal K_m\), because convolution and Markov kernels do not increase total variation.
So \(d_{\mathrm{TV}}(\mathcal R_i,G_i\mathcal K_m)\le\varepsilon_i(m):= e_{\mathrm{tr},i}+e_{\mathrm{rel}}(m)+\pi_i^{\mathrm{out}}(m)\).
If \(\phi\) is a test with \(\mathbb E_{\mathcal R_0}\phi\le\alpha\), then \(z\mapsto\int\phi\,\mathrm d\mathcal K_m(z,\cdot)\) is a test of size at most \(\alpha+\varepsilon_0(m)\) for \(G_0\), so by the Neyman--Pearson lemma and Lemma~\ref{lem:asy_level}, \(\mathbb E_{\mathcal R_1}\phi\le B_{\alpha+\varepsilon_0(m)}(d_m(\Delta))+\varepsilon_1(m)\le B_\alpha(d_m(\Delta))+C_\alpha\varepsilon_0(m)+\varepsilon_1(m)\).

\emph{Lower bound.}
By Lemma~\ref{lem:asy_lae} there are Markov kernels \(\mathcal L'_m\) from \(\mathcal X^m\) to \(\mathbb R^r\), depending only on \((\psi_*,m,C)\), with \(\sup_{\|h\|\le C}d_{\mathrm{TV}}(Q^{\otimes m}_{\psi_*+h/\sqrt m}\mathcal L'_m,\mathcal N_r(h,J(\psi_*)^{-1}))\le \omega'_{\mathrm{rel}}(m)+1/m\).
Let \(\mathcal L_m(y,\cdot)\) be the law of \(\psi_*+W/\sqrt m\) with \(W\sim\mathcal L'_m(y,\cdot)\).
For \(\theta\in\Theta_*(m)\), \(P^{(m)}_\theta=Q^{\otimes m}_{\psi_*+h/\sqrt m}\) with \(h=\sqrt m(V^\top\theta-\psi_*)\), \(\|h\|\le C\), as in the proof of Lemma~\ref{lem:asy_release}, so \(d_{\mathrm{TV}}(P^{(m)}_\theta\mathcal L_m,\mathcal N_r(V^\top\theta,\Gamma/m))\le\omega'_{\mathrm{rel}}(m)+1/m\).
Mixing over \(\Pi_{D^{(i)}}\) and using \eqref{eq:exp_train} as above gives \(d_{\mathrm{TV}}(\mathcal R_i\mathcal L_m,G_i)\le\varepsilon'_i(m):= e_{\mathrm{tr},i}+\omega'_{\mathrm{rel}}(m)+1/m+\pi_i^{\mathrm{out}}(m)\).
Suppose \(\varepsilon'_0(m)\le\alpha/2\), let \(\phi_G\) be the Neyman--Pearson test of \(G_0\) against \(G_1\) at level \(\alpha-\varepsilon'_0(m)\), and put \(\phi(y):=\int\phi_G\,\mathrm d\mathcal L_m(y,\cdot)\).
Then \(\mathbb E_{\mathcal R_0}\phi\le\alpha\) and
\[
  \mathbb E_{\mathcal R_1}\phi\ \ge\ B_{\alpha-\varepsilon'_0(m)}(d_m(\Delta))-\varepsilon'_1(m)
  \ \ge\ B_\alpha(d_m(\Delta))-C_{\alpha/2}\,\varepsilon'_0(m)-\varepsilon'_1(m),
\]
by Lemma~\ref{lem:asy_level} at the level \(\alpha-\varepsilon'_0(m)\in[\alpha/2,\alpha)\), whose constant is at most \(C_{\alpha/2}\).

\emph{Uniformity.}
Uniformly over pairs and \(m\in\mathcal I_n\): \(e_{\mathrm{tr},i}\to0\) by Lemma~\ref{lem:nd_training}, \(e_{\mathrm{rel}}(m)\le\omega_{\mathrm{rel}}(m)+1/m\) and \(\omega'_{\mathrm{rel}}(m)+1/m\) tend to zero because \(\min\mathcal I_n\to\infty\), and \(\limsup\pi_i^{\mathrm{out}}(m)\le\omega(C)\) by Lemma~\ref{lem:asy_release}.
For \(C\) with \(\omega(C)<\alpha/4\), therefore, \(\varepsilon'_0(m)\le\alpha/2\) for large \(n\), and since \(C_\alpha\le C_{\alpha/2}\), the \(\limsup\) of the left-hand side of the first display is at most \((C_{\alpha/2}+1)\,\omega(C)\).
The left-hand side does not depend on \(C\), and \(\omega(C)\to0\) as \(C\to\infty\).

\emph{The bounds on \(d_m(\Delta)\).}
With \(x:=\Sigma^{-1/2}\Delta\), \(d_m(\Delta)^2=x^\top(I_r+\Sigma^{-1/2}\Gamma\Sigma^{-1/2}/m)^{-1}x\), and by \eqref{eq:spectrum_hat_main} the middle matrix has eigenvalues \(\eta_i(m)\le\eta_1(m)\), and Condition~\ref{cond:rad} gives \(\|x\|\le\nu\).
For the lower bound, \(\Gamma\preceq j_-^{-1}I_r\) and, for \(m\in\mathcal I_n\), \(1/m\le\tau_1/\kappa_{\mathrm{lo}}\le j_+\lambda_{\max}(\Sigma)/\kappa_{\mathrm{lo}}\), so \(\Sigma+\Gamma/m\preceq\lambda_{\max}(\Sigma)\{1+j_+/(j_-\kappa_{\mathrm{lo}})\}I_r\).
\end{proof}

\begin{proof}[Proof of Theorem~\ref{thm:asy_nd}]
\emph{Part (i).}
This is Lemma~\ref{lem:nd_release}.
Moreover, \(\nu\to\nu_\infty\) by Lemmas~\ref{lem:nd_transfer} and~\ref{lem:asy_release}, and the inequality holds because \(B_\alpha\) is increasing.

\emph{Part (ii).}
Let \(\kappa_*\) and \(d_{\mathrm{lo}}\) be as in \eqref{eq:nd_dlo}.
In case (ii) of Theorem~\ref{thm:asy_index}, \(\kappa_*=10^{-1/g_{\mathrm{dec}}}c_\infty/4\) with \(c_\infty\) as in its proof.
In case (ii) the proof of Theorem~\ref{thm:asy_index}, with the replacements of part (iii), gives \(\mathbb P(\widehat m_n\tau_1\ge2\kappa_*)\to1\).
In case (i), \(\widehat m_n\) is eventually the top of the grid, since \(\accRadius<d_\beta\) eventually, and \(m_{\max,n}\tau_1\to\infty\).
Let \(m_n:=\lceil\kappa_*/\tau_1\rceil\).
Since \(\tau_1\to0\), \(m_n\tau_1\in[\kappa_*,2\kappa_*]\) for large \(n\), so \(m_n\in\mathcal I_n\) with \((\kappa_{\mathrm{lo}},\kappa_{\mathrm{hi}})=(\kappa_*,2\kappa_*)\), and \(m_n\le\widehat m_n\) with probability tending to one.
The true optimal disclosure power is nondecreasing in \(m\) (Proposition~\ref{prop:monotone_closure}), so on that event Lemmas~\ref{lem:nd_release} and~\ref{lem:nd_shift} give
\[
  \mathrm{ODP}_\alpha(\widehat m_n,\mathcal M_{\sigma_n})\ \ge\ \mathrm{ODP}_\alpha(m_n,\mathcal M_{\sigma_n})
  \ \ge\ B_\alpha\bigl(d_{m_n}(\Delta)\bigr)-o(1)\ \ge\ B_\alpha(d_{\mathrm{lo}})-o(1)
\]
uniformly over the declared pairs with \(c_{\mathrm{sig}}\ge c_0\), because \(B_\alpha\) is increasing and continuous.

\emph{Part (iii).}
The proof of Theorem~\ref{thm:asy_index} applies with three replacements.
Lemma~\ref{lem:asy_training} is replaced by Lemma~\ref{lem:nd_training}, which supplies \(e_{\mathrm{tr},i}\to0\), the concentration of the trained parameter (hence \(\pi_i^{\mathcal U}\to0\) by Assumption~\ref{ass:asy_release}(ii)) and the path-difference bound.
Condition~\ref{cond:asy_inputs} holds by Lemma~\ref{lem:nd_transfer}, so Lemmas~\ref{lem:asy_release} and~\ref{lem:asy_plugin} apply and \(\nu\to\nu_\infty\).
In case (ii), the lower bound \(\tauhat_1\ge(1-o_{\mathbb P}(1))j_-s^2\tilde\sigma_n^2\) is replaced by \(\tauhat_1\ge(1-o_{\mathbb P}(1))j_-\underline e_T^{\,2}Ts^2\tilde\sigma_n^2\asymp n^{-2}\) (Lemma~\ref{lem:nd_transfer}), so \(m_{\max,n}\tauhat_1\to\infty\) by Assumption~\ref{ass:nd_tuning}(vi).
Proposition~\ref{prop:asy_reduction}, Lemma~\ref{lem:asy_radius_gap}, Lemma~\ref{lem:asy_post}, Theorem~\ref{thm:power} and Corollary~\ref{cor:radius_rdp_finite} are finite-sample statements and are used unchanged.
\end{proof}

\begin{proof}[Proof of Corollary~\ref{cor:public_capacity}]
Lemma~\ref{lem:nd_training}(b) gives \(\|\Delta\|\le K_\Delta/n\) eventually, uniformly over the declared pairs.
Since \(\Gamma\succeq I/j_+\), the Gaussian squared distance at size \(m\) is at most \(m j_+K_\Delta^2/n^2\).
The displayed public size therefore has Gaussian distance at most \(d_\beta/2\).
The uniform order \(\tau_1\asymp n^{-2}\) places that size in the information window of Theorem~\ref{thm:asy_nd}(i), giving a strict margin \(B_\alpha(d_\beta/2)<\beta\).
The upper bound on capacity follows from Remark~\ref{rem:nd_necessary}.

For the sharper comparison let \(H_n(x)=\sup_{\mathrm{pairs}}d_{xn^2}^2(\Delta)\).
For each pair the squared distance equals \(\sum_i a_i xz_i/(1+xz_i)\) for \(a_i\ge0\) and \(z_i=n^2\tau_i\) uniformly bounded above and below by positive constants.
On any fixed compact interval in \((0,\infty)\), the derivative of the logarithm of a positive such sum with respect to \(\log x\) lies between \(1/(1+x\max_i z_i)\) and \(1\).
Integrating these inequalities gives the same ratio bounds for \(H_n\), by taking suprema.
The uniform small-size bound above and the strict margin for the strong pair used in Remark~\ref{rem:nd_necessary} put its unique crossing \(x_n\) in a fixed compact interval in \((0,\infty)\).
For any fixed \(\epsilon\in(0,1)\), the ratio bounds give strict uniform margins at \((1-\epsilon)x_n\) and \((1+\epsilon)x_n\).
Rounding to integer sizes preserves the margins by the same ratio bounds.
Part (i) transfers both margins to the true power curve, and monotonicity brackets \(m^\star\) between the corresponding integer sizes.
Letting \(\epsilon\downarrow0\) gives the result.
\end{proof}

\begin{proof}[Proof of Remark~\ref{rem:nd_necessary}]
Fix \(\kappa_\dagger>j_+/\{j_-(d_{\mathrm{sig}}^2/d_\beta^2-1)\}\), so that \(d_\dagger:=(1+j_+/(j_-\kappa_\dagger))^{-1/2}d_{\mathrm{sig}}>d_\beta\), and put \(C_\dagger:=2\kappa_\dagger e^{2tL_2}/(j_-t^2R^2\sigma_{\mathrm{cal}}^2)\).
By Lemma~\ref{lem:nd_transfer} and \eqref{eq:nd_scales}, \(\tau_1\ge j_-\underline e_T^{\,2}Ts^2\tilde\sigma_n^2=(1+o(1))\,j_-e^{-2tL_2}t^2R^2\sigma_{\mathrm{cal}}^2/n^2\) uniformly over the pairs, so for large \(n\) every \(m\ge C_\dagger n^2\) has \(m\tau_1\ge\kappa_\dagger\).
Fix a declared pair with \(c_{\mathrm{sig}}\ge c_0\) and put \(m_n:=\lceil\kappa_\dagger/\tau_1\rceil\), so \(m_n\le m\).
Since \(\tau_1\to0\), \(m_n\tau_1\in[\kappa_\dagger,2\kappa_\dagger]\) for large \(n\), and \(m_n\in\mathcal I_n\) with \((\kappa_{\mathrm{lo}},\kappa_{\mathrm{hi}})=(\kappa_\dagger,2\kappa_\dagger)\).
Lemma~\ref{lem:nd_release} and the lower bound of Lemma~\ref{lem:nd_shift}, which is \(d_{\mathrm{sig}}+o(1)\) uniformly over the pairs with \(c_{\mathrm{sig}}\ge c_0\), give
\[
  \mathrm{ODP}_\alpha(m_n,\mathcal M_{\sigma_n})
  \ \ge\ B_\alpha\Bigl\{\Bigl(1+\frac{j_+}{j_-\kappa_\dagger}\Bigr)^{-1/2}\frac{\|\Delta\|_2}{\lambda_{\max}(\Sigma)^{1/2}}\Bigr\}-o(1)
  \ \ge\ B_\alpha(d_\dagger)-o(1),
\]
uniformly over these pairs, because \(B_\alpha\) is increasing and continuous.
By Proposition~\ref{prop:monotone_closure}, \(\mathrm{ODP}_\alpha(m,\mathcal M_{\sigma_n})\ge \mathrm{ODP}_\alpha(m_n,\mathcal M_{\sigma_n})\), and \(B_\alpha(d_\dagger)>B_\alpha(d_\beta)=\beta\), which proves the first claim.

If such a pair exists, the radius \(\nu\) of Corollary~\ref{cor:radius_rdp_finite} satisfies Condition~\ref{cond:rad} for large \(n\), so \(\nu\ge\|\Sigma^{-1/2}\Delta\|_2\ge\|\Delta\|_2/\lambda_{\max}(\Sigma)^{1/2}\ge d_{\mathrm{sig}}-o(1)\).
Since \(\nu\to\nu_\infty\) by Lemmas~\ref{lem:nd_transfer} and~\ref{lem:asy_release}, \(\nu_\infty\ge d_{\mathrm{sig}}>d_\beta\).
In this case the proof of Theorem~\ref{thm:asy_index}, case (ii), with the replacements of part (iii) of the proof of Theorem~\ref{thm:asy_nd}, gives \(\mathbb P(\widehat m_n\in\mathcal I_n)\to1\) with \(\kappa_{\mathrm{lo}}=10^{-1/g_{\mathrm{dec}}}c_\infty/2\) and \(\kappa_{\mathrm{hi}}=2c_\infty\), and \(\tau_1\asymp n^{-2}\) by Lemma~\ref{lem:nd_transfer}.
Hence \(\widehat m_n\asymp n^2\) with probability tending to one.
\end{proof}

\subsubsection{Proof of Theorem~\ref{thm:asy_index}}\label{app:proof_thm1}

We first prove the theorem for a declared pair and then deduce it under worst-case and random replacement.

\begin{proof}[Proof of Theorem~\ref{thm:asy_index} for a declared pair]
\emph{Vanishing leakage.}
For every declared pair, \(\|\Delta\|\le2s(R-\dclip)/\{n(1-\rho)\}\) by the proof of Lemma~\ref{lem:pair_path_hessian}, as noted in the proof of Lemma~\ref{lem:asy_training}, and \(\Sigma\succeq s^2\tilde\sigma_n^2I_r\) because the last summand of \eqref{eq:sigma_main} is \(s^2\tilde\sigma_n^2I_p\) and \(V^\top V=I_r\).
Hence
\[
  \|\Sigma^{-1/2}\Delta\|_2\ \le\ \frac{2q_n(R-\dclip)}{(1-\rho)\,R\,\sigma_n}\ \to\ 0 .
\]
This is a valid radius for Condition~\ref{cond:rad}, so Lemma~\ref{lem:asy_post}, with \(e_{\mathrm{tr},i}\to0\) and \(\pi_i^{\mathcal U}\to0\), gives \(\sup_{m\ge1}\mathrm{ODP}_\alpha(m,\mathcal M_{\sigma_n})\to\alpha\) uniformly over pairs, where the two errors vanish by Lemma~\ref{lem:asy_training} and Assumption~\ref{ass:asy_release}(ii), as in case (i) below.
The limit is \(\alpha\) because \(B_a(d)\to\alpha\) as \(a\to\alpha\) and \(d\to0\), and \(\mathrm{ODP}_\alpha\ge\alpha\) always.
As \(\alpha<\beta\), \(\mathrm{ODP}_\alpha(\widehat m_n,\mathcal M_{\sigma_n})\le\beta\) for all sufficiently large \(n\), uniformly over pairs.

\emph{The estimate in case (i).}
Here \(\accRadius\to\nu_\infty<d_\beta\), so \(\accRadius\le d_\beta\) for all sufficiently large \(n\).
Then \(\etahat_1\le1\) gives \(\bhat_\sigma(m)\le B_\alpha(\accRadius)\le\beta\) for every grid point, so every grid point qualifies in \eqref{eq:mhat_main} and \(\widehat m_n=m_{\max,n}\).

The two paragraphs below bound the power through the envelope of the index instead of the vanishing radius.
The second also locates \(\widehat m_n\) in case (ii), and the proof of Theorem~\ref{thm:asy_nd} reuses both.

\emph{Case (i): \(\nu_\infty<d_\beta\).}
By Lemma~\ref{lem:asy_post} with the radius \(\nu\) of Corollary~\ref{cor:radius_rdp_finite}, Lemma~\ref{lem:asy_level} and the \(d\)-Lipschitz bound \(\partial_dB_a(d)\le1/\sqrt{2\pi}\), for every \(m\ge1\),
\[
  \mathrm{ODP}_\alpha(m,\mathcal M_{\sigma_n})\le B_\alpha(\nu_\infty)+C_\alpha(e_{\mathrm{tr},0}+\pi_0^{\mathcal U})
  +e_{\mathrm{tr},1}+\pi_1^{\mathcal U}+|\nu-\nu_\infty|/\sqrt{2\pi}.
\]
Here \(e_{\mathrm{tr},i}\to0\) by Lemma~\ref{lem:asy_training}, \(\pi_i^{\mathcal U}\to0\) by the same lemma and Assumption~\ref{ass:asy_release}(ii), and \(\nu-\nu_\infty=\Delta_\nu+(\accRadius-\nu_\infty)\to0\) by Lemma~\ref{lem:asy_radius_gap} and Assumption~\ref{ass:asy_tuning}(iv), as in the proof of Lemma~\ref{lem:asy_release}.
The right-hand side does not depend on \(m\) and converges to \(B_\alpha(\nu_\infty)<B_\alpha(d_\beta)=\beta\).

\emph{Case (ii): \(\nu_\infty>d_\beta\).}
Condition~\ref{cond:asy_inputs} holds by Lemma~\ref{lem:asy_training}.
\emph{Location of \(\widehat m_n\).}
In the baseline branch \(\bhat_\sigma(m)=B_\alpha(\accRadius\sqrt{\eta(m;\tauhat_1)})\) is nondecreasing in \(m\), so \(\widehat m_n\) is the largest grid point with \(m\tauhat_1\le c_n/(1-c_n)\), where \(c_n:=d_\beta^2/\accRadius^2\to c:=d_\beta^2/\nu_\infty^2\in(0,1)\).
By Lemma~\ref{lem:asy_plugin}, \(\tauhat_1\ge(1-o_{\mathbb P}(1))j_-s^2\tilde\sigma_n^2\), since \(\tau_1\ge j_-\lambda_{\max}(\Sigma)\ge j_-s^2\tilde\sigma_n^2\) by the proof of Lemma~\ref{lem:asy_release} and \eqref{eq:sigma_main}.
Hence \(m_{\max,n}\tauhat_1\to\infty\) by Assumption~\ref{ass:asy_tuning}(vi), while \(\tauhat_1\to0\) puts the boundary above the bottom grid point \(1\).
Therefore the boundary lies inside the grid with probability tending to one.
The grid ratio is at most \(10^{1/g_{\mathrm{dec}}}(1+o(1))\), so \(\widehat m_n\tauhat_1\in[10^{-1/g_{\mathrm{dec}}}c_\infty(1-o_{\mathbb P}(1)),\,c_\infty(1+o_{\mathbb P}(1))]\) with \(c_\infty:=c/(1-c)\).
By Lemma~\ref{lem:asy_plugin} the same holds for \(\widehat m_n\tau_1\), uniformly over pairs.
Thus, with \(\kappa_{\mathrm{lo}}:=10^{-1/g_{\mathrm{dec}}}c_\infty/2\) and \(\kappa_{\mathrm{hi}}:=2c_\infty\), \(\mathbb P(\widehat m_n\in \mathcal I_n)\to1\), and \(\widehat m_n\to\infty\) because \(\min \mathcal I_n\to\infty\).

\emph{The remainder.}
For \(m\in \mathcal I_n\), Condition~\ref{cond:exp} holds by Lemma~\ref{lem:asy_release}, \eqref{eq:exp_train} by Lemma~\ref{lem:asy_training}, and Condition~\ref{cond:rad} by Corollary~\ref{cor:radius_rdp_finite}, so Theorem~\ref{thm:power}, in the form \eqref{eq:power_beta_hat}, gives \(\mathrm{ODP}_\alpha(m,\mathcal M_{\sigma_n})\le\bhat_\sigma(m)+\esig(m)\) for each such \(m\).
On \(\{\widehat m_n\in \mathcal I_n\}\), Proposition~\ref{prop:asy_reduction} gives
\[
  \esig(\widehat m_n)\le(C_\alpha+1)\Bigl\{\max_ie_{\mathrm{tr},i}+\sup_{m\in \mathcal I_n}e_{\mathrm{rel}}(m)
  +\max_i\sup_{m\in \mathcal I_n}\pi_i^{\mathrm{out}}(m)\Bigr\}
  +\frac{\Delta_\nu+c_\eta\accRadius|\log(\tauhat_1/\tau_1)|}{\sqrt{2\pi}} .
\]
By Lemmas~\ref{lem:asy_training}, \ref{lem:asy_release}, \ref{lem:asy_radius_gap} and~\ref{lem:asy_plugin}, the \(\limsup\) of the right-hand side is at most \((C_\alpha+1)\omega(C)\) in probability, for every fixed \(C\).
Letting \(C=C_n\to\infty\) slowly enough gives \(\esig(\widehat m_n)=o_{\mathbb P}(1)\).
Since \(\bhat_\sigma(\widehat m_n)\le\beta\) by the definition of \(\widehat m_n\), \(\mathrm{ODP}_\alpha(\widehat m_n,\mathcal M_{\sigma_n})\le\beta+o_{\mathbb P}(1)\).
\end{proof}

\begin{proof}[Proof of Theorem~\ref{thm:asy_index} under worst-case and random replacement]
Fix \(n\), a release size \(m\ge1\) and a target \(z\in\mathcal X_*\).
Write \(P_{x'}\) and \(Q_z\) for the laws of the release of size \(m\) by \(\mathcal M_{\sigma_n}\) under \(D_{n-1}\cup\{x'\}\) and \(D_{n-1}\cup\{z\}\), and \(\bar\pi_n(m)\) for the supremum of \(\mathrm{ODP}_\alpha(m,\mathcal M_{\sigma_n})\) over the declared pairs.
We show that
 \begin{equation}\label{eq:wc_rr_reduction}
  \mathrm{ODP}^{\mathrm{cn}}_\alpha(m,\mathcal M_{\sigma_n};z)\le\bar\pi_n(m),
  \qquad
  \mathrm{ODP}^{\mathrm{rr}}_\alpha(m,\mathcal M_{\sigma_n};z)\le\bar\pi_n(m).
\end{equation}
The conclusions of the theorem for a declared pair hold uniformly over the pairs, so they hold for \(\bar\pi_n\) in place of \(\mathrm{ODP}_\alpha\).
Applying \eqref{eq:wc_rr_reduction} at every \(m\ge1\) gives the upper bounds for the other two formulations, uniformly over \(z\).
The lower bound \(\alpha\) holds in every formulation, because the constant test \(\phi\equiv\alpha\) has size and power \(\alpha\).
The statements about \(\widehat m_n\) do not involve the formulation.

We argue as in the proofs of Corollaries~\ref{cor:base_composite} and~\ref{cor:base_mixture}, with \(\bar\pi_n(m)\) in place of \(\mathcal F_m(\alpha;\bar d_{\mathrm{base}}(m))\).
A test \(\phi\) of level \(\alpha\) under composite-null replacement satisfies \(\mathbb E_{P_{x'}}\phi\le\alpha\) for every \(x'\in\mathcal X_*\setminus\{z\}\), and one of level \(\alpha\) under random replacement satisfies it for some \(x'\in\mathcal X_*\).
If \(x'\ne z\), then \(\mathbb E_{Q_z}\phi\le\mathrm{ODP}_\alpha(P_{x'},Q_z)\le\bar\pi_n(m)\).
If \(x'=z\), then \(\mathbb E_{Q_z}\phi\le\alpha\le\bar\pi_n(m)\), since \(\mathrm{ODP}_\alpha\ge\alpha\).
Taking the supremum over \(\phi\) gives \eqref{eq:wc_rr_reduction}.
\end{proof}

\subsection{Fidelity}\label{app:proofs_fid}

\subsubsection{Proof of Theorem~\ref{thm:main_fidelity} and downstream tasks}\label{app:proofs_fid_release}

\begin{proof}[Proof of Proposition~\ref{prop:w1_mc}]
Conditional on \(\widehat\theta_\sigma\), \(\widetilde X_1,\dots,\widetilde X_m\) are i.i.d.\ \(P_{\widehat\theta_\sigma}\), supported in a fixed compact \(K\subset\mathbb{R}^{d_x}\).
For \(d_x\ge3\), \citet[Theorem~1]{fournier2015rate} with \(p=1\) and \(q=2\) gives
\[
  \E\!\left[W_1\!\bigl(P_{\widehat\theta_\sigma},\widehat P_m\bigr)\,\middle|\,\widehat\theta_\sigma\right]\le C_K\,m^{-1/d_x},
\]
with \(C_K\) depending only on \(K\) and \(d_x\), because the second moment of \(P_{\widehat\theta_\sigma}\) is at most \(\sup_{x\in K}\|x\|_2^2\) and \(m^{-1/2}\le m^{-1/d_x}\).
Markov's inequality conditionally on \(\widehat\theta_\sigma\), followed by taking expectations, gives \(\PP\{W_1(P_{\widehat\theta_\sigma},\widehat P_m)>M\,m^{-1/d_x}\}\le C_K/M\) for every \(M>0\).
\end{proof}

\begin{proof}[Proof of Proposition~\ref{prop:risk_transfer}]
Fix \(\varphi\in\taskclass\) and write \(R_P(\varphi):=\mathbb{E}_{Z\sim P}[\ell(\varphi;Z)]\), which is finite since \(|\ell(\varphi;z)|\le|\ell(\varphi;0)|+C\|z\|_2\).
For every coupling \(\pi\in\Pi(P,Q)\), Assumption~\ref{ass:lip} gives \(|R_P(\varphi)-R_Q(\varphi)|=|\mathbb{E}_{\pi}[\ell(\varphi;Z)-\ell(\varphi;\widetilde Z)]|\le C\,\mathbb{E}_{\pi}\|Z-\widetilde Z\|_2\), and the infimum over \(\pi\) gives \(|R_P(\varphi)-R_Q(\varphi)|\le C\,W_1(P,Q)\).
Hence \(\inf_{\varphi'}R_P(\varphi')\le R_Q(\varphi)+C\,W_1(P,Q)\) for every \(\varphi\in\taskclass\), so \(\inf_\varphi R_P(\varphi)\le\inf_\varphi R_Q(\varphi)+C\,W_1(P,Q)\).
Exchanging \(P\) and \(Q\) gives simultaneous finiteness and, for finite optimal risks, \eqref{eq:risk_transfer}.
\end{proof}

\begin{proof}[Proof of Theorem~\ref{thm:main_fidelity}]
Work on the event of Assumption~\ref{ass:fid_path}(i), write \(D:=D_n\) and \(\mu_k:=\mu_{k,D}\), and let \(\widehat\theta_D:=\arg\min_{\theta\in K}\widehat\loss_D(\theta)\), which is unique because \(\widehat\loss_D\) is \(h_-\)-strongly convex on the ball \(K\) (Condition~\ref{cond:train_gaussian}(ii)).

\emph{Step 1: the empirical minimizer.}
The optimality condition \(\langle\nabla\widehat\loss_D(\widehat\theta_D),\theta_\star-\widehat\theta_D\rangle\ge0\) over the convex set \(K\), \(h_-\)-strong convexity and the Cauchy--Schwarz inequality give \(\|\widehat\theta_D-\theta_\star\|\le\|\nabla\widehat\loss_D(\theta_\star)\|/h_-\).
Since \(\nabla\widehat\loss_D(\theta_\star)=n^{-1}\sum_{i\le n}\nabla_\theta\ell(\theta_\star;X_i)\) is a mean of independent centered vectors, \(\mathbb E\|\nabla\widehat\loss_D(\theta_\star)\|^2=G_\star^2/n\), so \(\|\widehat\theta_D-\theta_\star\|=\mathcal O_{\mathbb P}(n^{-1/2})\).
In particular \(\|\widehat\theta_D-\theta_\star\|<r_\star\) with probability tending to one, and then \(\widehat\theta_D\) is an interior point of \(K\) and \(\nabla\widehat\loss_D(\widehat\theta_D)=0\).

\emph{Step 2: the reference path.}
For \(k<T_n\), \(\mu_k\in K\), and \(\bar H_k:=\int_0^1\nabla^2\widehat\loss_D(\widehat\theta_D+u(\mu_k-\widehat\theta_D))\,du\) satisfies \(h_-I_p\preceq\bar H_k\preceq h_+I_p\), because the segment lies in \(K\).
By \eqref{eq:refpath_main} and \(\nabla\widehat\loss_D(\widehat\theta_D)=0\),
\[
  \mu_{k+1}-\widehat\theta_D=(I_p-s\bar H_k)(\mu_k-\widehat\theta_D),
  \qquad\text{hence}\qquad
  \|\mu_{T_n}-\widehat\theta_D\|\le\rho^{T_n}\|\theta_0-\widehat\theta_D\|\le r_K\rho^{T_n}.
\]

\emph{Step 3: the noise.}
The proof of Lemma~\ref{lem:asy_exit} uses only parts (i), (ii) and (iv) of Condition~\ref{cond:train_gaussian}, the first two on \(K\), and the margin \(\kappa_K\).
Hence, for \(u\in(0,u_0]\) with \(u_0=\min\{\kappa_K,(1-\rho)/(4sL_3)\}\) and \(v_M^2=s^2\{\tilde\sigma_n^2+4(R-\dclip)^2/b_n\}/(1-\rho^2)\),
\[
  \PP\bigl(\|\widehat\theta_\sigma-\mu_{T_n}\|\ge u\mid D\bigr)
  \le5^p(T_n+1)\Bigl[\exp\Bigl\{-\frac{u^2}{32v_M^2}\Bigr\}+\exp\Bigl\{-\frac{(1-\rho^2)b_n}{512\,s^2L_2^2}\Bigr\}\Bigr].
\]
Take \(u_n:=v_M\{32(p\log5+\log(T_n+1)+t')\}^{1/2}\) with \(t'>0\) fixed, which makes the first term \(e^{-t'}\).
In both regimes \(\sigma_n^2/b_n\to\infty\), so \(R^2/b_n=\tilde\sigma_n^2b_n/\sigma_n^2=o(\tilde\sigma_n^2)\) and \(u_n^2=\mathcal O(s^2\tilde\sigma_n^2\{p+\log T_n\}/(1-\rho^2))\).
Under Assumption~\ref{ass:asy_tuning}, \(u_n\to0\) and the second term tends to zero by the last statement of Lemma~\ref{lem:asy_exit}.
Under Assumption~\ref{ass:nd_tuning}, \(\rho=1-s_nh_-\) and \(1-\rho^2\ge s_nh_-\) for large \(n\), and \(s_n\tilde\sigma_n^2=\mathcal O(n^{-2})\) because \(\sigma_n^2\sim \sigma_{\mathrm{cal}}^2 T_nq^2\) and \(s_nT_n\to t\).
Hence \(u_n^2=\mathcal O(n^{-2}\log T_n)\to0\) by part (v), \(u_0=\min\{\kappa_K,h_-/(4L_3)\}\) does not depend on \(n\), and the second term is at most \(5^p(T_n+1)\exp\{-h_-b_n/(512\,s_nL_2^2)\}\to0\), since \(b_n/s_n\ge b_nT_n/(2t)\) eventually.
Therefore, in both regimes,
\[
  \|\widehat\theta_\sigma-\mu_{T_n}\|=\mathcal O_{\mathbb P}\Bigl(s\tilde\sigma_n\Bigl\{\frac{p+\log T_n}{1-\rho^2}\Bigr\}^{1/2}\Bigr),
\]
and \(\widehat\theta_\sigma\in K\) with probability tending to one, because \(u_n\le u_0\le\kappa_K\) eventually.

\emph{Conclusion.}
On these events, the triangle inequality \(\|\widehat\theta_\sigma-\theta_\star\|\le\|\widehat\theta_\sigma-\mu_{T_n}\|+r_K\rho^{T_n}+\|\widehat\theta_D-\theta_\star\|\) gives the first line of the theorem.
Since \(\widehat\theta_\sigma\in K\), \(\nabla\loss(\theta_\star)=0\), \(\loss^*=0\) and \(\nabla\loss\) is \(\Lsm\)-Lipschitz on the ball \(K\), Assumption~\ref{ass:fid_path}(ii) gives
\[
  W_1(P_0,P_{\widehat\theta_\sigma})\le C_W\loss(\widehat\theta_\sigma)^{1/2}
  \le C_W\Bigl(\frac{\Lsm}{2}\Bigr)^{1/2}\|\widehat\theta_\sigma-\theta_\star\| ,
\]
the second line.
Given \(\widehat\theta_\sigma\), the release is \(m\) i.i.d.\ draws from \(P_{\widehat\theta_\sigma}\), so the proof of Proposition~\ref{prop:w1_mc} gives \(\PP\{W_1(P_{\widehat\theta_\sigma},\widehat P_m)>Mm^{-1/d_x}\}\le C/M+\PP(\widehat\theta_\sigma\notin K)\), and the triangle inequality gives the bound for \(\widehat P_m\).
The downstream claim is Theorem~\ref{thm:downstream_gap} with \(S=K\).
\end{proof}

\begin{proof}[Proof of Theorem~\ref{thm:downstream_gap}]
Write \(R_P(\varphi):=\mathbb{E}_{Z\sim P}[\ell(\varphi;Z)]\), \(R^*(P):=\inf_{\varphi\in\taskclass}R_P(\varphi)\) and \(\widehat\varphi:=\widehat\varphi(\widetilde D_m)\).
Then
\[
R_{P_0}(\widehat\varphi)-R^*(P_0)
=\underbrace{R_{P_0}(\widehat\varphi)-R_{P_{\widehat\theta_\sigma}}(\widehat\varphi)}_{\mathrm{(I)}}
+\underbrace{R_{P_{\widehat\theta_\sigma}}(\widehat\varphi)-R^*(P_{\widehat\theta_\sigma})}_{\mathrm{(II)}}
+\underbrace{R^*(P_{\widehat\theta_\sigma})-R^*(P_0)}_{\mathrm{(III)}}.
\]
By Proposition~\ref{prop:risk_transfer}, \(|\mathrm{(I)}|+|\mathrm{(III)}|\le2C\,W_1(P_0,P_{\widehat\theta_\sigma})\), with \(C=\sup_{\varphi\in\taskclass}C_\varphi\).
Conditional on \(\widehat\theta_\sigma\), \(\widetilde D_m\) is i.i.d.\ \(P_{\widehat\theta_\sigma}\), so the uniformity in the definition of \(\taskerror{m}\), applied conditionally on \(\widehat\theta_\sigma\) on the event \(\{\widehat\theta_\sigma\in S\}\), and \(\PP(\widehat\theta_\sigma\notin S)\to0\) give \(\PP\{\mathrm{(II)}>C_{\delta_{\mathrm{task}}}\taskerror{m}\}\le\delta_{\mathrm{task}}+\PP(\widehat\theta_\sigma\notin S)=\delta_{\mathrm{task}}+o(1)\), that is, \(\mathrm{(II)}=\mathcal{O}_p(\taskerror{m})\).
Under the conditions of Theorem~\ref{thm:main_fidelity}, \(\PP(\widehat\theta_\sigma\in K)\to1\) and \(W_1(P_0,P_{\widehat\theta_\sigma})=\mathcal O_p(r_n(\sigma))\) by its proof.
\end{proof}

\subsubsection{Fidelity and the fixed-size power curve}\label{app:proofs_further}

\begin{proof}[Proof of Corollary~\ref{cor:joint_regime}]
Let \(\mathfrak B_n\) be the set of backgrounds that satisfy Assumptions~\ref{ass:asy_loss} and~\ref{ass:asy_release}(ii) with the constants of hypothesis (a), so \(\mathbb P(D_{n-1}\in\mathfrak B_n)\to1\).
Along every sequence in \(\mathfrak B_n\), Theorem~\ref{thm:asy_index} and the lemmas of Appendix~\ref{app:asymptotic} hold, uniformly over \(X_n\in\mathcal X_*\).
If \(\mathbb P(E_n\mid D_{n-1})\to0\) along every such sequence, then \(s_n:=\sup_{D_{n-1}\in\mathfrak B_n}\mathbb P(E_n\mid D_{n-1})\to0\) (otherwise a subsequence with \(s_n\ge\epsilon\), completed by arbitrary elements of \(\mathfrak B_n\), contradicts the hypothesis), and \(\mathbb P(E_n)\le\mathbb P(D_{n-1}\notin\mathfrak B_n)+s_n\to0\).
Each claim below is of this form.

\emph{Part (i).}
With \(E_n=\{\sup_{\mathrm{pairs}}\mathrm{ODP}_\alpha(\widehat m_n,\mathcal M_{\sigma_n})>\beta+\epsilon\}\), Theorem~\ref{thm:asy_index} gives the second inequality, and the first follows from \(m_{\mathrm{rel},n}\le\widehat m_n\) and Proposition~\ref{prop:monotone_closure}.

\emph{Part (ii).}
Under (a), parts (i) and (iii) of Assumption~\ref{ass:fid_path} hold for \(D_n\), so Theorem~\ref{thm:main_fidelity} gives \(W_1(P_0,P_{\widehat\theta_\sigma})=\mathcal O_{\mathbb P}(r_n(\sigma_n))\) and \(\mathbb P(\widehat\theta_\sigma\in K)\to1\).
Given \((\widehat\theta_\sigma,\widehat m_n)\), the release is \(m_{\mathrm{rel},n}\) i.i.d.\ draws from \(P_{\widehat\theta_\sigma}\), so hypothesis (c) and the proof of Proposition~\ref{prop:w1_mc} give \(\mathbb P\{W_1(P_{\widehat\theta_\sigma},\widehat P_{\mathrm{rel}})>M\,m_{\mathrm{rel},n}^{-1/d_x}\}\le C/M+\mathbb P(\widehat\theta_\sigma\notin K)\), as at the end of the proof of Theorem~\ref{thm:main_fidelity}, and the triangle inequality gives the bound of part (ii).
If \(T_n\to\infty\), then \(r_n(\sigma_n)\to0\) by Assumption~\ref{ass:asy_tuning}(v), and \(m_{\mathrm{rel},n}\to\infty\) in probability because \(\widehat m_n\to\infty\) in probability (Remark~\ref{rem:asy_tradeoff}) and \(\bar m_n\to\infty\).

\emph{Part (iii).}
Along a sequence in \(\mathfrak B_n\) with \(\nu_\infty>d_\beta\), the proof of Theorem~\ref{thm:asy_index}, case (ii), Lemma~\ref{lem:asy_plugin} and the proof of Lemma~\ref{lem:asy_release} give \(\widehat m_n\tauhat_1\in[10^{-1/g_{\mathrm{dec}}}c_\infty(1-o_{\mathbb P}(1)),\,c_\infty(1+o_{\mathbb P}(1))]\), \(\tauhat_1/\tau_1\to1\) in probability, and
\[
  j_-s^2\tilde\sigma_n^2\le j_-\lambda_{\max}(\Sigma)\le\tau_1\le j_+\lambda_{\max}(\Sigma)\le\frac{j_+s^2\tilde\sigma_n^2}{1-\rho^2},
\]
where \(\Sigma\succeq s^2\tilde\sigma_n^2I_r\) because the last summand of \eqref{eq:sigma_main} is \(s^2\tilde\sigma_n^2I_p\) and \(V^\top V=I_r\).
Hence, with probability tending to one,
\[
  \widehat m_n s^2\tilde\sigma_n^2
  =\widehat m_n\tauhat_1\cdot\frac{\tau_1}{\tauhat_1}\cdot\frac{s^2\tilde\sigma_n^2}{\tau_1}
  \in\Bigl[\frac{(1-\rho^2)\,c_\infty}{10^{1/g_{\mathrm{dec}}}j_+}(1-o_{\mathbb P}(1)),\ \frac{c_\infty}{j_-}(1+o_{\mathbb P}(1))\Bigr]
  \subseteq[c_-c_\infty,\,c_+c_\infty],
\]
and \(\widehat m_n\to\infty\) because \(\tilde\sigma_n\to0\).
\end{proof}

\subsection{Testing bounds from privacy accounting}\label{app:proofs_dp}

\begin{proof}[Proof of Proposition~\ref{prop:dp_to_operational}]
Let \(0\le\phi\le1\) with \(\mathbb E\phi(\mathcal M(D))\le\alpha\), and put \(A_t:=\{\phi>t\}\).
Writing \(\mathbb E\phi(\mathcal M(D'))=\int_0^1\PP(\mathcal M(D')\in A_t)\,dt\) and applying \((\varepsilon,\delta)\)-differential privacy to each \(A_t\) gives \(\mathbb E\phi(\mathcal M(D'))\le e^\varepsilon\,\mathbb E\phi(\mathcal M(D))+\delta\le e^\varepsilon\alpha+\delta\).
The same argument with \(1-\phi\) and \((D',D)\) gives \(1-\alpha\le e^\varepsilon\{1-\mathbb E\phi(\mathcal M(D'))\}+\delta\), that is, \(\mathbb E\phi(\mathcal M(D'))\le1-e^{-\varepsilon}(1-\alpha-\delta)\).
Take the supremum over \(\phi\).
\end{proof}

\begin{proof}[Proof of Proposition~\ref{prop:binary_rdp_v2}]
Let \(P_0,P_1\) be the release laws and \(Q_0,Q_1\) the training laws of a declared pair.
Since \(P_i=Q_i\mathcal K\) for the sampling kernel \(\mathcal K\), \(D_\lambda(P_1\|P_0)\le D_\lambda(Q_1\|Q_0)\le\mathcal R^{(T)}_\lambda\) and \(D_\lambda(P_0\|P_1)\le\mathcal R^{(T)}_\lambda\).
Let \(\phi\) be a test with \(a_0:=\mathbb E_{P_0}\phi\le\alpha\), and put \(\phi':=\phi+c(1-\phi)\) with \(c:=(\alpha-a_0)/(1-a_0)\).
Then \(\mathbb E_{P_0}\phi'=\alpha\) and \(u:=\mathbb E_{P_1}\phi'\ge\mathbb E_{P_1}\phi\).
If \(u<\alpha\), then \(u<\alpha\le U_{\mathrm{bin}}(\alpha)\).
Otherwise the decision \(\mathbf 1\{U\le\phi'(Y)\}\), with \(U\sim\mathrm{Unif}(0,1)\) independent of the release \(Y\), has law \(\operatorname{Ber}(\alpha)\) under \(P_0\) and \(\operatorname{Ber}(u)\) under \(P_1\), so \(D_\lambda(\operatorname{Ber}(u)\|\operatorname{Ber}(\alpha))\le\mathcal R^{(T)}_\lambda\) and \(D_\lambda(\operatorname{Ber}(\alpha)\|\operatorname{Ber}(u))\le\mathcal R^{(T)}_\lambda\) for all \(\lambda\in\Lambda_{\mathrm{acc}}\).
That is, \(u\le U_{\mathrm{bin}}(\alpha)\).
\end{proof}

\subsection{The Bernoulli generator}\label{app:stationary_v3}

\begin{proof}[Proof of Theorem~\ref{thm:stationary_v3}]
Suppress \(n\) in the training settings and write \(a=1-s\).
With the same batches and Gaussian noises as the clipped recursion, the affine recursion without clipping has endpoint
\[
    a^T\theta_0+(1-a^T)\bar X_D+W_D+G,\qquad
    W_D=s\sum_{k=0}^{T-1}a^{T-1-k}(\bar X_{\mathcal B_k}-\bar X_D),\qquad
    G\sim N(0,v_n),
\]
where \(G\) is independent of the batches and
\[
 v_n=(s\sigma R/b)^2\sum_{k=0}^{T-1}a^{2k}
     =\frac{\kappa^2R^2(1-a^{2T})}{n^2(2-s)}.
\]
Conditional on the batches, every intermediate affine mean lies in \([0,1]\), and its variance is bounded by \(v_n\).
The recursions coincide until an affine iterate leaves \([1-R,R]\).
A union bound over the intermediate normal tails gives discrepancy probability at most \(2T\exp\{-(R-1)^2/(2v_n)\}\).
Sampling without replacement gives \(\operatorname{Var}(\bar X_{\mathcal B_k}\mid D)=\bar X_D(1-\bar X_D)(n-b)/\{b(n-1)\}\).
Since the batches are independent, a second-order Taylor expansion of the Gaussian density, using \(\mathbb E(W_D\mid D)=0\) and \(\|\phi_{v_n}''\|_1\le 2/v_n\), bounds the total variation cost of deleting \(W_D\) by \(\operatorname{Var}(W_D\mid D)/(2v_n)\).
The total comparison error is bounded uniformly over \(D\) by
\begin{equation}\label{eq:stationary_error}
 \epsilon_n=2T\exp\{-(R-1)^2/(2v_n)\}+
            \frac{s n^2(n-b)}{8b(n-1)\kappa^2R^2}=o(1).
\end{equation}

\emph{Public bound.}
The number of ones in the release is sufficient because, given the count, row order is uniform.
For a training dataset with \(j\) ones let \(Q_{j,m}\) be the count law obtained by drawing \(Z_j\sim N(a^T\theta_0+(1-a^T)j/n,v_n)\) and then drawing a binomial count with size \(m\) and probability \(\pi(Z_j)\).
For \(\alpha+\epsilon_n<1\), define the public bound
\begin{equation}\label{eq:stationary_public}
 C_n(m)=\min\left\{1,\epsilon_n+
     \max_{\substack{0\le j<n\\(P,Q)=(Q_{j,m},Q_{j+1,m})\text{ or }(Q_{j+1,m},Q_{j,m})}}
       \mathrm{ODP}_{\alpha+\epsilon_n}(P,Q)\right\}.
\end{equation}
Set \(C_n(0)=\alpha\), and use \(C_n(m)=1\) for \(m>0\) when \(\alpha+\epsilon_n\ge1\).
To see the bound, an actual level-\(\alpha\) test has level at most \(\alpha+\epsilon_n\) under the approximating null, and its power changes by at most \(\epsilon_n\).
Count probabilities are one-dimensional Gaussian integrals, and the Neyman--Pearson test is finite.
Random deletion of rows from a count is a hypergeometric kernel, so \(C_n(m)\) is nondecreasing.
A size with \(C_n(m)\le\beta\) can thus be certified before training.

\emph{Limiting power.}
Add an independent \(\operatorname{Unif}(-1/2,1/2)\) jitter to the count \(K\).
Rounding recovers \(K\) almost surely, so the jitter leaves the testing experiment equivalent.
Uniformly over \(h\in[\iota,1-\iota]\), if \(K\sim\operatorname{Bin}(m,h)\) the jittered fraction is at total variation distance \(o(1)\) from \(N(h,h(1-h)/m)\).
For this estimate, Stirling's formula on \(|k-mh|\le m^{7/12}\) gives a uniform relative normal density error tending to zero on the associated bins.
The Taylor remainder in the log density is \(O(m^{-1/4})\) there.
Chebyshev's inequality bounds the omitted binomial and Gaussian mass by \(O(m^{-1/6})\).
This also justifies replacing the normal density at each bin center by its density within the bin.

Fix \(m/n^2\to u>0\).
Along any sequence of backgrounds, pass to a subsequence on which the background fraction of ones tends to \(t_0\in[0,1]\).
Under either Gaussian training law, \(Z_j\to t_0\) in probability.
In the conditional normal law of the jittered fraction, replace \(\pi(Z_j)\{1-\pi(Z_j)\}/m\) by \(w=\pi(t_0)\{1-\pi(t_0)\}/m\).
The cost is \(o(1)\) in total variation, by equal-mean Gaussian comparison, the positive variance floor, and bounded convergence.
The resulting experiment observes \(\pi(Z_j)+E\) with \(E\sim N(0,w)\) independent.

For a 1-Lipschitz function \(g\), the experiment observing \(g(Z)+E\) for two laws \(Z\sim N(\mu_i,v_n)\), \(i=0,1\), has power at most \(B_\alpha(|\mu_1-\mu_0|/\sqrt{v_n+w})\).
To verify this, put \(\Delta=\mu_1-\mu_0\) and \(c=v_n/(v_n+w)\).
Observe independent coordinates \(X\) and \(U\) of variances \(v_n\) and \(1\), with null means \((\mu_0,0)\) and alternative means \((\mu_0+c\Delta,(1-c)\Delta/\sqrt w)\).
Given \(X=x\), set
\[
 \ell(x)=\frac{g(x+(1-c)\Delta)-g(x)}{(1-c)\Delta},\qquad
 Y=g(x)+\sqrt w\{\ell(x)U+\sqrt{1-\ell(x)^2}\,E_0\}
\]
with \(E_0\sim N(0,1)\) independent.
The conditional variance is \(w\) under both laws.
Under the alternative the conditional mean is \(g(x+(1-c)\Delta)\), giving the desired marginal law.
The input Gaussian distance is \(|\Delta|/\sqrt{v_n+w}\), and data processing gives the claim.
When \(\Delta=0\), both laws coincide.

Here \(|\Delta|=(1-a^T)/n\), \(n^2v_n\to v_*\), and \(mw\ge\iota(1-\iota)\).
The bound applies to both orientations.
Every background sequence has a subsequence of convergent fractions, so the argument gives the required upper bound on the limiting supremum.
For the lower bound, take binary backgrounds with fractions within \(1/(n-1)\) of \(\iota+\max\{n^{-1/2},\sqrt{a^T}\}\).
Both Gaussian means then lie inside the decoder interval, many standard deviations above \(\iota\), and the probability of decoder clipping tends to zero.
The jittered experiment converges in total variation to the corresponding Gaussian shift comparison with variance \(v_n+w\), now with \(mw\to\iota(1-\iota)\).
Its optimal power tends to the claimed limit by the Neyman--Pearson lemma.
Every total variation transfer here changes the test level by at most the comparison error and the power by at most an additive error.
Continuity of \(B_\alpha\) at the fixed interior level gives the same limit for \(C_n(m)\), where the level perturbation is \(\epsilon_n\), and for the true worst-pair power.
The limit is strictly increasing in \(u\) and crosses \(\beta\) at \(u_\beta\).
Evaluating at two fixed ratios on opposite sides of the crossing and using monotonicity proves both capacity limits.

\emph{Fidelity.}
On the coupling event, the endpoint differs from \(p\) by the initialization bias \(O(a^T)\), the empirical error \(O_{\mathbb P}(n^{-1/2})\), and an \(O_{\mathbb P}(n^{-1})\) perturbation.
The last rate uses \(v_n=O(n^{-2})\) and \(\operatorname{Var}(W_D\mid D)=o(v_n)\).
Projection onto an interval containing \(p\) can only reduce the absolute error.
Conditional binomial variance gives an additional \(O_{\mathbb P}(m^{-1/2})\) error of the release fraction.
For measures on \(\{0,1\}\), the Wasserstein distance is the absolute difference of their means.
\end{proof}

\paragraph{First-order accuracy at public release sizes.}
On the coupling event used in the proof, the endpoint differs from \(\bar X_D\) by \(a^T(\theta_0-\bar X_D)+W_D+G\), with \(W_D+G=O_{\mathbb P}(n^{-1})\).
For fixed interior \(p\), the endpoint converges to \(p\), so decoder projection is inactive with probability tending to one.
The conditional binomial error is \(O_{\mathbb P}(m_n^{-1/2})=o_{\mathbb P}(n^{-1/2})\).
With \(a^T=o(n^{-1/2})\), this gives \(\widehat p_{m_n}-\bar X_D=o_{\mathbb P}(n^{-1/2})\).
The Wasserstein assertion follows because both empirical laws are supported on \(\{0,1\}\), and the limit follows from the Bernoulli central limit theorem and Slutsky's theorem.

Choose \(u\) strictly between \(\limsup m_n/n^2\) and \(u_\beta\).
For large \(n\), \(m_n\le\lfloor un^2\rfloor\), so \(C_n(m_n)\le C_n(\lfloor un^2\rfloor)\le\beta\).
If \(m_n/n^2\to0\), the monotonicity bound holds for every fixed \(u>0\).
Taking \(u\downarrow0\) in the fixed-\(u\) power limit, which also holds for \(C_n(\lfloor un^2\rfloor)\), and using the constant-test lower bound yields convergence of both worst-pair power and \(C_n(m_n)\) to \(\alpha\).

\paragraph{Ordered randomized response.}
With independent flips of probability \(r\in(0,1/2)\), the likelihood ratio depends only on the changed bit.
The randomized power curve has vertex \((r,1-r)\), so the power at level \(\alpha\) is \(\min\{\alpha(1-r)/r,\,1-(1-\alpha)r/(1-r)\}\).
This function is continuous and strictly decreases from one to \(\alpha\) as \(r\) increases from zero to \(1/2\), giving a unique flip rate for \(\alpha<\beta<1\).
The released bits have mean \(p_r=r+(1-2r)p\).
Subtracting \(r\) from their mean and dividing by \(1-2r\) gives an unbiased estimator with root-\(n\) variance \(p_r(1-p_r)/(1-2r)^2=p(1-p)+r(1-r)/(1-2r)^2\).

\paragraph{The training path and the final iterate.}
In the affine recursion, the observable path statistic \(T^{-1}\sum_{k=0}^{T-1}(\theta_{k+1}-a\theta_k)/s\) has mean \(\bar X_D\).
Its variance multiplied by \(n^2\) is at most \(n^2/(4bT)+\kappa^2R^2/(sT)\to0\).
Thresholding halfway between the two adjacent means distinguishes the pair with both errors tending to zero.
The path coupling used in \eqref{eq:stationary_error} transfers that conclusion to the clipped recursion.
Consequently a bound valid for the full path must approach one at each fixed positive test level, even when the final iterate yields a finite capacity for the released sample.

\subsection{Results of Appendix~\ref{app:additional_results}}\label{app:proofs_exp}

\begin{proof}[Proof of Proposition~\ref{prop:one_step_public_certificate}]
Write \(\bar Y:=m^{-1}\sum_jY_j\) and \(\varepsilon_j:=(Y_j-\widehat\theta)/\gamma\).
The residuals \((Y_j-\bar Y)_j=\gamma(\varepsilon_j-\bar\varepsilon)_j\) are independent of \((\bar\varepsilon,\widehat\theta)\) and have the same law under both hypotheses, so \(\bar Y\) is sufficient, and \(\bar Y\mid\mathcal B\sim N\bigl((s/b)\sum_{i\in\mathcal B}x_i,\ v_m\bigr)\).

\emph{Zero-background pair.}
\(\bar Y\sim N(0,v_m)\) under the null and \((1-q)N(0,v_m)+qN(h,v_m)\) under the alternative.
The likelihood ratio \((1-q)+q\exp\{hy/v_m-h^2/(2v_m)\}\) is increasing in \(y\), so \(\mathbf 1\{\bar Y>\sqrt{v_m}\,\Phi^{-1}(1-\alpha)\}\) is most powerful, with power \((1-q)\alpha+qB_\alpha(d_m)\).

\emph{General pair.}
Let \(x_0,x_1\) be the differing records, \(I:=\mathbf 1\{\text{the differing index}\in\mathcal B\}\sim\mathrm{Bernoulli}(q)\) under both hypotheses, \(\mu_0(\mathcal B)\) the null mean of \(\bar Y\) given \(\mathcal B\), \(W:=(\bar Y-\mu_0(\mathcal B))/\sqrt{v_m}\) and \(\delta:=s(x_1-x_0)/(b\sqrt{v_m})\), so \(|\delta|\le d_m\).
Given \(\mathcal B\), \(W\sim N(0,1)\) under the null and \(N(I\delta,1)\) under the alternative, and \(\mathcal B\) has the same law under both.
Let \(\phi(\mathcal B,W)\) be a test, which is at least as powerful as tests of \(\bar Y\), and let \(a_0,a_1\) be its null rejection probabilities given \(I=0,1\).
The Neyman--Pearson lemma given \(\mathcal B\) and concavity of \(a\mapsto B_a(|\delta|)\) give
\[
  \text{power}\le(1-q)a_0+qB_{a_1}(|\delta|)\le(1-q)a_0+qB_{a_1}(d_m),\qquad(1-q)a_0+qa_1\le\alpha .
\]
The right-hand side increases in \(a_0\).
Setting \(a_0=(\alpha-qa_1)/(1-q)\) with \(a_1\in[L,U]\) gives \(\alpha+q\max_{L\le a\le U}\{B_a(d_m)-a\}\).
Since \(\partial_aB_a(d)=\exp\{-d\Phi^{-1}(a)-d^2/2\}\), \(a\mapsto B_a(d)-a\) is concave with maximizer \(\Phi(-d/2)\), so the maximum over \([L,U]\) is at \(a_d\).
At \(d=0\) both sides equal \(\alpha\).
By concavity, \((1-q)a_0+qB_{a_1}(d)\le(1-q)B_{a_0}(d)+qB_{a_1}(d)\le B_\alpha(d)\), so \(H_{\alpha,q}(d)\le B_\alpha(d)\).

\emph{Certificate.}
The selected \(m\) depends only on \((\alpha,\beta,q,s,\sigma,R,c,\gamma)\) and the grid, so it is the same for every dataset, and its power is at most \(H_{\alpha,q}(d_m)\le\beta\), or at most \(\alpha\le\beta\) for the empty release.
\end{proof}

\begin{proof}[Proof of Proposition~\ref{prop:audit_orderstat_v2}]
Let \(U_i:=F_0(S_i)\).
By continuity of \(F_0\), \(U_1,\ldots,U_N\) are i.i.d.\ \(\mathrm{Unif}(0,1)\) and \(U_{(k)}=F_0(S_{(k)})\).
The false-positive rate of \(T\) is \(\mathbb P_0(S>T\mid T)=1-F_0(T)\), and
\[
\begin{aligned}
  \mathbb P_{\mathrm{cal}}\{1-F_0(S_{(k)})>\alpha\}&=\mathbb P\{U_{(k)}<1-\alpha\}
  =\mathbb P\bigl\{\#\{i:U_i<1-\alpha\}\ge k\bigr\}\\
  &=\mathbb P\{\operatorname{Bin}(N,1-\alpha)\ge k\}\le\delta .
\end{aligned}
\]
If \(T=+\infty\), then \(1-F_0(T)=0\).
Given \(T\), the null and alternative evaluation decisions \(\mathbf 1\{S>T\}\) are i.i.d.\ \(\mathrm{Bernoulli}(1-F_0(T))\) and \(\mathrm{Bernoulli}(1-F_1(T))\), with \(F_1\) the alternative score distribution, so the Clopper--Pearson intervals are valid conditionally on \(T\), hence marginally.
\end{proof}

\bibliography{references}
\end{document}